\documentclass[11pt,twoside]{article}
\usepackage[T1]{fontenc}
\usepackage{lmodern}
\usepackage{amsmath,amssymb,amsthm,mathtools,booktabs,graphicx,array}
\usepackage{microtype}
\usepackage[font=small,labelfont=bf]{caption}
\usepackage{etoolbox}
\AtBeginEnvironment{thebibliography}{\small\raggedright}

\usepackage{xcolor}
\usepackage[preprint,nohyperref]{jmlr2e}
\renewenvironment{proof}{\par\noindent\textbf{Proof}\enspace\ignorespaces}
  {\unskip\nobreak\hfill\penalty50\hskip1em\hbox{}\nobreak\hfill\BlackBox\par\smallskip}
\newtheorem*{lotstep}{Theorem 2A}
\usepackage{xurl}
\usepackage[bookmarksnumbered,unicode,colorlinks=true]{hyperref}
\definecolor{ink}{HTML}{144E67}
\hypersetup{linkcolor=ink,citecolor=ink,urlcolor=ink,
pdftitle={Conditional Independence Repair by Linearized Optimal Transport},
pdfauthor={Mike Rayn, Andrew Lee, Wanli Cheng, Jasper Wong},pdfsubject={Optimal transport and product projections}}
\allowdisplaybreaks[2]

\ShortHeadings{Conditional Independence Repair by LOT}{Rayn, Lee, Cheng and Wong}
\firstpageno{1}

\begin{document}
\title{Conditional Independence Repair by\\ Linearized Optimal Transport}
\author{%
  \name Mike Rayn \email\normalfont\small\href{mailto:mr176@columbia.edu}{\texttt{mr176@columbia.edu}}\\
  \addr Department of Computer Science, Columbia University
  \AND
  \name Andrew Lee \email\normalfont\small\href{mailto:anl8@nyu.edu}{\texttt{anl8@nyu.edu}}\\
  \addr Department of Computer Science, New York University
  \AND
  \name Wanli Cheng \email\normalfont\small\href{mailto:cwl1997@bu.edu}{\texttt{cwl1997@bu.edu}}\\
  \addr Faculty of Computing \& Data Sciences, Boston University
  \AND
  \name Jasper Wong \email\normalfont\small\href{mailto:jw345@uwmadison.edu}{\texttt{jw345@uwmadison.edu}}\\
  \addr Department of Computer Sciences, University of Wisconsin--Madison
}
\maketitle
\thispagestyle{plain}

\begin{abstract}
We study how to edit a joint distribution so that two features
become independent given a label. Linearized optimal transport (LOT)
represents the joint law and its marginal product by maps from a
common reference. We fit polynomial corrections to the marginal maps
and recompute their optimal transports. For scalar features, adaptive
polynomial degree allows geometric convergence to the fixed-reference
LOT projection under bounded, atomless marginals. Even one such step
can increase the true transport cost by an arbitrarily large factor.
Changing the reference to the current product restores descent. For
Gaussian inputs and positive definite product starts, the squared-cost gap contracts by a factor at most
$1-1/(2\kappa)$ without spectral clipping, where $\kappa$ is the input
condition number. For conditional repair we fuse the maps using a single
label and characterize the relaxation when labels may move. With fixed
labels, a dictionary of LOT references attains minimax root mean squared
excess distance $n^{-\beta/(4\beta+s)}$ for bounded $\beta$-H\"older
conditional laws with two or three feature coordinates and $s$ label
coordinates. The rate improves to $n^{-\beta/(2\beta+s)}$ under fixed
positive separation in the range studied.
\end{abstract}

\section{Introduction}

Suppose we must make two features independent within each group while
moving the observations as little as possible. Keeping the marginal laws
and recombining all pairs gives one answer. Could we do better by learning
two new marginal transport maps? What happens if the group label is
itself a measured covariate that can be edited?

We study these questions using linearized optimal transport (LOT)
\citep{lit:wang,lit:mc}. Choose an absolutely continuous product
reference $\sigma=\sigma_X\otimes\sigma_Y$. A joint law $P$ is
represented by the optimal map $F=T_\sigma^P$ from $\sigma$ to $P$.
From the same reference, concatenate the two marginal maps
$m^0=(T_{\sigma_X}^{P_X},T_{\sigma_Y}^{P_Y})$. The initial pushforward
is exactly the marginal product. The idea is to correct each map in
its own coordinates, for example by adding a polynomial in its current
value, and refit the optimal maps to the new marginals. The loss is
a squared Hilbert norm. Every update preserves independence.

A difficulty arises even if we can solve this regression exactly.
The LOT loss compares two maps at the same reference point. The cost
of editing records allows the points to be matched again. A better
regression can therefore give a worse repair. In one numerical example
a cubic update reduces the squared LOT loss from $1.25627$ to $1.25408$
while increasing the squared transport cost from $1.19924$ to $1.20216$.
We show how large the discrepancy can be and when changing the reference
eliminates it. Three questions organize the analysis.

\paragraph{Which reference and which features?}
Theorem~\ref{thm:lot} identifies the projection of the joint embedding
onto block maps. The projected map is itself an optimal transport.
We relate exact recovery to compatibility in the sense of
\citet{lit:mc} and prove convergence of polynomial corrections with
adaptive degree to the fixed-reference solution. In the Gaussian case
we characterize all references for which a single fit solves the
original problem.

\paragraph{How should the two maps share a label?}
For a joint law $P$ of $(X,Y,Z)$ the ordinary conditional independence
(CI) problem is
\begin{equation}\label{eq:original}
 \inf_{Q:\ Q_z=Q_z^X\otimes Q_z^Y\ \ Q_Z\text{-a.e.}} W_2(P,Q)^2 ,
\end{equation}
where $Q_z$ is the conditional feature law given $Z=z$.
For $X=Y$ a fair sign and $Z$ an independent uniform label on $[0,1]$,
map each of $N$ equal intervals to its left or right half according
to the sign. The label stays uniform, determines both features, and
costs at most $1/(4N^2)$ to edit. Keeping each record's label fixed
instead costs one. Theorem~\ref{c:relax} identifies where a repair cost
survives when labels may move. With labels fixed, we project conditional
LOT maps and evaluate both at a single transported label. Averaging
two separately fitted labels can violate CI.

\paragraph{When does descent solve the transport problem?}
Recomputing the marginal maps at a fixed reference reduces the scalar
LOT objective under a suitable gradient step. Refreshing the reference
to the current product gives descent in the original cost
(Theorem~\ref{thm:descent}). Theorem~\ref{g:linear} proves global
convergence for positive definite Gaussian inputs. Even smooth
non-Gaussian inputs can trap exact updates. Section~\ref{sec:cert}
provides independent lower certificates. For new labels, we show that
searching a sufficiently rich family of LOT references attains the
minimax rates of Theorem~\ref{c:lower}. We distinguish this statistical
guarantee from the performance of a short polynomial fit in
Sections~\ref{rp:exp}--\ref{r:real}.

\section{Related work and choice of objective}\label{lit:sec}

\paragraph{Product laws and repair.}
Distances to prescribed independent references yield dependence
coefficients \citep{lit:mordant,lit:survey}. If all marginals must be
preserved, their product is the only feasible independent law.
\citet{lit:celik} allow the factors to vary and minimize a polyhedral
transport distance to discrete independence models. They obtain
piecewise algebraic solutions in small examples. With squared Euclidean
cost, even an empirical input can have a nearest product supported
outside the input alphabet.

OTClean \citep{lit:otclean} formulates CI repair with a user-specified
cost, linear objective and quadratic constraints on finite tables.
Its fast approximation alternates regularized transport with
reconstruction of the output law. Here we use the Euclidean geometry
to optimize the output locations themselves. The allowed edits matter.
If $X$ must be preserved record by record and the output $Y'$ must be
independent of it, disintegration gives the minimum cost at fixed
$Y'$ law $\nu$ as $\int W_2^2(P_{Y\mid X=x},\nu)\,P_X(dx)$.
Optimizing over $\nu$ is a Wasserstein barycenter problem as in fairness
repair \citep{lit:gordaliza}. Conditional transport penalties also arise
in fairness-constrained prediction \citep{lit:cdp}. We allow both feature
blocks to move and specify a separate policy for $Z$.

\paragraph{Map and covariance methods.}
LOT compares measures by the coupling induced by a shared reference
\citep{lit:wang,lit:mc}. Compatibility under pushforward is central
to the isometry results of \citet{lit:mc,lot:shear}. We use it to
identify when a projected embedding is an optimal repair.
\citet{lot:points} work with shared reference points and barycentric
maps. For split plans we keep track of the within-point variance.
\citet{lit:tangent} analyze projections by
regression on tangent cones. Stability estimates \citep{lit:dm,lit:ww}
control changes of the map as the target varies. Such continuity does
not order the true distances to two different candidates.
\citet[Sec.~3]{lit:lacker} identifies blockwise conditional expectation
as projection onto the Wasserstein tangent space of product laws.
\citet{lit:poly} approximate transport maps for product optimization
under relative entropy. Our finite-step squared transport analysis
requires proving that the projected map is itself optimal to its
pushforward. For point clouds this leads to a variant of uniform
Lloyd quantization \citep{lit:lloyd} in which entire rows and columns
share fitted coordinates.

Gaussian optimization reduces to covariance geometry \citep{g:gel,g:bj}.
The invariant matrix algorithm of \citet{g:brt} is related to the
barycenter iteration of \citet{g:ae}. Global rates include a
Polyak--\L{}ojasiewicz analysis \citep{lit:chewi}, a dimension-free
guarantee with step $1/(2\kappa)$ \citep{lit:alt}, and unit steps
with spectral clipping \citep{g:af}. Here $\kappa$ is the ratio of
the common upper and lower input spectral bounds.
Theorem~\ref{g:linear} and Corollary~\ref{g:bary} treat the unclipped
unit step. Proposition~\ref{g:slow} addresses the necessary deterioration
of a uniform single-step guarantee.

\paragraph{Conditioning and topology.}
CI laws are Wasserstein dense in a bounded absolutely continuous setting
\citep{c:nbw} and weakly dense for perfect conditioning spaces
\citep{lit:boeken}. With a fixed atomless label marginal, density on
compact Euclidean domains also follows by approximating couplings from
labels to features by maps \citep[Thm.~1.32]{lit:plans}. For a prescribed marginal, the atomless part of the value formula
also follows from the convexification theorem of \citet{c:abp}.
We identify the closed feasible set for both label policies, retain
the exact constraints at exceptional labels, and give an attainment
criterion and a quantitative large-penalty analysis.
The testing literature imposes regularity on conditional distributions
\citep{c:warren,c:nwkb}. The mean conditional $W_2$ separation used
by \citet{c:nwkb} and our root mean square criterion have the same
fiber minimizers but weight rare, expensive edits differently.

The latter criterion uses fibered transport \citep{c:peszek,c:chems}.
For prescribed endpoints, \citet{c:chems} also study a growing penalty
on label displacement. Optimizing the endpoint before this limit can
give a different answer. Bicausal couplings restrict the information
available at each stage \citep{lit:adapt}. Adapted transport also
controls the stability of dependence measures \citep{lit:aw}.


\section{From marginal LOT maps to the optimal block projection}\label{sec:product}

Let $P$ be a law on $E=\prod_{i=1}^k\mathbb R^{d_i}$, with
$\int |x|^2\,dP(x)<\infty$, where $|x|^2=\sum_i|x_i|^2$.
The metric is part of the model. A change of units before fitting can change
the optimizer. Write $\mathcal P_2(E)$ for the space of such laws and
$\Pi(\mu,\nu)$ for couplings of the specified marginals. Define
\[
 W_2^2(\mu,\nu)=\min_{\pi\in\Pi(\mu,\nu)}
             \int |x-u|^2\,d\pi(x,u),\qquad
 \mathcal I=\left\{\bigotimes_i Q_i\in\mathcal P_2(E)\right\}.
\]
Our loss and the baseline obtained by discarding dependence are
\begin{equation}\label{eq:product}
 D(P)=\inf_{Q\in\mathcal I} W_2(P,Q),\qquad M(P)=\bigotimes_i P_i .
\end{equation}
The notation $F_\#\mu$ means the law of $F(U)$ for $U\sim\mu$.
Throughout, equality of maps means equality almost everywhere under
the specified reference. We use existence of optimal couplings and
Brenier's theorem in their finite-second-moment forms
\citep{brenier,lit:plans}. We also use the product identity
\[
 W_2^2\Big(\bigotimes_i Q_i,\bigotimes_i R_i\Big)
 =\sum_i W_2^2(Q_i,R_i).
\]
Indeed, every coupling costs at least the sum of the block optima,
and independent optimal block pairs attain that sum.

\paragraph{The LOT coordinates.}
For an absolutely continuous $\sigma=\bigotimes_i\sigma_i\in\mathcal I$
write $T_\sigma^R$ for the optimal map from $\sigma$ to $R$.
The embedding $R\mapsto T_\sigma^R$ takes values in $L^2(\sigma;E)$.
Subtracting the identity from every map gives the displacement
coordinates with exactly the same distances. Write $U\sim\sigma$.
The initial repair and the joint embedding are
\begin{equation}\label{lot:init}
 m^0(U)=\big(T_{\sigma_i}^{P_i}(U_i)\big)_{i=1}^k
       =T_\sigma^{M(P)}(U),\qquad F(U)=T_\sigma^P(U).
\end{equation}
The first identity follows from the product formula and uniqueness.
In particular $F_i$ can depend on every input block. Replacing it
by a function of $U_i$ alone enforces the product constraint. We first
bound the cost of the initialization in the original metric.

\subsection{A structural characterization and a sharp baseline}

\begin{theorem}[Optimal couplings and resampling]\label{thm:resample}
The minimum in \eqref{eq:product} exists. For every nearest product
$Q_*$ and every optimal pair $(X,U)$ with laws $P,Q_*$,
\begin{equation}\label{eq:bary}
 \mathbb E[X_i\mid U_i]=U_i,\qquad
 D(P)^2=\mathbb E|X|^2-\mathbb E|U|^2.
\end{equation}
In particular each repaired marginal is below the corresponding input
marginal in convex order. For arbitrary $P$,
\begin{equation}\label{eq:baseline}
 D(P)^2\le W_2^2(P,M(P))\le 2D(P)^2.
\end{equation}
For $k\ge 2$ the factor two is sharp. The second inequality is strict
for absolutely continuous $P$ outside $\mathcal I$.
\end{theorem}
\begin{proof}
For a minimizing sequence $Q_n$ the second moments are bounded by
Minkowski's inequality. Optimal couplings of $P,Q_n$ are therefore tight.
A subsequential weak limit has first marginal $P$. Its second marginal
has finite second moment by lower semicontinuity and is still a product,
as seen by passing to the limit in the factorization of characteristic
functions. Lower semicontinuity of the cost gives existence.
For any feasible pair, the vectors $B_i=\mathbb E[X_i\mid U_i]$ are
independent, and $X_i-B_i$ is orthogonal to every square-integrable
function of $U_i$. Thus
\[
 \mathbb E|X-U|^2=\mathbb E|X-B|^2+\mathbb E|B-U|^2.
\]
At a minimum the second term vanishes. This proves \eqref{eq:bary}
and Jensen's inequality gives the convex order assertion.

Given an optimal $(X,U)$, draw $X'_i$ independently over blocks
conditionally on $(X,U)$ from the kernels $\mathcal L(X_i\mid U_i)$.
The $U_i$ are independent, so $X'$ has law $M(P)$. Given $U_i$ alone,
$X_i,X'_i$ are independent with the same distribution. Hence
\[
 \mathbb E|X-X'|^2=2\sum_i\mathbb E|X_i-U_i|^2=2D(P)^2 .
\]
If $P$ is absolutely continuous and equality holds in the upper bound,
Brenier's theorem forces $X'$ to be a function of $X$. But
$\mathbb E[X'\mid X,U]=U$ and $\mathbb E|X'-U|^2=D(P)^2$, so $D(P)=0$.

For sharpness take $X=(S,S)$ for a fair sign $S$. Each mismatched
output pair $(1,-1)$ or $(-1,1)$ costs at least four, and matching
the diagonal mass first attains cost two for the marginal product.
The competitor $(S,0)$ costs one. This forces equality. Extra coordinates
and blocks can be held constant.
\end{proof}

The variance argument quantifies the strict inequality in regular
examples. If the optimal map $T$ from $P$ to $M(P)$ is the gradient of
a convex differentiable function $\phi$ with globally $L$-Lipschitz
gradient, $L>0$, then
\[
 W_2^2(P,M(P))\le (2-1/L)D(P)^2.
\]
Indeed the smooth quadratic upper bound at $x$ for $\phi(x+h)$, maximized
in the definition of $\phi^*$ over $h$, implies
$2(\phi(x)+\phi^*(y)-x^\top y)\ge L^{-1}|T(x)-y|^2$.
Both potentials are integrable against their respective marginals by
equality on the optimal coupling and the quadratic growth bound on $\phi$.
At $(X,X')$ the expected left side is
$2D(P)^2-W_2^2(P,M(P))$, while
$\mathbb E|T(X)-X'|^2=\mathbb E|T(X)-U|^2+D(P)^2$.

\paragraph{An exact binary formula.}
For a pair of bits $(X,Y)$ the unrestricted optimum is
$D(\mathcal L(X,Y))^2=|\operatorname{Cov}(X,Y)|$.
Reflecting $Y$ about $1/2$ if necessary, assume nonnegative covariance.
For a nearest product $(U,V)$, \eqref{eq:bary} gives
$0\le U,V\le1$, $\mathbb EU=\mathbb EX$ and $\mathbb EV=\mathbb EY$.
Checking the four input values gives
$XY-UV\le X(1-U)+Y(1-V)$. Taking expectations bounds the covariance
by the optimal squared cost, using independence and \eqref{eq:bary}.
For the reverse bound let $p=\Pr(X=1)\in(0,1)$ and
$q_i=\Pr(Y=1\mid X=i)$. Independently of $X$ draw a uniform rank $R$,
set $Y_i=\mathbf1_{\{R\le q_i\}}$ and take $Y=Y_X$.
The output $(X,(1-p)Y_0+pY_1)$ is a product and costs
$p(1-p)|q_1-q_0|=|\operatorname{Cov}(X,Y)|$. Constant $X$ is immediate.
The second coordinate can take an interior value, so this formula
differs from binary-grid optimization \citep{lit:celik}.

\paragraph{A quadratic upper bound at any product.}
Let $(X,U)$ be any coupling of $P$ and a product $Q$. Form
$B_i=\mathbb E[X_i\mid U_i]$, $Q^+=\mathcal L(B)$ and
$s^2=\mathbb E|U-B|^2$. For every product $R$,
\begin{equation}\label{eq:allproducts}
 W_2^2(P,R)\le
 \mathbb E|X-U|^2-s^2+W_2^2(Q^+,R).
\end{equation}
To see this, take optimal block couplings of $Q_i^+$ and $R_i$.
Given $(X,U)$ draw $V_i$ independently using the second-coordinate
kernels of these couplings at $B_i$. The pairs $(B_i,V_i)$ are independent
over $i$, and $\mathbb E[V_i\mid X,U]$ depends only on $U_i$.
Thus $V\sim R$ and the cross term involving $X_i-B_i$ vanishes, giving
\[
 \mathbb E|X-V|^2=\mathbb E|X-B|^2+\mathbb E|B-V|^2
 =\mathbb E|X-U|^2-s^2+W_2^2(Q^+,R).
\]
For an optimal input coupling, taking $R=Q$ forces
$s^2\le W_2^2(Q^+,Q)$. The reverse inequality follows from $(U,B)$.
Thus the regression map is itself optimal, even for a discrete reference.
At a nearest product $Q_*$ the bound simplifies to
\[
 0\le W_2^2(P,R)-D(P)^2\le W_2^2(Q_*,R).
\]

\subsection{Projection of the joint LOT embedding}
Define $L_\sigma(P)=\inf_{Q\in\mathcal I}
\|T_\sigma^P-T_\sigma^Q\|_{L^2(\sigma)}$. Projecting onto all
block maps gives an ordinary linear regression. Its solution must
still be an optimal transport to qualify as a LOT embedding.

\begin{theorem}[Exact solution in a product reference]\label{thm:lot}
For $U\sim\sigma$, let $X=T_\sigma^P(U)$ and define
\[
 b_i(u_i)=\mathbb E[X_i\mid U_i=u_i],\qquad
 b(u)=(b_i(u_i))_{i=1}^k,\qquad Q_\sigma=b_\#\sigma .
\]
Then $b=T_\sigma^{Q_\sigma}$, and for all products $Q$
\begin{align}
 \|T_\sigma^P-T_\sigma^Q\|_2^2
    &=L_\sigma(P)^2+\|b-T_\sigma^Q\|_2^2,\label{eq:lotproj}\\
 D(P)^2\le W_2^2(P,Q_\sigma)&\le L_\sigma(P)^2
   =W_2^2(P,\sigma)-W_2^2(\sigma,Q_\sigma).\label{eq:major}
\end{align}
Thus $Q_\sigma$ is the unique minimizer of the LOT problem. Moreover
\begin{equation}\label{eq:refopt}
 \inf_{\sigma\in\mathcal I,\ \sigma\ll dx}L_\sigma(P)=D(P).
\end{equation}
\end{theorem}
\begin{proof}
Take a full-measure set of cyclical monotonicity for $F$.
By Fubini there is a full $\sigma_i$-measure set of $u_i$ with
integrable slices and full-measure sections. For a finite cycle
$u_i^1,\ldots,u_i^l$ in this set append the same other coordinates
$v$ in the intersection of the sections. With cyclic indices,
$\sum_j\langle u_i^j-u_i^{j+1},F_i(u_i^j,v)\rangle\ge0$.
Integrating against $\sigma_{-i}$ proves cyclical monotonicity of $b_i$.
Each block is therefore optimal, so $b=T_\sigma^{Q_\sigma}$.
For any square-integrable block map $f(u)=(f_i(u_i))_i$, orthogonality
gives
\[
 \|T_\sigma^P-f\|_2^2=\|T_\sigma^P-b\|_2^2+\|b-f\|_2^2 .
\]
Taking $f=T_\sigma^Q$ proves \eqref{eq:lotproj}, since $b$ is admissible
and equality at the minimum requires $T_\sigma^Q=b$, hence $Q=Q_\sigma$.
Taking $f=\mathrm{id}$ and coupling $X$ to $b(U)$ gives \eqref{eq:major}.
Finally convolve a nearest product $Q_*$
with independent centered Gaussian noise of variance $\epsilon^2$ per
coordinate. The result is an admissible reference at distance at most
$\epsilon\sqrt{\sum_i d_i}$ from $Q_*$. Apply \eqref{eq:major} and
let $\epsilon$ decrease to zero.
\end{proof}

\paragraph{Compatibility with a nearest product.}
Put $F=T_\sigma^P$, $b=T_\sigma^{Q_\sigma}$ and
$G_\sigma=L_\sigma(P)^2-D(P)^2$. For any nearest product $Q_*$,
orthogonality and \eqref{eq:bary} give
\begin{equation}\label{lot:compat}
 G_\sigma=\int |y|^2\,dQ_*(y)-\|b\|_2^2,\qquad
 G_\sigma+\|b-T_\sigma^{Q_*}\|_2^2
 =\|F-T_\sigma^{Q_*}\|_2^2-D(P)^2.
\end{equation}
Thus $Q_\sigma$ is nearest exactly when $G_\sigma=0$. For absolutely
continuous $P$ this is equivalent to compatibility with some optimal
repair map $H=T_P^{Q_*}$ in the sense of \citet{lit:mc},
\[
 T_\sigma^{H_\#P}=H\circ T_\sigma^P .
\]
Indeed compatibility makes the common-reference coupling optimal.
Conversely if $Q_\sigma$ is nearest, choose $Q_*=Q_\sigma$ and use
uniqueness of transport from $P$. More generally, for
$\delta=\|T_\sigma^{Q_*}-H\circ F\|_2$ the right side of
\eqref{lot:compat} is at most $2D(P)\delta+\delta^2$ by Minkowski.
This controls both the reference error and $W_2^2(Q_\sigma,Q_*)$.

Equation \eqref{eq:refopt} specifies what reference selection could achieve.
It does not give an efficient method to find a good reference. An
implementable choice with a guaranteed approximation is the marginal
product. If it is singular, one can either smooth it or use plans as
in Section~\ref{sec:update}. The latter route costs at most twice the
optimal squared cost, with any subsequent decrease subtracted from that
bound. An absolutely continuous reference is valuable for another reason.
For two inputs $P,P'$ the conditional mean contraction gives
\[
 W_2(Q_\sigma(P),Q_\sigma(P'))\le
     \|T_\sigma^P-T_\sigma^{P'}\|_2 .
\]
Thus fixed-reference map stability estimates \citep{lit:dm,lit:ww}
pass directly to these fitted laws under the same assumptions.

The fixed-source smooth-map stability bound
\citep{prod:plugin,prod:bm} gives a reference criterion. Suppose
$T_\sigma^P=\nabla\phi$ with $\phi\in C^2(E)$ and
$mI\preceq\nabla^2\phi\preceq LI$ globally, $m>0$. Then
$L_\sigma(P)^2\le(L/m)D(P)^2$. For completeness, write
$G(y,u)=\phi^*(y)+\phi(u)-\langle y,u\rangle$. This gap lies between
$|y-\nabla\phi(u)|^2/(2L)$ and $|y-\nabla\phi(u)|^2/(2m)$ by optimizing
the quadratic Taylor bounds. Take an optimal pair $(X,Y)$ from $P$ to
a nearest product, and put $U=(\nabla\phi)^{-1}(X)$. This inverse
exists since $\phi(u)-\langle x,u\rangle$ is coercive and strongly
convex for each $x$, and $U\sim\sigma$. Both potentials have at most
quadratic growth. Among couplings of $Y$ to $\sigma$, the optimal
transport coupling minimizes expected
$G$ because it maximizes the inner product. Its expected $G$ is at
least $L_\sigma(P)^2/(2L)$ and at most $\mathbb E G(Y,U)\le D(P)^2/(2m)$.
This criterion requires control of the full joint map.

\subsection{Polynomial descent in the marginal LOT maps}\label{sec:poly}

For scalar blocks initialize $m_i^0=T_{\sigma_i}^{P_i}$. At each
iteration $m_i=T_{\sigma_i}^{Q_i}$, and $F=T_\sigma^P$ stays fixed. Write $Q^t=(m^t)_\#\sigma$.
The points in the regression design are the values of the \emph{current
marginal maps}. For $p\ge1$ consider the coefficient problem
\begin{equation}\label{lot:features}
 \min_\alpha\ \tfrac12\sum_i\mathbb E\left|
 F_i(U)-m_i(U_i)-\sum_{j=1}^p\alpha_{ij}m_i(U_i)^j\right|^2 .
\end{equation}
A constant feature may be added for translations. Assume the displayed
features are square integrable. With $\phi_i=(m_i,\ldots,m_i^p)^\top$,
the gradient is $G_i\alpha_i-c_i$ where $G_i=\mathbb E\phi_i\phi_i^\top$
and $c_i=\mathbb E[\phi_i(F_i-m_i)]$. Dropping null directions and
orthonormalizing in $L^2(\sigma_i)$ makes a unit gradient step from
zero the exact least-squares solution. In the original coordinates
the fitted increment is
\[
 d_i=\phi_i^\top G_i^\dagger c_i
 =\operatorname{proj}_{\operatorname{span}\{m_i,\ldots,m_i^p\}}(b_i-m_i),
\]
since $F_i-b_i$ is orthogonal to every feature. On the positive
spectrum $[\ell,u]$ of the unnormalized Gram matrix the identifiable coefficient
error contracts by $(u-\ell)/(u+\ell)$ at step $2/(u+\ell)$, by
diagonalization. This numerical conditioning is separate from the
choice of features.

\paragraph{Algorithm 1. Polynomial LOT repair.}
For $0<\eta_i<2$, set
\begin{equation}\label{lot:recode}
 a_i=m_i+\eta_i d_i,\qquad Q_i^+=(a_i)_\#\sigma_i,\qquad
 m_i^+=T_{\sigma_i}^{Q_i^+},\qquad Q^+=\bigotimes_i Q_i^+ .
\end{equation}
Thus $a_i$ and $m_i^+$ give exactly the same marginal law.
The second map is the increasing rearrangement of the first in
reference ranks. This operation sorts equal-weight lists. Least-squares
isotonic regression can change the law. We recompute after each
gradient step. Several coefficient steps may precede recomputation, using their
actual regression gain in place of the one-step formula.

For clarity, the complete scalar procedure for a given budget is as follows.
\begin{enumerate}
\item Compute the joint and marginal embeddings in \eqref{lot:init}
and set $Q^0=M(P)$. In a fixed-reference phase keep $F$ unchanged.
\item At each step form the features of the current $m_i$, compute
the increments in \eqref{lot:features}, then update the laws and
recompute the maps by \eqref{lot:recode}.
\item For a refreshed step first reset $\sigma=Q^t$, $m=\mathrm{id}$
and $F=T_{Q^t}^P$, then use the same update. If a map is unavailable
use the plan construction in Section~\ref{sec:update}. Return
the product of the last marginal pushforwards.
\end{enumerate}

\begin{lotstep}[Polynomial descent at a fixed reference]
For the scalar fixed-reference phase of Algorithm 1 write $J_\sigma(f)=\|F-f\|_2^2$ and
$E(m)=J_\sigma(m)-L_\sigma(P)^2=\|b-m\|_2^2$. Each step satisfies
\begin{equation}\label{lot:gain}
 E(m^+)\le \|b-a\|_2^2
 = E(m)-\sum_i\eta_i(2-\eta_i)\|d_i\|_2^2 .
\end{equation}
For compactly supported atomless scalar marginals and any $0<\rho<1$,
starting at \eqref{lot:init} there are finite degrees at each iteration
and steps in $\{1/2,1\}$ such that
\[
 W_2(Q^t,Q_\sigma)^2=E(m^t)\le (1-3\rho/4)^t E(m^0).
\]
\end{lotstep}
\begin{proof}
The maps $b_i$ and $m_i^+$ are increasing transports from the same
scalar reference. Their coupling is optimal, so its cost cannot exceed
that of $(b_i,a_i)$. Orthogonality proves the equality in
\eqref{lot:gain}. In vector blocks the equality persists, but the
rearrangement argument need not apply.

For the rate, maintain bounded maps with atomless laws.
For such an increasing $m_i$ its value determines the uniform reference
rank almost surely, by the continuous distribution function of that
value. Consequently $b_i-m_i$ is a function of $m_i$.
Even the positive powers are dense in $L^2(\mathcal L(m_i))$.
Indeed if $g$ is orthogonal to all of them, the signed measure
$xg(x)\,d\mathcal L(m_i(U_i))(x)$ integrates every polynomial to zero.
Polynomial density on a compact interval forces this measure to vanish,
and the point zero has mass zero. Choose a finite degree with
$\sum_i\|d_i\|_2^2\ge\rho E(m)$. Try $\eta_i=1$ and use $1/2$
if the resulting polynomial in $m_i$ is constant. In the latter case
the damped polynomial is half the identity plus a constant. Every
nonconstant polynomial has finite level sets, so each updated law is
again bounded and atomless. Induction and \eqref{lot:gain} prove the
claim, with the distance identity from scalar quantile coupling.
\end{proof}
The bound counts updates. It gives no uniform degree bound or guarantee
of convergence to the projection for a prescribed cubic.

\paragraph{Approximate fits and ties.}
For any closed convex family $\mathcal F$ of block maps, fitting the
squared regression loss to additive error $\epsilon$ gives
\begin{equation}\label{eq:feature}
 W_2^2(P,f_\#\sigma)\le J_\sigma(f)\le L_\sigma(P)^2+
    \operatorname{dist}(b,\mathcal F)^2+\epsilon
\end{equation}
by the shared coupling and orthogonality. Atoms can make the
polynomial features insufficient. For example a constant stretch of
$m_i$ remains constant under every polynomial correction on its values.
Additional features of the original reference rank resolve this issue.

Change variables to the uniform rank $t$ of each reference coordinate.
The fitted $b_i$ in these variables is nondecreasing. Its averages on
$h$ equal intervals form a nondecreasing step function, converging in
$L^2$ as $h\to\infty$ by density of continuous functions and contraction
of averaging. If $b_i$ has range length $R_i$, the squared error is at
most $R_i^2/(4h)$, since each cell variance is at most one quarter the
squared oscillation and the sum of oscillations is at most $R_i$.
For a Lipschitz rank map with constant $K_i$, the bound improves to
$K_i^2/(12h^2)$ by the variance identity with two independent ranks in
a cell. For bounded $b_i$ use a nondecreasing representative extended
by its one-sided limits at the endpoints. Its Bernstein polynomial is
$\sum_{j=0}^h b_i(j/h)\binom{h}{j}t^j(1-t)^{h-j}$. Nondecreasing
coefficients imply nonnegative derivative by the first-difference formula.
For Lipschitz $b_i$ the squared approximation error integrated over
$t$ is at most $K_i^2/(6h)$ by Jensen's inequality and the binomial variance.
These guarantees concern ranks. A polynomial of a marginal map which is
constant on an interval cannot distinguish ranks within that interval.

\section{Refreshing the LOT reference}\label{sec:update}

\subsection{When does a LOT step decrease the cost of editing records?}

For a block map $m$ write $C(m)=W_2^2(P,m_\#\sigma)$ and
$\Delta(m)=J_\sigma(m)-C(m)$. For every trial block map $a$,
\begin{equation}\label{lot:transfer}
 C(m)-C(a)=J_\sigma(m)-J_\sigma(a)-\Delta(m)+\Delta(a).
\end{equation}
The candidate and its recomputed map have identical $C$. Thus a
regression gain exceeding $\Delta(m)$ certifies strict improvement.
For a general reference, lifting couplings through $m$ gives
\[
 \Delta(m)=2\sup_{\mathcal L(U,X')\in\Pi(\sigma,P)}
        \mathbb E\langle X'-F(U),m(U)\rangle .
\]
Indeed sample $U$ conditionally on $m(U)$ in any coupling to $P$
and expand the squares. Optimality of $F$ makes the expression
nonpositive for $m(U)=a_0 U+c$, $a_0>0$, for every competing pair.
If $F=\nabla\phi$ for a convex function with globally $L$-Lipschitz
gradient, the Fenchel estimate after Theorem~\ref{thm:resample} gives
$2\mathbb E\langle X'-F(U),U\rangle\le-\mathbb E|X'-F(U)|^2/L$.
Subtract $a_0 U+c$ inside the pairing and complete the square to get
$\Delta(m)\le (L/a_0)\|m-a_0\mathrm{id}-c\|_2^2$.

\paragraph{Refresh the reference.}
Set the source to the current product $Q$ and the current map to
the identity. Then $\Delta(\mathrm{id})=0$. A polynomial gradient
step with common step size $\eta$ therefore decreases the squared
transport cost by at least $\eta(2-\eta)\sum_i\|d_i\|_2^2$.
This changes the joint embedding itself. Recomputing marginal maps
by \eqref{lot:recode} leaves the joint embedding fixed.

\subsection{An exact majorization step with plans}

For any product $Q$ choose an optimal pair $(X,U)$ with laws $P,Q$.
Let $B_i=\mathbb E[X_i\mid U_i]$, $s^2=\mathbb E|B-U|^2$ and
$Q^+=\mathcal L(B)$. The construction requires one joint transport
solve, followed by separate regressions. It applies even if the input
and the reference are both discrete.

\begin{theorem}[Descent, limit pairs and an error budget]\label{thm:descent}
With exact solves,
\[
 W_2^2(P,Q^+)\le W_2^2(P,Q)-s^2,\qquad
 W_2^2(Q,Q^+)=s^2.
\]
For exact iterations starting from $Q_0$, the minimum squared step in
the first $T$ updates is at most $(W_2^2(P,Q_0)-D(P)^2)/T$.
The sequence is relatively compact in $W_2$. Every accumulation point
admits an optimal coupling satisfying \eqref{eq:bary} in its conditional
mean assertion. More generally, a plan within $\delta$ of the optimal
squared cost and a fitted block map $\widehat b$ with
$\mathbb E|\widehat b(U)-B|^2\le\epsilon$ give, with both $B$ and $s$ evaluated under the approximate plan,
\begin{equation}\label{eq:inexact}
 W_2^2(P,\widehat b_\#Q)\le W_2^2(P,Q)-s^2+\delta+\epsilon .
\end{equation}
\end{theorem}
\begin{proof}
Apply \eqref{eq:allproducts} with $R=Q^+$ and use the step identity
proved there. For the inexact case set $R=\widehat b_\#Q$ and use the
coupling $(B,\widehat b(U))$ to bound $W_2^2(Q^+,R)$ by $\epsilon$.
Summing the exact descent inequalities gives
$\sum_{t=0}^{T-1}s_t^2\le W_2^2(P,Q_0)-D(P)^2$, hence the minimum-step
estimate and $s_t\to0$.

Each updated block is dominated in convex order by $P_i$.
In particular
\[
 \mathbb E[|B_i|^2\mathbf 1_{\{|B_i|^2>2r\}}]
 \le 2\mathbb E(|B_i|^2-r)_+\le 2\mathbb E(|X_i|^2-r)_+\to0
 \quad(r\to\infty).
\]
The finite sum of the squared block norms is uniformly integrable,
so tightness gives relative compactness in $W_2$. Along a subsequence
with $Q_t\to Q_\infty$ select a weak limit of the optimal pairs.
It couples $P$ to the product $Q_\infty$ and is optimal by lower
semicontinuity of the cost and continuity of $W_2$.
For each bounded continuous vector test function $h$,
$|\mathbb E[(X_i-U_i)^\top h(U_i)]|\le s_t\|h\|_\infty$.
Uniform integrability allows passage to the limit. Bounded continuous
tests determine finite signed measures, giving the asserted conditional
mean identity.
\end{proof}

The stationarity conclusion is existential for the coupling. A rule that
uses a different optimizer at a tie can lead to a different step. A useful
stronger assumption is $s_t^2\ge c(W_2^2(P,Q_t)-D(P)^2)$ with $0<c\le 1$.
If this holds for the plan actually used at step $t$, then
\eqref{eq:inexact} contracts the gap by $1-c$ up to additive errors.
Section~\ref{g:sec} derives estimates for exact plans under distributional
assumptions. The examples below explain the need for restrictions.

\begin{corollary}[Improvement from the original marginals]\label{cor:gain}
Let $C=W_2^2(P,M(P))$ and $V=\mathbb E|X-\mathbb E X|^2>0$.
The first exact update at $Q=M(P)$ has
\[
 W_2^2(P,Q^+)\le C-C^2/(4V).
\]
In particular $M(P)$ is never optimal for a dependent input.
\end{corollary}
\begin{proof}
For any optimal pair, $\mathbb EX=\mathbb EU$ and $\mathbb E|X|^2=\mathbb E|U|^2$.
Hence $C=2\mathbb E\langle U-\mathbb EX,U-X\rangle
=2\mathbb E\langle U-\mathbb EX,U-B\rangle\le 2\sqrt V s$.
Use Theorem~\ref{thm:descent}. For dependent $P$ we have $C>0$,
so the improvement is strict.
\end{proof}

\subsection{Failure from the exact marginal initialization}\label{sec:symmetry}

The sharp baseline limits deterioration from $M(P)$, but a symmetry
preserved by the algorithm can exclude \emph{every} optimizer.

\begin{proposition}[Symmetry obstruction]\label{prop:sym}
Let $P_\epsilon$ be the law of
$(S+\epsilon G_1,S+\epsilon G_2)$ for a fair sign $S$ and independent
standard normals $G_1,G_2$, independent of $S$. For
$0<\epsilon<(2/\sqrt3-1)/\sqrt2$, the exact refresh from
$M(P_\epsilon)$ uses a unique coupling at every step and satisfies
\[
 W_2(P_\epsilon,Q_t)\ge 2/\sqrt3-\sqrt2\epsilon>1
 \quad\text{for all }t,\qquad D(P_\epsilon)\le1 .
\]
The input has an everywhere positive smooth density.
\end{proposition}
\begin{proof}
Coupling to $(S+\epsilon G_1,\epsilon G_2)$ with the same latent
variables costs one. The input and the initial product are invariant under block
exchange and simultaneous negation. Since the input is absolutely
continuous, the optimal plan to each iterate is unique, even when that
iterate has atoms. If the iterate has these two symmetries the plan
inherits both by uniqueness, and so do the conditional mean updates.
Thus each iterate is the law of independent identically distributed
symmetric variables $(U,V)$. Let $r^2=\mathbb E U^2$ and let $q$ be their
common quantile. By symmetry and integration over independent ranks,
\begin{align*}
 \mathbb E|U+V|=\mathbb E|U-V|
 &=2\int_0^1\int_0^t(q(t)-q(w))\,dw\,dt\\
 &=2\int_0^1(2t-1)q(t)\,dt\le 2r/\sqrt3 ,
\end{align*}
where the last step uses $\int q^2=r^2$ and Cauchy--Schwarz.
Under any coupling to $(S,S)$ the squared cost is therefore at least
$2+2r^2-4r/\sqrt3\ge4/3$. This bound is sharp in the symmetric class
by taking independent uniforms on $[-1,1]$ and $S=\operatorname{sign}(U+V)$.
Use the triangle inequality with $W_2(P_\epsilon,P_0)\le\sqrt2\epsilon$.
\end{proof}

The example motivates starts with unequal scales. It also proves
nonuniqueness of the closest product, since a unique optimizer would
have both symmetries. The same conclusion holds for a smooth compactly
supported input. Replace the normals by independent copies of a symmetric,
unit-variance variable with a smooth compactly supported density.
The proof uses only absolute continuity, symmetry, independence and
second moments. A common positive scaling and coordinate translations
then put the support inside $(0,1)^2$ and preserve nonuniqueness.
Finally, along the original Gaussian perturbations the ratio in
\eqref{eq:baseline} approaches two as $\epsilon\downarrow0$, since
$D$ is 1-Lipschitz and $M$ is nonexpansive by the product identity.
Thus even for positive smooth densities there is no uniform strict
improvement of that constant.

\subsection{A smooth fixed point with arbitrarily large relative error}

\begin{proposition}\label{thm:trap}
For every $a>1$ there is a smooth compactly supported density on the
plane and a product with smooth density which is a fixed point of the
exact refresh. Its squared cost is $a^2$ while $D(P)^2\le1$. It is a
strict local minimum among products for the $W_\infty$ topology, where
$W_\infty$ is the infimum of the essential supremum displacement.
\end{proposition}
\begin{proof}
Let $S$ be a fair sign. Take independent centered variables $E,F$,
independent also of $S$, with smooth densities supported on
$[-e,e]$, $0<e<1/(16a)$. Put
\[
 X=(S+E,aS+F),\qquad U=(S+E,F),\qquad P=\mathcal L(X),\quad Q=\mathcal L(U).
\]
The induced coupling to $(E,aS+F)$ costs one. To analyze $Q$, choose $\delta>0$
small enough that $e+\delta<1$ and $(2-2e-\delta)^2>4a(e+\delta)$.
Any product $(V,W)$ within $W_\infty$ distance strictly less than $\delta$
of $Q$ has $\operatorname{sign}(V)=S'$ fair, $|V-S'|\le e+\delta$
and $|W|\le e+\delta$. In an arbitrary coupling to $X$,
$\mathbb E[WS']=0$ by independence. With $p=\Pr(S'\ne S)$,
\[
 \mathbb E|X-(V,W)|^2
 \ge a^2+\mathbb E|F-W|^2+
       \big[(2-2e-\delta)^2-4a(e+\delta)\big]p .
\]
Indeed the first coordinate costs at least $(2-2e-\delta)^2$ on
$\{S'\ne S\}$, and the cross term in the second coordinate is
$-2a\mathbb E[WS]=-2a\mathbb E[W(S-S')]\ge-4a(e+\delta)p$.
The displayed bound is attained at $a^2$ by the specified coupling to $U$.
If another product in the neighborhood had the same cost, an optimal
plan for it would have $p=0$ and $F=W$. The cross term then vanishes,
so $V=S+E$ as well, giving exactly $Q$.
Finally $\mathbb E[X_1\mid U_1]=U_1$ and
$\mathbb E[X_2\mid U_2]=a\mathbb ES+U_2=U_2$.
\end{proof}

This example excludes a global guarantee for arbitrary product starts
even with exact infinite-dimensional updates. Initialization at $M(P)$
rules out such a large loss by Theorem~\ref{thm:resample}. An empirical
implementation can retain the least expensive feasible start throughout.

\subsection{The finite Cartesian assignment algorithm}\label{sec:cart}

For data $x_l=(x_l^1,x_l^2)$, $1\le l\le n=hk$, use the product of
uniform laws on lists $(u_i)_{i=1}^h,(v_j)_{j=1}^k$. The following
iteration keeps the latent indices distinct even when atoms coincide.
\begin{enumerate}
 \item Obtain a bijection $\pi$ from pairs $(i,j)$ to observations
 minimizing $\sum_{ij}|x_{\pi(i,j)}-(u_i,v_j)|^2$ by linear assignment.
 \item Form $\widetilde u_i=k^{-1}\sum_j x_{\pi(i,j)}^1$ and
 $\widetilde v_j=h^{-1}\sum_i x_{\pi(i,j)}^2$.
 Stop if the lists are unchanged. Otherwise replace them and repeat.
\end{enumerate}
The assignment is exact by integrality of the doubly stochastic
polytope. Its normalized cost decreases by at least
\[
 h^{-1}\sum_i|u_i-\widetilde u_i|^2+k^{-1}\sum_j|v_j-\widetilde v_j|^2
\]
on each update, by the least-squares identity before reassignment.
There are at most $n!$ different pairs of updated lists. Strict decrease
at every change proves finite termination in exact arithmetic. Repeated
positions can split by their latent indices, so this finite algorithm
allows more updates than conditioning on the visible coordinates alone.
When each list has distinct entries the constructions agree for the
chosen assignment plan. Dense assignment needs $O(n^2)$ storage and
$O(n^3)$ worst-case work per solve. For fixed positive unequal product weights
a transportation plan and weighted conditional means retain the same
descent calculation. Finite termination then follows if each plan is
chosen at a vertex, since the transportation polytope has finitely
many vertices.

For a split plan let $I$ be the random reference grid index and
$X$ its matched observation. The discrete LOT map is
$\bar F(I)=\mathbb E[X\mid I]$. For a list map $m$ its score is
\[
 \mathbb E|X-m(I)|^2=\mathbb E|X-\bar F(I)|^2+
                        \mathbb E|\bar F(I)-m(I)|^2 .
\]
Only the second term enters the gradient. Dropping the first from
the score would invalidate the upper bound. In scalar equal-weight
lists the row means are increasing in distinct reference levels by
whole-row exchange, and similarly for columns. Within ties order by
the corresponding means, leaving the opposite means unchanged.
Sorting an updated list thus decreases or preserves its loss by the
rearrangement inequality, as in \eqref{lot:gain}.

The full Cartesian output is a product as a probability measure.
A scatter plot based on a fresh subsample need not itself factor.
Suppose the two scalar input blocks lie in closed intervals of lengths
$R_1,R_2$. Let $F_{h,k}$ be the infimum squared cost over the uniform
$h$ by $k$ family. A nearest product $Q_*$ has marginals in the same
intervals by \eqref{eq:bary}. Averaging each marginal quantile on
$h$ and $k$ equal rank intervals, respectively, yields a product
$R$ in the family. By \eqref{eq:allproducts} at $Q_*$ and the rank
approximation bounds,
\[
 0\le F_{h,k}-D(P)^2\le W_2^2(Q_*,R)
 \le \tfrac14(R_1^2/h+R_2^2/k).
\]
This controls the best grid representation. Termination alone gives
no bound on the difference from that best representation.


\section{Gaussian LOT projections and reference choice}
\label{g:sec}

Second moments determine a linear transformation whose output can be
tested for independence. When that test holds at the population level,
the transformation solves the full repair problem. Gaussian laws also
expose two different behaviors of LOT.
A fixed reference can produce a poor repair even for two scalar Gaussian
variables. Updating the reference to the last repair, on the other hand,
gives a globally convergent algorithm for positive definite Gaussian covariances. We derive both conclusions
from a decomposition of the cost that retains the full law of the residual.

Write $G_A=\mathcal N(0,A)$, let $\mathfrak P$ denote the operation of
keeping the diagonal blocks of a matrix and zeroing the other blocks, and
let $\operatorname{tr}$ denote trace. Here the blocks can be any fixed
partition of the coordinates, with independence required across all blocks.
We center the input and all candidate laws. This loses no minimizers,
since translating a product preserves independence and the squared cost
splits into the squared difference of means and the centered cost.
For $H\succ0$, write $\|v\|_H^2=v^\top Hv$ and let $W_{2,H}$ use this
quadratic cost. We use $H_\# P$ for pushforward by a linear map.

\subsection{An exact residual identity}

\begin{proposition}[Separation of the quadratic part]\label{g:residual}
Let $P$ be centered with covariance $A$, possibly singular, and take any
$H\succ0$ with $\mathfrak P(H)=I$. Put $M=H^{-1}$ and $R=M_\# P$.
For any centered $Q$ with block diagonal covariance, in particular any
centered product,
\begin{equation}\label{g:identity}
 W_2^2(P,Q)=\operatorname{tr}\big((I-M)A\big)+W_{2,H}^2(R,Q).
\end{equation}
Thus if $R$ is a product, it is the unique optimal repair, even among
laws with only the block covariance constraint.
\end{proposition}
\begin{proof}
For any $H\succ0$ and $M=H^{-1}$, direct expansion gives
\begin{equation}\label{g:complete}
 |x-y|^2=x^\top(I-M)x+y^\top(I-H)y+\|Mx-y\|_H^2 .
\end{equation}
Under the assumptions of the proposition, the second term integrates to
$\operatorname{tr}((I-H)\operatorname{Cov}(Q))=0$. As $M$
is invertible, pushing the first coordinate of a coupling through $M$
gives a bijection between the two sets of couplings. Taking infima proves
the identity. Its residual is a squared metric, which gives uniqueness.
\end{proof}

For example, let $U,V$ be independent centered vectors of arbitrary
finite second moments and let $\|C\|_{\mathrm{op}}<1$. Observations
$(U+CV,C^\top U+V)$ have optimal repair $\mathcal L(U,V)$ by taking
$H$ with identity diagonal blocks and upper right block $C$. The result
covers discrete and heavy-tailed factors. It also gives a perturbation
bound that does not require the perturbed source to have a linear model.

\begin{corollary}[Stability at an exactly unmixed law]\label{g:stable}
Suppose $R$ in Proposition~\ref{g:residual} is a product. For any
centered $P'$ with $\delta=W_2(P,P')$ and $m=\|M\|_{\mathrm{op}}$,
\[
 W_2^2(P',R)-D(P')^2 \le m\delta^2,\qquad
 W_2(Q',R)\le 2m\delta+\sqrt{m\varepsilon}
\]
for every centered product $Q'$ with $W_2^2(P',Q')\le D(P')^2+\varepsilon$.
\end{corollary}
\begin{proof}
Use the same $H$ in \eqref{g:identity} for $P'$ and set $R'=M_\#P'$.
Pushing forward an optimal coupling of $P'$ and $P$ yields
$W_{2,H}^2(R',R)\le m\delta^2$, since $MHM=M$. The first bound follows
by dropping the infimum of the nonnegative residual. For the second,
$W_{2,H}^2(R',Q')\le W_{2,H}^2(R',R)+\varepsilon$. Apply the triangle
inequality and $W_2\le\sqrt m\,W_{2,H}$.
\end{proof}

\subsection{A nonlinear certificate from an optimal potential}

The same comparison can be made without assuming an exactly linear
transport. Suppose we are given a candidate product $R$ and an optimal
map from $R$ to $P$. The blockwise conditional means of the map provide a residual.
The Hessian of its potential controls the interpretation of that residual.
We allow a constant cross-block interaction of arbitrary strength subject
to positive definiteness.

\begin{theorem}[Nonlinear optimality and an error bound]\label{g:nonlinear}
Let $U\sim R$ be a centered product, let $P$ be centered and suppose
$P=(\nabla\varphi)_\#R$ for $\varphi\in C^2(\mathbb R^d)$. Suppose that
for a constant $H\succ0$ with $\mathfrak P(H)=I$ and numbers $m>\eta\ge0$,
\begin{equation}\label{g:curvature}
 mI\preceq \nabla^2\varphi(u)\preceq H+\eta I
 \qquad\text{for all }u\in\mathbb R^d.
\end{equation}
For each block set
\[
 h_i(U_i)=\mathbb E[(\nabla\varphi(U))_i-U_i\mid U_i],
 \qquad s^2=\sum_i\mathbb E|h_i(U_i)|^2 .
\]
For every centered product $Q$, putting $d_Q=W_2(R,Q)$ gives
\begin{equation}\label{g:nlgrowth}
 W_2^2(P,Q)-W_2^2(P,R)\ \ge\ (m-\eta)d_Q^2-2s d_Q .
\end{equation}
In particular
\[
 s^2\le W_2^2(P,R)-D(P)^2\le\frac{s^2}{m-\eta}.
\]
Thus $s=0$ certifies $R$ as the unique global minimizer, and every minimizer
lies within $2s/(m-\eta)$ of $R$ in $W_2$.
\end{theorem}

\begin{proof}
Write $\psi(u)=\varphi(u)-|u|^2/2$ and denote the Bregman divergence by
$B_\varphi(v,u)=\varphi(v)-\varphi(u)-\langle\nabla\varphi(u),v-u\rangle$.
The Hessian bounds ensure at most quadratic growth of the potentials
and at most linear growth of their gradients. Strong monotonicity gives
an inverse of $\nabla\varphi$ on its image, with Lipschitz constant $1/m$.
For $x=\nabla\varphi(u)$ one has
\[
 |x-v|^2-|x-u|^2=2B_\varphi(v,u)-2\big(\psi(v)-\psi(u)\big).
\]
Taking $v$ with law $R$ first proves optimality of the coupling
$(\nabla\varphi(U),U)$, by cancellation of the two potential integrals.
Lifting any coupling from $P$ to $Q$ through the inverse map and using
$2B_\varphi(v,u)\ge m|v-u|^2$ now yields
\begin{equation}\label{g:psi}
 W_2^2(P,Q)-W_2^2(P,R)
 \ge m d_Q^2-2\left(\int\psi\,dQ-\int\psi\,dR\right).
\end{equation}

To bound the last term we may choose a different coupling. Take $(U,V)$
to have independent block pairs $(U_i,V_i)$, each an optimal coupling of
the corresponding marginals of $R$ and $Q$. Then $L=V-U$ has centered
independent blocks and $\mathbb E|L|^2=d_Q^2$. Taylor's formula gives
\begin{align*}
 2\mathbb E[\psi(V)-\psi(U)]
 &\le 2\mathbb E\langle\nabla\psi(U),L\rangle
       +\mathbb E[L^\top(H-I+\eta I)L]\\
 &= 2\sum_i\mathbb E\langle h_i(U_i),L_i\rangle+\eta d_Q^2
 \le 2s d_Q+\eta d_Q^2.
\end{align*}
Indeed $\mathbb E[(\nabla\psi(U))_i\mid U_i,V_i]=h_i(U_i)$ because
the other $U_j$ are independent of this pair. The off-diagonal
quadratic terms have zero mean since $\mathbb E[L_iL_j^\top]=0$ for
$i\ne j$, and $\mathfrak P(H-I)=0$. Substitution in \eqref{g:psi} proves
\eqref{g:nlgrowth}. Minimizing the quadratic lower bound proves the
upper bound on the gap. For the lower bound, the random vector with
blocks $U_i+h_i(U_i)$ has product law. Coupling it to $\nabla\varphi(U)$
decreases the displayed optimal coupling cost at $R$ by exactly $s^2$,
by conditional orthogonality. The claim about minimizers follows by
setting the left side of \eqref{g:nlgrowth} nonpositive.
\end{proof}

For instance take independent scalar $U_1,U_2$ symmetric about zero
with finite second moments and
\[
 \varphi(x,y)=\tfrac12(x^2+y^2)+cxy+\epsilon\sin x\sin y,
 \qquad |c|+2|\epsilon|<1 .
\]
The Hessian of $\sin x\sin y$ has eigenvalues $\cos(x+y)$ and
$-\cos(x-y)$. With $H$ the Hessian of the quadratic part,
\eqref{g:curvature} holds for $m=1-|c|-|\epsilon|$ and $\eta=|\epsilon|$.
Symmetry makes both conditional residuals vanish. Hence the product
of the latent variables is the unique repair of the nonlinear mixture
$(U_1+cU_2+\epsilon\cos U_1\sin U_2,\,
  U_2+cU_1+\epsilon\sin U_1\cos U_2)$.
The certificate requires the global curvature bounds in
\eqref{g:curvature}. A small regression residual alone does not verify
these bounds.

\subsection{Computing a sharp covariance bound}

For $A,B\succ0$ let
\[
 T_B=B^{-1/2}(B^{1/2}AB^{1/2})^{1/2}B^{-1/2},\qquad
 D_B=\mathfrak P(T_B),\qquad \Phi(B)=D_B B D_B .
\]
Dependence on $A$ is implicit. The unique positive definite solution of
$T_B B T_B=A$ is the displayed $T_B$, by uniqueness of the positive
square root. It maps $G_B$ optimally to $G_A$. Indeed, for $H=T_B$ the first two
terms on the right of \eqref{g:complete} have fixed integrals across
couplings, while $x=T_By$ makes the last term vanish.
This gives the classical Gaussian formula
\citep{g:dl,g:bj}
\begin{equation}\label{g:bures}
 F(B):=W_2^2(G_A,G_B)=\operatorname{tr}(A+B)
 -2\operatorname{tr}\big((B^{1/2}AB^{1/2})^{1/2}\big).
\end{equation}
For block diagonal $B$, if $U\sim G_B$ then regressing each block of
$T_BU$ on the corresponding block of $U$ gives $D_BU$. Thus $\Phi(B)$
is exactly the covariance produced by solving the product LOT problem
at reference $G_B$ with target $G_A$.

\begin{lemma}[Spectral bounds for the full update]\label{g:box}
Let $aI\preceq A\preceq bI$ with $0<a\le b$. For every positive
definite block diagonal $B$,
\begin{equation}\label{g:spec}
 a\sqrt{\frac{\lambda_{\min}(B)}{\lambda_{\max}(B)}}\,I
 \preceq \Phi(B)\preceq \mathfrak P(A)\preceq bI .
\end{equation}
In particular $[a^2/b,b]$ is an invariant interval for the eigenvalues.
\end{lemma}
\begin{proof}
Writing $O=T_B-D_B$, the diagonal blocks of $OBD_B$ and $D_BBO$
vanish, so $\mathfrak P(A)-\Phi(B)=\mathfrak P(OBO)\succeq0$.
For the lower bound, order preservation by the positive square root gives
$T_B\succeq\sqrt a\,B^{-1/2}$. Taking diagonal blocks and then inverses
gives $D_B^{-1}\preceq a^{-1/2}B^{1/2}$. Consequently
\[
 \|B^{-1/2}D_B^{-1}\|_{\mathrm{op}}
 \le
 \|B^{-1/4}\|_{\mathrm{op}}
 \|B^{-1/4}D_B^{-1}B^{-1/4}\|_{\mathrm{op}}
 \|B^{1/4}\|_{\mathrm{op}}
 \le \frac{1}{\sqrt a}
 \left(\frac{\lambda_{\max}(B)}{\lambda_{\min}(B)}\right)^{1/4}.
\]
Indeed $\Phi(B)^{-1}=(B^{-1/2}D_B^{-1})^\top(B^{-1/2}D_B^{-1})$,
so the square of the left side equals $\|\Phi(B)^{-1}\|_{\mathrm{op}}$.
This argument avoids squaring a matrix order between noncommuting factors.
\end{proof}

\begin{theorem}[Optimal covariance and the remaining dependence]\label{g:sharp}
Let $A=\operatorname{Cov}(P)$ be as in Lemma~\ref{g:box}. There is a
unique positive definite block diagonal $B_*$ with $D_{B_*}=I$.
It satisfies $aI\preceq B_*\preceq bI$. With $H=T_{B_*}$, $M=H^{-1}$,
$R=M_\#P$ and $d_A^2=\operatorname{tr}(A-B_*)$, one has
\begin{align}
 \operatorname{Cov}(R)&=B_*,\qquad d_A^2=F(B_*), \nonumber\\
 \lambda_{\min}(H)D(R)^2
 &\le D(P)^2-d_A^2\le \lambda_{\max}(H) D(R)^2 .
 \label{g:gap}
\end{align}
The covariance bound $D(P)^2\ge d_A^2$ is attained exactly when $R$ is
a product. In particular $G_{B_*}$ is the unique closest product to
$G_A$ among \emph{all} product laws.
\end{theorem}
\begin{proof}
The compact convex set of block diagonal matrices between $(a^2/b)I$
and $bI$ is mapped continuously into itself by $\Phi$. Brouwer's theorem
gives a fixed point $B_*$. If $D\succ0$ and $DB_*D=B_*$, then
$(B_*^{1/2}DB_*^{1/2})^2=B_*^2$ and uniqueness of the positive
square root gives $D=I$. The lower bound
$D_{B_*}\succeq\sqrt a\,B_*^{-1/2}$ now implies $B_*\succeq aI$.
We have $A=HB_*H$, so $MAM=B_*$ and
$\operatorname{tr}(MA)=\operatorname{tr}(B_*H)=\operatorname{tr}(B_*)$.
For $G_A$, the transformed law $G_{B_*}$ is a product. By
Proposition~\ref{g:residual}, it is the unique minimizer. Every other
solution of $D_B=I$ would give the same law and hence the same $B$.
For general $P$ use the upper and lower eigenvalue bounds in the
weighted cost of \eqref{g:identity} and take infima. Products are weakly
closed, so $D(R)=0$ is equivalent to independence.
\end{proof}

The usual covariance lower bound \citep{g:gel} leaves open how to detect
its slack. Here this can be done using only a comparison with prescribed
marginals. Set $R^\otimes=\bigotimes_i R_i$ and
$\Delta=W_2(R,R^\otimes)$. By \eqref{eq:baseline},
$\Delta^2\le 2 D(R)^2$. Therefore \eqref{g:gap} and
\eqref{g:identity} give
\begin{equation}\label{g:bracket}
 d_A^2+\tfrac12\lambda_{\min}(H)\Delta^2
 \ \le\ D(P)^2\ \le\ W_2^2(P,R^\otimes)\
 \le\ d_A^2+\lambda_{\max}(H)\Delta^2 .
\end{equation}
In particular a nonlinear dependence with zero cross-covariance can
still produce a strictly positive lower bound.

For exactly two blocks there is a direct formula. Let
$J=\operatorname{diag}(I,-I)$ and let $S$ be the unique positive definite
matrix with $SAS=JAJ$. Then
\begin{equation}\label{g:mirror}
 M=\tfrac12(I+S),\qquad B_*=MAM,\qquad
 d_A^2=\tfrac14 W_2^2(G_A,G_{JAJ}).
\end{equation}
Indeed both $JSJ$ and $S^{-1}$ transport $JAJ$ back to $A$ by
positive definite congruence, so $JSJ=S^{-1}$. Thus $JMJ=MS^{-1}$, giving
$J(MAM)J=MAM$ and $JM^{-1}J=2I-M^{-1}$. These are precisely the two
block conditions in Theorem~\ref{g:sharp}. For $X\sim G_A$ the maps $S$
and $M$ are optimal, and $X-MX=(X-SX)/2$, proving the cost formula.
Geometrically the repair of a Gaussian lies halfway to its reflection
in the second block.

\subsection{Refreshing the reference without eigenvalue clipping}

Averaging conjugations by independent block signs gives $\mathfrak P$.
Since $B^{1/2}$ is block diagonal, $\mathfrak P(B^{1/2}T_B B^{1/2})
=B^{1/2}D_B B^{1/2}$. Thus $\Phi$ is the invariant matrix iteration
of \citet[Thm.~1]{g:brt} for this group. Their bound is already
dimension-free when invariant matrices commute. In general it involves
$\det(\mathfrak P(A))/\det(A)$, which can grow exponentially in the
dimension even at fixed $\kappa$ (repeat a correlated two-coordinate
example, grouping all first and all second coordinates separately).
For the related barycenter problem, \citet[Prop.~D.1]{g:sra} also
controls the gap by the squared step using a determinant-dependent
spectral bound. \citet{g:af} obtains the dimension-free contraction
factor $1-\kappa^{-3/2}$ with spectral clipping.

We give a dimension-free bound for the unmodified unit step from any
positive definite start. A comparison matrix agrees with the iterate
on its extreme eigenspaces. The diagonal part of the step on these
eigenspaces controls the price of that agreement. A weighted quadratic
comparison then bounds the remaining error.

\begin{theorem}[Convergence of refreshed Gaussian LOT]\label{g:linear}
Assume $0<a\le b$ and $aI\preceq A\preceq bI$. Let $\kappa=b/a$ and take any
positive definite block diagonal $B_0$. Set $B_{t+1}=\Phi(B_t)$,
$s_t=\|(I-D_{B_t})B_t^{1/2}\|_F^2$, and $e_t=F(B_t)-F(B_*)$. Then
\begin{equation}\label{g:linearbound}
 s_t\le e_t\le 2\kappa s_t,\qquad
 e_{t+1}\le \left(1-\frac{1}{2\kappa}\right)e_t,\qquad
 W_2^2(G_{B_t},G_{B_*})\le\sqrt\kappa\, e_t .
\end{equation}
If $(a^2/b)I\preceq B_0\preceq bI$, for instance $B_0=\mathfrak P(A)$,
one may replace $2\kappa$ by $\min\{2\kappa,\kappa^{3/2}\}$ throughout.
\end{theorem}
\begin{proof}
Suppress $t$ and write $B=B_t$, $T=T_B$, $D=D_B$, $E=I-D$.
The coupling $(TU,DU)$ for $U\sim G_B$ gives
\[
 F(\Phi(B))\le\mathbb E|TU-DU|^2=F(B)-s_t
\]
because $\mathbb E\langle (T-D)U,(D-I)U\rangle
=\operatorname{tr}((T-D)B(D-I))=0$. Since $D\succ0$, the step also has
the intrinsic interpretation $s_t=W_2^2(G_B,G_{\Phi(B)})$. This proves the descent
bound and $s_t\le e_t$. The last inequality of \eqref{g:linearbound}
follows from \eqref{g:identity} with $P=G_A$, $Q=G_B$, and
$H=T_{B_*}\succeq\sqrt a\,B_*^{-1/2}\succeq\kappa^{-1/2}I$.

\emph{A weighted comparison.}
Choose any positive definite block diagonal competitor $C$ and any
symmetric $Z$ with
$\operatorname{tr}(Z(C-B))=\operatorname{tr}(E(C-B))$.
Couple $X\sim G_A$ optimally to $Y\sim G_C$ and put
$U=T^{-1}X\sim G_B$ and $h=Y-U$. Subtract \eqref{g:complete} at $y=U$
from that identity at $y=Y$, with $H=T$ and $x=X$. The expected
quadratic-form difference in $y$ equals
$\operatorname{tr}((I-T)(C-B))=\operatorname{tr}(Z(C-B))$, whence
\[
 F(C)-F(B)=\mathbb E\big[h^\top Z(Y+U)+h^\top T h\big].
\]
Here $Y$ and $U$ need not be independent. With $v=Z(Y+U)$,
\[
 h^\top T h+h^\top v
 \ \ge\ \sqrt a\,|B^{-1/4}h|^2+(B^{-1/4}h)^\top B^{1/4}v
 \ \ge\ -\frac{|B^{1/4}v|^2}{4\sqrt a}.
\]
Moreover $(Y+U)(Y+U)^\top\preceq2(YY^\top+UU^\top)$ pointwise.
Taking expectations gives
\begin{align}
 F(B)-F(C)
 &\le \frac{1}{4\sqrt a}\,\mathbb E\|B^{1/4}Z(Y+U)\|^2 \nonumber\\
 &\le \frac{1}{2\sqrt a}\operatorname{tr}\big(ZB^{1/2}Z(C+B)\big).
 \label{g:upper}
\end{align}
On the invariant interval of Lemma~\ref{g:box}, choose $C=B_*$ and
$Z=E$. Then $C+B\preceq 2bI$ and $B^{1/2}\preceq(\sqrt b/a)B$,
which give $e_t\le\kappa^{3/2}\operatorname{tr}(E^2B)=\kappa^{3/2}s_t$.

\emph{Splitting the spectrum.}
For the unrestricted estimate set $\gamma=2+\sqrt3$, so
$\gamma+\gamma^{-1}=4$ and $(\gamma^2+1)/(\gamma-1)^2=2$.
Let $L$ project onto the eigenspaces of $B$ outside
$[a/\gamma^2,\gamma^2 b]$ and $N=I-L$. Both projections are block
diagonal. Take
\[
 C=NB_*N+LBL,\qquad Z=NEN .
\]
Since $NB=BN$, the two compressions defining $C$ are positive
definite on complementary subspaces and $C-B=N(B_*-B)N$.
Thus $C$ is positive definite and block diagonal, and cyclicity of
trace verifies the condition on $Z$, even if $N$ and $B_*$ do not
commute. Work in an orthonormal eigenbasis
of $B$ with eigenvalues $\lambda_i=x_i^2$, $x_i>0$. Use
$\mathcal J$ for indices retained by $N$ and $\mathcal O$ for those
retained by $L$. The two portions of the step used below satisfy
\[
 s_{\rm in}=\sum_{i,j\in\mathcal J}\lambda_j E_{ij}^2,\qquad
 s_{\rm out}=\sum_{i\in\mathcal O}\lambda_i(1-D_{ii})^2,\qquad
 s_{\rm in}+s_{\rm out}\le s_t .
\]

\emph{Cost of replacing the extreme eigenspaces.}
Take independent $Y_*\sim G_{B_*}$ and $U\sim G_B$. The pair
$(Y_*,NY_*+LU)$ couples $G_{B_*}$ to $G_C$. By \eqref{g:identity},
\begin{align*}
 F(C)-F(B_*)
 &\le \operatorname{tr}\big(T_{B_*}L(B_*+B)L\big)
 =\operatorname{tr}\big(L(B_*+B)L\big)\\
 &\le \sum_{i\in\mathcal O}(b+\lambda_i).
\end{align*}
The equality holds because $\mathfrak P(T_{B_*})=I$ and the other
factor is block diagonal. The lower bound $D\succeq\sqrt a\,B^{-1/2}$
and the diagonal estimate $x_i^2D_{ii}^2\le
\sum_j x_j^2 D_{ij}^2=(DBD)_{ii}\le b$ give
$\sqrt a/x_i\le D_{ii}\le\sqrt b/x_i$.
For $x_i<\sqrt a/\gamma$,
\[
 \frac{b+x_i^2}{x_i^2(1-D_{ii})^2}
 \le\frac{b+a/\gamma^2}{a(1-1/\gamma)^2}\le 2\kappa .
\]
For $x_i>\gamma\sqrt b$ the same ratio is bounded by
$(1+\gamma^{-2})/(1-1/\gamma)^2=2$.
Thus $F(C)-F(B_*)\le 2\kappa s_{\rm out}$.

\emph{Cost on the remaining eigenspaces.}
Inside the range of $N$ we have $NCN\preceq bN$. Therefore
\eqref{g:upper} and symmetry of $E$ give
\begin{align*}
 F(B)-F(C)
 &\le \frac{1}{2\sqrt a}\sum_{i,j\in\mathcal J}
    E_{ij}^2 x_i(b+x_j^2)\\
 &=\frac{1}{4\sqrt a}\sum_{i,j\in\mathcal J}
    E_{ij}^2 (x_i+x_j)(b+x_i x_j).
\end{align*}
Put $v=\sqrt{x_i x_j}$. Then $(x_i+x_j)v\le(x_i+x_j)^2/2
\le x_i^2+x_j^2$. The convex function $b/v+v$ on
$[\sqrt a/\gamma,\gamma\sqrt b]$ takes its maximum at an endpoint.
The endpoint values are $\gamma b/\sqrt a+\sqrt a/\gamma$ and
$(\gamma+\gamma^{-1})\sqrt b$. Thus
\[
 \frac{(x_i+x_j)(b+x_i x_j)}{x_i^2+x_j^2}
 \le b/v+v\le (\gamma+\gamma^{-1})b/\sqrt a .
\]
Since $\sum_{i,j\in\mathcal J}E_{ij}^2(x_i^2+x_j^2)=2s_{\rm in}$,
it follows that $F(B)-F(C)\le 2\kappa s_{\rm in}$. Adding the two
bounds proves $e_t\le 2\kappa s_t$. The descent inequality then gives
the stated contraction.
\end{proof}

The projection $L$ is only used in the proof. An implementation can
stop once $2\kappa s_t$ is below a prescribed squared-cost tolerance.
For $e_0>\varepsilon>0$, at most
$\lceil 2\kappa\log(e_0/\varepsilon)\rceil$ updates suffice to make
$e_t\le\varepsilon$. This estimate holds regardless of the number
and dimensions of the blocks.

\paragraph{When does a single LOT fit suffice?}
Fix $U\sim G_B$, $T=T_B$, $D=D_B$ and write $J(f)=\mathbb E|TU-f(U)|^2$.
Identify matrices with linear maps. The marginal initialization is
$RU$ for the optimal block diagonal transport $R$ from $G_B$ to
$G_{\mathfrak P(A)}$. A degree-one
correction $(DR^{-1}-I)RU$ already gives the exact fit $DU$.
Vector blocks in general require full matrix coefficients. Higher powers or
refitting from $DU$ at the same source cannot lower $J$.

The fit is globally optimal exactly when $TD=DT$. Indeed, in this
case $TD^{-1}\succ0$ has identity diagonal blocks and transports
$G_{DBD}$ to $G_A$, so Proposition~\ref{g:residual} applies.
Conversely, if $DBD=B_*$, orthogonality gives
$J(D)=\operatorname{tr}(A-B_*)=F(B_*)$.
Thus the common-reference coupling is optimal and its map $TD^{-1}$
must be symmetric. In this case $TD^{-1}=T_{B_*}$ by uniqueness, so taking $S=D$
gives $B=S^{-1}B_*S^{-1}$ with $S$ commuting with $T_{B_*}$.
Conversely every $B=S^{-1}B_*S^{-1}$ with $S\succ0$ block diagonal commuting with
$T_{B_*}$ works, since then $T_B=T_{B_*}S$ and $D_B=S$.

\paragraph{A stopping rule for an inexact LOT fit.}
At each refreshed source $B=B_t$, accept any square-integrable block
map $f$ and $\epsilon\ge0$ with $B_{t+1}=\operatorname{Cov}(f(U))+
\epsilon I\succ0$ and, for a fixed $0<\rho\le1$,
\[
 J(I)-J(f)-d\epsilon\ \ge\ \rho\,[J(I)-J(D)]=\rho s_t .
\]
Here $d=\sum_i d_i$. Replace $(TU,f(U))$ by a centered
Gaussian pair with the same joint covariance, then add independent
$G_{\epsilon I}$ noise to the second component. This yields a Gaussian
product target and costs at most $J(f)+d\epsilon$. Since $J(I)=F(B)$ and $e_t\le2\kappa s_t$ for every such $B$,
we obtain $e_{t+1}\le(1-\rho/(2\kappa))e_t$.
For $f(U)=(1-\eta)U+\eta DU$, $0<\eta\le1$, take $\epsilon=0$ and
$\rho=\eta(2-\eta)$ by \eqref{eq:lotproj}. This is precisely one
coefficient gradient step of size $\eta$ on $J/2$ from the identity
in orthonormal block Hermite features of $B^{-1/2}U$ containing every
linear term. The Gram matrix is identity and the optimum is linear,
so higher degrees stay zero. For nonlinear fits the guarantee uses
the Gaussian replacement at every step.

\begin{corollary}[Unprojected covariance barycenters]\label{g:bary}
Let $A_i\succeq0$ be a finite family with at least one positive
definite member and positive weights $w_i$ summing to one. Set
\[
 a_i=\lambda_{\min}(A_i),\quad b_i=\lambda_{\max}(A_i),\qquad
 a=\Big(\sum_i w_i\sqrt{a_i}\Big)^2,\quad
 b=\Big(\sum_i w_i\sqrt{b_i}\Big)^2,\quad \kappa=b/a .
\]
For $B\succ0$ let $T_{i,B}$ be the positive semidefinite solution of
$T_{i,B}BT_{i,B}=A_i$, given by the same square-root formula as
$T_B$ with $A_i$ in place of $A$. Define
\[
 \bar F(B)=\sum_i w_i W_2^2(G_{A_i},G_B),\qquad
 \bar T_B=\sum_i w_i T_{i,B}.
\]
There is a unique minimizer $B_*$ of $\bar F$ over positive semidefinite
matrices, with $aI\preceq B_*\preceq bI$. From arbitrary $B_0\succ0$
the iteration $B^+=\bar T_B B\bar T_B$ of \citet{g:ae} satisfies
the estimates of Theorem~\ref{g:linear}, including its refinement
on $[(a^2/b)I,bI]$, with $F,D_B$ replaced by $\bar F,\bar T_B$ and
no block restriction.
\end{corollary}
\begin{proof}
First assume all $a_i>0$. We have $\bar T_B\succeq\sqrt a\,B^{-1/2}$
and
\[
 \|\bar T_B B^{1/2}\|_{\mathrm{op}}
 \le\sum_i w_i\|T_{i,B} B^{1/2}\|_{\mathrm{op}}
 =\sum_i w_i\sqrt{b_i}=\sqrt b.
\]
The proof of Lemma~\ref{g:box} gives the same invariant interval.
Brouwer's theorem yields $aI\preceq B_*\preceq bI$ with
$\bar T_{B_*}=I$. Apply \eqref{g:complete} to optimal pairs from
$G_{A_i}$ to $G_B$ with $H=T_{i,B_*}$. The $y$ terms cancel after
averaging. The residuals vanish at $B_*$, and
$T_{i,B_*}\succeq\sqrt{a_i/b}\,I$ gives, for any $B\succeq0$,
\[
 \bar F(B)-\bar F(B_*)\ge
 \sum_i w_i\sqrt{a_i/b}\,W_2^2(G_B,G_{B_*})
 =\kappa^{-1/2}W_2^2(G_B,G_{B_*}).
\]
For descent, couple all $T_{i,B}U$ to $\bar T_BU$ with $U\sim G_B$
and use the weighted variance identity about their mean.

For \eqref{g:upper} let $(X_i,Y_i)$ be optimal pairs from $G_{A_i}$
to $G_C$, and set $U_i=T_{i,B}^{-1}X_i$. Take $E=I-\bar T_B$ and
a symmetric $Z$ with $\operatorname{tr}((Z-E)(C-B))=0$.
In the weighted sum of the quadratic-form differences we may replace
$I-T_{i,B}$ by $Z_i=\sqrt{a_i/a}\,Z$, because $\sum_iw_i Z_i=Z$.
Completing the square separately as above yields
\[
 \bar F(B)-\bar F(C)\le
 \sum_i\frac{w_i}{2\sqrt{a_i}}\operatorname{tr}
 \big(Z_i B^{1/2} Z_i(C+B)\big)
 =\frac{\operatorname{tr}\big(ZB^{1/2}Z(C+B)\big)}{2\sqrt a}.
\]
For the extreme eigenspaces use the same independent $Y_*,U$ as in
Theorem~\ref{g:linear}, coupling $T_{i,B_*}Y_*$ to $NY_*+LU$.
By \eqref{g:complete} the averaged excess of these costs over
$\bar F(B_*)$ is $\operatorname{tr}(\bar T_{B_*}L(B_*+B)L)$.
Since $\bar T_{B_*}=I$, both spectral comparisons now apply verbatim.

Finally replace $A_i$ by $A_i+\epsilon I$. The effective bounds
converge to $a>0$ and $b$, so the minimizers have a positive definite
subsequential limit. Continuity of Gaussian transport costs passes
the growth inequality to the limit for every $B\succeq0$, proving
uniqueness and convergence of the minimizers. The square-root formula
for $T_{i,B}$ is continuous for $A_i\succeq0$, $B\succ0$.
The same lower bound on $\bar T_B$ keeps each iterate positive
definite, so the general one-step estimates pass to the limit.
On the invariant interval the stronger estimate follows directly
from the limiting comparison \eqref{g:upper} with $C=B_*$, $Z=E$.
\end{proof}

The effective bounds can be used in place of common bounds on the
input spectra. For example, rescaling each $A_i$ by a different
positive scalar leaves $\kappa$ at most the largest individual
condition number for positive definite inputs. These averaged
square-root bounds also appear after Theorem~3 in the conference
version of \citet{lit:alt}. Their
\href{https://arxiv.org/abs/2106.08502v3}{revised Theorem~3}
uses $\sum_i w_i b_i$ as the upper bound for damped gradient descent.
The argument here concerns the deterministic unit step.

\begin{remark}[Orthogonal symmetries]
For $A\succ0$ the argument also applies to the projection of
\citet{g:brt} for a compact group of real orthogonal matrices.
Use normalized Haar
measure on the group and replace the weighted family by the orbit
$gAg^\top$. All sums in Corollary~\ref{g:bary} become integrals of
continuous functions on a compact set. The average objective is
invariant under conjugation by the group, so its unique minimizer is
invariant. Starting with invariant $B$, the update uses
$\int gT_Bg^\top\,dg$, by uniqueness of the positive transport matrix.
It preserves invariance. On this set the average objective is exactly
$F(B)$, since orthogonal maps preserve quadratic cost.
\end{remark}

A numerical check of the one-step inequalities uses 336 random
positive definite matrix problems in
dimensions $2,4,8,16$, with seven condition numbers from $1.0001$ to
$100$ and two starts per problem. For both the block update and the
three-input barycenter, no contraction inequality failed at the tested
precision. The largest scaled discrepancy across the identities and
inequality checks was below $4.7\times10^{-13}$ in the archived run.
The barycenter checks use a common input spectral interval and an
approximate stationary point. These tests do not certify the inequalities
in exact arithmetic.

\subsection{Two scalar variables and failure of fixed-reference descent}

Let $A=\left(\begin{smallmatrix}p&c\\c&q\end{smallmatrix}\right)\succ0$,
$\delta=\sqrt{pq-c^2}$ and
$K=\left(\begin{smallmatrix}p&\delta\\\delta&q\end{smallmatrix}\right)$.
Parameterize a centered Gaussian product $Q(u)$ by its positive standard
deviations $u=(u_1,u_2)^\top$. The cost and the fitted standard deviations
at reference $\sigma=Q(r)$ are respectively
\begin{equation}\label{g:scalar}
 W_2^2(G_A,Q(u))=p+q+|u|^2-2\sqrt{u^\top Ku},\qquad
 f(r)=\frac{Kr}{\sqrt{r^\top Kr}} .
\end{equation}
For the first formula, $(\operatorname{tr}\sqrt C)^2
=\operatorname{tr}C+2\sqrt{\det C}$ for a positive two-by-two matrix.
For the second, put $L=\operatorname{diag}(r)$ and $C=LAL$. The fitted
standard deviations are $(\sqrt C)_{ii}/r_i$, and
$\sqrt C=(C+\sqrt{\det C}\,I)/\operatorname{tr}\sqrt C$ by
Cayley--Hamilton. The squared LOT objective at $Q(u)$ equals
$p+q-|f(r)|^2+|u-f(r)|^2$, by blockwise orthogonality.

Let $\lambda_+>\lambda_-\ge0$ be the eigenvalues of $K$ and $v_+$ its
positive unit leading eigenvector. Optimizing first over radius and then
direction gives $u_*=\sqrt{\lambda_+}\,v_+$ and
$D(G_A)^2=\lambda_-$, globally by Theorem~\ref{g:sharp}.
If $c\ne0$, $K$ is invertible and $f(r)=u_*$ holds exactly for
$r$ parallel to $v_+$. For example, $p=4$, $q=1$, $c=1.6$ give
$u_*\simeq(1.9841,0.6960)$, whereas $f((1,1)^\top)\simeq(1.9116,0.8087)$.
The true squared costs are $0.5791$ and $0.5948$. In contrast, refreshing
$r$ by $f(r)$ performs power iteration in direction. The tangent of
the angle to $v_+$ contracts by $\lambda_-/\lambda_+$ at every step,
and the radius converges by continuity and scale invariance of $f$.

For any bivariate $P$ with covariance $A$, including singular $A$,
the lower bound takes the form
\begin{equation}\label{g:scalarbound}
 D(P)^2\ge D(G_A)^2=\frac{p+q-\sqrt{(p+q)^2-4c^2}}{2}.
\end{equation}
Indeed $\operatorname{tr}K=p+q$ and $\det K=c^2$. For singular $A$ add
independent $G_{\epsilon I}$ noise to both laws and let $\epsilon$
decrease to zero, using that distance to a set is $1$-Lipschitz.
Uniqueness need not survive this limit. If $p=q=c>0$, then
$K=pI$ and \eqref{g:scalar} extends by continuity to show that every
$u>0$ with $|u|^2=p$ gives an optimal product for $G_A$.

\begin{proposition}[Unbounded deterioration from the marginal product]
\label{g:bad}
There are smooth Gaussian inputs and product Gaussian references for
which the segment in standard deviations from the product of the input
marginals to the LOT minimizer strictly decreases the LOT loss while the endpoint costs in
both $W_1$ and $W_2$ exceed their starting values by arbitrarily large
factors.
\end{proposition}
\begin{proof}
Take $s\ge2$, $p=s^2$, $q=1$, $c=\sqrt{s^2-1/100}$ and
$r=(s^{-4},1)^\top$. Then $\delta=1/10$ and the first coordinate of
$f(r)$ is at most $s^{-2}+1/10$. Along
$u(t)=(1-t)(s,1)^\top+t f(r)$ the squared LOT excess is exactly
$(1-t)^2|(s,1)^\top-f(r)|^2$.
The starting $W_2$ cost is at most $\sqrt 2$ by retaining the first
coordinate and replacing the second by an independent standard normal,
so the same holds for $W_1$. At the endpoint, testing with the
$1$-Lipschitz function $|x_1|$ yields
\[
 W_2\ge W_1\ge\sqrt{2/\pi}\,(s-s^{-2}-1/10).
\]
The ratio diverges. Both true distances are Lipschitz in $t$ by coupling
the products with common standard normals, so for large $s$ each has
positive derivative on a set of positive measure along this LOT descent.
\end{proof}

\paragraph{A single polynomial update can fail on bounded data.}
This discrepancy persists under the atomless compact support assumptions
of Section~\ref{sec:poly}. Let $Z_1,Z_2$ be independent draws from a
smooth compactly supported density of mean zero and variance one.
For $s\ge2$ take the reference input $U=(s^{-4}Z_1,Z_2)$ and
\[
 X=TU,\qquad T=\begin{pmatrix}s^2+1&s\\s&1\end{pmatrix}.
\]
Since $T\succ0$ it is the optimal map. Thus $b_1=(s^2+1)U_1$,
whereas the initial map $m_1$ has norm $\|X_1\|_2\ge s$.
Every power span of degree at least one contains $m_1$, so for
$0<\eta\le1$ the proposal is
$(1-\eta)m_1+\eta\operatorname{proj} b_1$ in this coordinate.
Its norm is at most $(1-\eta)\|X_1\|_2+\eta(s^2+1)s^{-4}$.
Rearrangement preserves this norm. The reverse triangle inequality
on the first coordinate gives $W_2(P,Q^+)\ge\eta(s-(s^2+1)s^{-4})$,
while $W_2(P,M(P))\le\sqrt{2(1+s^{-6})}$ by independently resampling
the second coordinate. The fitted increment is nonzero, hence the
LOT decrease is strict. The ratio diverges even for degree one.
A common rescaling puts both laws in a fixed bounded box without
changing the ratio.

\begin{proposition}[Order of the one-step bound]\label{g:slow}
The factor of order $\kappa$ relating $e_t$ to $s_t$ in
Theorem~\ref{g:linear} is necessary in general. The order of the
guaranteed relative decrease per step is also sharp, even with initial
spectrum in $[a,b]$. Both statements extend to Corollary~\ref{g:bary}.
\end{proposition}
\begin{proof}
Use \eqref{g:scalar} with $p=1$, $q=2$, $c=\sqrt{2-h^2}$, and
$u_0=(1,h)^\top$ as $h\downarrow0$. The eigenvalues of $A$ are
$a,b=(3\mp\sqrt{9-4h^2})/2$, hence $\kappa\sim9/h^2$ and
$B_0=\operatorname{diag}(1,h^2)$ has spectrum in $[a,b]$.
Here $\delta=h$ and
\[
 u_1=\frac{(1+h^2,3h)^\top}{\sqrt{1+4h^2}},\qquad
 \lambda_-=\frac{3-\sqrt{1+4h^2}}{2}.
\]
Thus $s_0=|u_1-u_0|^2=4h^2+O(h^4)$. In particular
$|u_1|^2=1+7h^2+O(h^4)$ and $u_1^\top K u_1=1+22h^2+O(h^4)$.
Substituting $u_0$ and $u_1$ into \eqref{g:scalar} and subtracting
$\lambda_-=1-h^2+O(h^4)$ gives
$e_0=1-2h^2+O(h^4)$ and $e_1=1-14h^2+O(h^4)$. Consequently
\[
 e_0/s_0\sim\kappa/36,\qquad 1-e_1/e_0\sim108/\kappa .
\]
For the equally weighted pair $A,JAJ$, reflection leaves the barycenter
objective unchanged and its unique minimizer must be diagonal. On the
diagonal cone the objective is $F$ and the mean transport matrix is
$(T_B+JT_BJ)/2=D_B$, giving the same example. These asymptotics
concern uniform single-step estimates. They give no lower bound
on the full iteration count or on the rate specifically from
$B_0=\mathfrak P(A)$.
\end{proof}


\section{Global lower bounds by replicating coordinates}\label{sec:cert}

A covariance test can miss dependence altogether. We construct two
linear relaxations to check the quality of a feasible repair. The first
couples many records. The second keeps only one record and repeats one
output coordinate. It is useful with many input observations and one
small output alphabet. Both constructions draw on symmetries of repeated
variables in causal compatibility \citep{inflation,wolfe}. The
one-list proof also uses the mutual information chain rule from
finite de Finetti bounds \citep{rp:bh,rp:bbfs}. Here the symmetry
applies to the output only. The key constraint on the transport plan
keeps the input law unchanged when we condition on the auxiliary list.

Use two blocks and an input with $I$ atoms $\xi_i$ of masses $p_i>0$.
Allow outputs in $A\times B$ with free probabilities on the two finite
sets. Put $c_{iab}=|\xi_i-(a,b)|^2$, let $C$ be the largest entry, and
let $F_{A,B}$ denote the optimal \emph{squared} cost. Write $F(P',Q')$
for minimum transport cost on these alphabets with both laws specified.
Changing either probability vector changes $F$ by at most $C$ times
its total variation distance. Indeed, keep the portion of an optimal
plan over the common mass of the changed marginal and couple the two
residual marginals arbitrarily. Reversing the roles gives the other
direction. Total variation is one half the $\ell^1$ distance.

\subsection{Replicating both blocks}

Take $m$ independent inputs of law $P$ and an arbitrary coupling to
outputs $(U_j,V_j)_{j=1}^m$. Require the \emph{output marginal} to be
invariant under any permutation of the $U$ list and, independently, any
permutation of the $V$ list. The coupling itself need not have this
invariance. Let $L_m$ be the minimum expected cost per pair. The integer
subscript distinguishes this squared cost from the LOT distance $L_\sigma$.

\begin{theorem}[Two lists and a transportation program]\label{thm:replicas}
The values $L_m$ increase weakly to $F_{A,B}$. For $m\ge2$,
\begin{equation}\label{eq:repbound}
 0\le F_{A,B}-L_m\le
 \frac C2\left(\sqrt{\frac{I-1}{m}}+
       \sqrt{\frac{(|A|-1)(|B|-1)}{m-1}}\right).
\end{equation}
Let $i$ be an input histogram of size $m$, $j$ an output contingency table
of size $m$, and $(r,s)$ its marginal counts. Write $p^{(m)}$ for the
multinomial mass function. Then $L_m$ equals
\begin{align}
 &\min_{g,w\ge0}\ \sum_{i,j} F(i/m,j/m)g_{ij}, \nonumber\\
 &\sum_j g_{ij}=p^{(m)}(i),\quad
 \sum_i g_{ij}=w_{rs}h(j\mid r,s),\quad
 h(j\mid r,s)=\frac{\prod_a r_a!\prod_b s_b!}{m!\prod_{ab}j_{ab}!}.
 \label{eq:histlp}
\end{align}
\end{theorem}
\begin{proof}
Independent copies of any feasible single-record plan are feasible at
every order. Randomly deleting one simultaneous position preserves
expected cost and yields feasibility at the previous order. Given the
marginal counts the two output lists are independent uniform permutations,
since their orbit is the Cartesian product of the two sets of lists.
There are $m!/\prod_{ab}j_{ab}!$ list pairs with table $j$, out of
$(m!/\prod_a r_a!)(m!/\prod_b s_b!)$ with those margins. Their ratio
gives $h$, and $\sum_{rs}w_{rs}=1$ follows by summing the constraints.
Every realization pays at least the empirical
transport cost. Conversely, given $i,j$ drawn from $g$, choose an optimal
matching of the expanded lists and jointly permute its positions uniformly.
Such a matching attains $F(i/m,j/m)$ by the assignment representation.
This produces the correct uniform input given its type and the uniform
joint output given its table. Mixing with $h$ gives separate symmetry.

For fixed $r,s$ put $\alpha=r/m,\beta=s/m$. Conditional only on
these margins, $j_{ab}$ is hypergeometric with $s_b$ successes among
$m$ positions and $r_a$ draws. Then
$\mathbb E[j_{ab}/m]=\alpha_a\beta_b$ and sampling without replacement
gives variance $\alpha_a(1-\alpha_a)\beta_b(1-\beta_b)/(m-1)$.
Sum standard deviations and use
$\sum_a\sqrt{\alpha_a(1-\alpha_a)}\le\sqrt{|A|-1}$. The expected
total variation error from the product is bounded by the second term
of \eqref{eq:repbound} without $C$. The multinomial input gives the
first term in the same manner. Apply the cost continuity bound to
$F(i/m,j/m)$ and $F(P,\alpha\otimes\beta)\ge F_{A,B}$, and average.
This uses the unconditional multinomial law for $i$ and requires no
independence between $i$ and the margins.
\end{proof}

Among margin pairs with positive optimal $w$, one has product cost at
most $L_m$ plus the right side of \eqref{eq:repbound}. Evaluating their
costs is optional. A lower bound combined with any independently obtained
feasible product already gives a certificate. There are
$\binom{I+m-1}{m}$ input types and $\binom{|A||B|+m-1}{m}$ tables.
These counts motivate the next reduction.

\subsection{A single input and one exchangeable list}

Consider instead a joint law of $(\xi,U,V_1,\ldots,V_m)$ satisfying
\begin{equation}\label{eq:onelaw}
 \xi\sim P,\quad \xi\ \perp\ (V_2,\ldots,V_m),\quad
 \mathcal L(U,V_1,\ldots,V_m)
 \text{ is symmetric in the }V\text{ positions}.
\end{equation}
Minimize $\mathbb E|\xi-(U,V_1)|^2$ and denote the infimum by $J_m$.
A feasible product plan extends by drawing independent extra copies of
its second marginal. Dropping the last position proves
$J_m\le J_{m+1}\le F_{A,B}$. Neither constraint requires independence
between the entire output list and the input.

\begin{theorem}[One list and bounds independent of alphabet size]\label{thm:one}
For finite alphabets,
\[
 0\le F_{A,B}-J_m\le C\sqrt{\frac{\log |A|}{2m}}.
\]
For compact input support and compact output sets $A,B$, define
$F_{A,B}$ and $J_m$ by the same optimizations over probability measures.
If the first input block and $A$ lie in a common $q$-dimensional cube
of Euclidean diameter $R$, then
\[
 0\le F_{A,B}-J_m\le R^2\sqrt{q\log(2)/m}.
\]
For an interval of length $R$ the upper bound improves to $R^2/(2\sqrt m)$.
\end{theorem}
\begin{proof}
Expose the list in reverse order. Let $\mathcal H_t$ be generated by the last
$t$ entries and put $\mu_t=\mathcal L(U\mid\mathcal H_t)$ for
$0\le t\le m$, with the first sigma field trivial. For $t<m$ the
conditional law of $\xi$ is $P$. Given $\mathcal H_t$, the pair
$(U,V_1)$ has the same conditional law as $(U,V_{m-t})$. We can keep
$V_1$ and resample $U$ so that the output becomes
$\mu_t\otimes\mathcal L(V_1\mid\mathcal H_t)$.
Indeed, couple $\nu_t=\mathcal L(U\mid\mathcal H_t,V_1)$ to $\mu_t$,
and draw $U'$ from the coupling conditional on the realized $U$ and
$(\mathcal H_t,V_1)$. We retain $(\xi,V_1)$. For either correction cost
below the coupling can be selected measurably. On compact spaces the
$W_1$ optimizers have a closed graph with compact sections
\citep[Theorem~18.18]{c:kechris}, and the finite case is immediate.
For each $t$, almost every conditional plan given $\mathcal H_t$ is thus
feasible for the original input law and some product, so
\[
 F_{A,B} \le \mathbb E|\xi-(U',V_1)|^2.
\]
We need no product property after mixing these plans. By the list
symmetry $(\nu_t,\mu_t)$ has the same law as $(\mu_{t+1},\mu_t)$.

For a discrete first coordinate use a maximal coupling. The expected
cost increase is at most $C\mathbb E\|\mu_{t+1}-\mu_t\|_{\rm TV}$.
With natural logarithms, Pinsker's inequality and the chain rule give
\[
 2\sum_{t=0}^{m-1}\mathbb E\|\mu_{t+1}-\mu_t\|_{\rm TV}^2
 \le\sum_{t=0}^{m-1}\mathbb E\,{\rm KL}(\mu_{t+1}\Vert\mu_t)
 =I(U;V_1,\ldots,V_m)\le\log |A|.
\]
Average over $t$, apply Cauchy--Schwarz and take the infimum over
\eqref{eq:onelaw}.

For a cube with center $c$, use a $W_1$-optimal coupling. The quadratic
terms of $U$ and $U'$ cancel in expectation because they have the same
law. With $\xi^1$ the first input block, the expected cost increment is
\[
 2\mathbb E\langle \xi^1-c,U-U'\rangle
 \le R\mathbb E |U-U'|= R\mathbb E W_1(\mu_{t+1},\mu_t).
\]
For an interval write $G_t(x)=\mu_t((-\infty,x])$.
For every $x$, $(G_t(x))$ is a bounded martingale and the sum of its
mean squared increments is at most $1/4$. Integrating the absolute
increments over the interval gives the one-dimensional $W_1$ distances.
Cauchy--Schwarz in time and probability thus bounds their average by
$R/(2\sqrt m)$. Multiplication by $R$ gives the interval claim.

For the general cube, let $\mu^{(j)}$ denote its vector of cell masses
after $j$ dyadic subdivisions in each direction, with a consistent rule
for assigning boundaries. The multiscale estimate
\[
 W_1(\mu,\nu)\le R\sum_{j\ge1}2^{-j}
 \|\mu^{(j)}-\nu^{(j)}\|_{\rm TV}
\]
follows by testing against any $1$-Lipschitz function on the cube.
Approximate it at successive cell centers, starting with the constant
value at $c$. The increments are bounded by $R\,2^{-j-1}$, the distance
from a child center to its parent. Integrating each increment against
$\mu-\nu$ costs at most this bound times twice the cell total variation.
Uniform convergence and Kantorovich--Rubinstein duality give the estimate.
Apply the entropy argument above to the level-$j$ cell of $U$, which
has at most $2^{qj}$ values. The average of the expected $W_1$ distances
is at most
\[
 R\sum_{j\ge1}2^{-j}\sqrt{qj\log(2)/(2m)}
 \le R\sqrt{q\log(2)/m},
\]
since $\sum_{j\ge1}j2^{-j}=2$ and $\sum_{j\ge1}2^{-j}=1$.
Average the cost increment and take the infimum over \eqref{eq:onelaw}.
\end{proof}

The bound is uniform in both alphabet sizes at fixed $q$ and $R$.
The explicit dimension factor grows as $\sqrt q$, and fixing the side
length instead of the diameter introduces another factor $q$ through
$R^2$. For finite alphabets one may evaluate all positive-probability
conditional products and retain the best. Only the history histogram
matters for these products. Symmetrizing the joint plan over the last $m-1$ positions
is harmless and leaves the cost unchanged. Let $s$ be their counts and $r$
the full list counts. Use variables $g_{sabi}$ for the mass of
$(s,U=a,V_1=b,\xi=\xi_i)$ and $w_{ar}$ for the mass of $(U=a,r)$.
With $e_b$ the unit count at $b$, the exact constraints are
\begin{equation}\label{eq:onelp}
 \begin{split}
 \sum_i g_{sabi}&=\frac{s_b+1}{m}w_{a,s+e_b},\qquad
 \sum_{ab}g_{sabi}=p_i\sum_{abl}g_{sabl},\\
 \sum_{ar}w_{ar}&=1,\qquad g,w\ge0.
 \end{split}
\end{equation}
The objective is $\sum_{sabi}c_{iab}g_{sabi}$. To see sufficiency,
randomize the tail uniformly given its counts, independently of all other
variables. The first equation restores full exchangeability of the output
list given $U$, and the second restores independence from the input
for the whole tail. For fixed $|B|$ there are $O(I|A||B|m^{|B|-1})$
variables. Either output block may be designated as the list.

\paragraph{Dual certificates with arbitrary prices.}
Take numbers $u_{si}$ and set $\bar u_s=\sum_i p_i u_{si}$. Then
\begin{equation}\label{eq:dual}
 \min_{a,r}\sum_{b:r_b>0}\frac{r_b}{m}
 \min_i\big(c_{iab}-u_{r-e_b,i}+\bar u_{r-e_b}\big)\ \le\ J_m .
\end{equation}
Subtracting centered prices leaves the objective unchanged by the second
equation of \eqref{eq:onelp}. First minimize over $i$, then over $w$.
This proves validity and, by LP duality applied to those equations,
optimizing the prices gives equality. Rounded prices can therefore be
used with exact arithmetic even if a numerical primal vector misses a
constraint.

\paragraph{Comparison with direct enumeration.}
For a small finite $B$, a simple alternative is to fix the second
marginal $\beta=r/m$ for every histogram $r$ of size $m$. Each fit is
an LP since the target masses $\alpha_a\beta_b$ are linear in the free
first marginal $\alpha$. Let $E_m$ be the least of these
$\binom{|B|+m-1}{m}$ values and $C_B=\max_{i,a,b,b'}|c_{iab}-c_{iab'}|$.
Then
\[
  E_m-\frac{C_B |B|}{4m}\le F_{A,B}\le E_m .
\]
Indeed, round $m\beta$ for an optimal product down and round up instead
at the $k$ largest fractional parts, where $k$ is the sum of the
fractional parts. This produces a histogram. The total variation change
is at most $(k-k^2/|B|)/m\le |B|/(4m)$, since the largest $k$ parts
sum to at least $k^2/|B|$. A maximal coupling of the second marginal
to its rounded version, applied independently of the first block given
the old second block, preserves the product and increases the cost by
at most $C_B$ times this change. Thus enumeration has a faster worst-case
guarantee for fixed $B$. The one-list LP supplies a lower bound directly,
without subtracting a mesh allowance. Neither method avoids the growth
of the number of histograms with $|B|$.

\subsection{From grids to continuous laws}\label{sec:transfer}

For rectangular grids containing the endpoints of each coordinate
interval of a bounding box for the input, let $h_j$ be the largest
spacing along coordinate $j$. Then
\begin{equation}\label{eq:round}
 F_{A,B}-\tfrac14\sum_j h_j^2\le D(P)^2\le F_{A,B}.
\end{equation}
A nearest product is supported in the box by Theorem~\ref{thm:resample}.
Independently round each coordinate to the two adjacent grid points with
probabilities preserving its conditional mean. The cross term in the
expected cost vanishes and the conditional variance in that coordinate
is at most $h_j^2/4$. Independence across blocks is preserved.
This argument rounds the \emph{output}. For a finite approximation
$\widehat P$ of an arbitrary input, the additional correction is in
distance units since $|D(P)-D(\widehat P)|\le W_2(P,\widehat P)$.

For example, if $J$ is a verified lower bound for the gridded problem at
$\widehat P$ with the grid box covering its support, $Q$ any feasible
product, and $W_2(P,\widehat P)\le\zeta$,
then
\[
 \left(\sqrt{(J-\tfrac14\sum_j h_j^2)_+}-\zeta\right)_+
 \le D(P)\le W_2(\widehat P,Q)+\zeta .
\]
A sequence of bounded finite approximations can be obtained by clipping
and quantizing, since the input has finite second moment. Taking finer
grids and, for each fixed grid, a sufficiently high order in either
hierarchy yields convergence to the unrestricted value with explicit
error terms. The extracted products also yield minimizing sequences by the same
triangle inequality. Bounded cost controls their second moments, hence
gives tightness. Each weak limit is a product by marginal convergence and
attains the infimum by lower semicontinuity. The hierarchy is expensive, particularly when
both output alphabets grow. We make no polynomial complexity claim in
all dimensions and resolutions.


\section{Conditional repair and the cost of changing a label}\label{c:section}

Write $U=(X,Y)\in\mathbb R^d$ and let $Z$ take values in a closed set
$S\subseteq\mathbb R^s$. For a joint law $P$ with finite second moment let
$\lambda=P_Z$ and $P_z=\mathcal L_P(U\mid Z=z)$. A target $Q$ satisfies
conditional independence (CI) when $Q_z$ is a product for $Q_Z$-almost
every $z$. We distinguish three policies for $Z$. One can choose its output
law freely, preserve its distribution, or leave each record's label unchanged.
The first two policies can both lead to arbitrarily cheap repairs even if every
$P_z$ has the same positive distance from independence.

\subsection{An exact relaxation for movable labels}

Use the ground cost $|u-u'|^2+\tau^2|z-z'|^2$ with $0<\tau<\infty$ and
write $W_{2,\tau}$ for the corresponding distance. Let $\mathcal M$ denote
the permitted set of output label marginals and $A$ the associated countable
set in the following table.
\[
\begin{array}{lll}
\toprule
\text{Policy}&\mathcal M&A\\
\midrule
\text{Free}&\mathcal P_2(S)&\{a\in S:a\text{ is isolated in }S\}\\
\text{Fixed marginal}&\{\lambda\}&\{a\in S:\lambda(\{a\})>0\}\\
\bottomrule
\end{array}
\]
Isolation refers to the allowed domain, even if some allowed labels never
occur under $P$. Its isolated points form a countable set by second
countability. Put
\[
 V_\tau=\inf_{Q:\ Q\text{ satisfies CI},\ Q_Z\in\mathcal M}W_{2,\tau}(P,Q).
\]
An assignment is any law $\gamma$ of $(U,Z,Z')$ with $(U,Z)\sim P$ and
$Z'$-marginal $\nu\in\mathcal M$. Write $R_a^\gamma=\mathcal L_\gamma(U\mid
Z'=a)$ and $\nu_a=\nu(\{a\})$. Terms with zero weight are always omitted.

Fix a countable $W_2$-dense dictionary $(\sigma_j)$ of absolutely
continuous products, for example by smoothing rational atomic block laws.

\begin{theorem}[Label assignment and conditional LOT residuals]\label{c:relax}
Under either policy,
\begin{align}
 V_\tau^2&=\min_\gamma\left\{\tau^2\mathbb E_\gamma|Z-Z'|^2+
    \sum_{a\in A}\nu_a D(R_a^\gamma)^2\right\},\label{c:assignment}\\
 \lim_{\tau\to\infty}V_\tau^2&=\sum_{a\in A}\lambda(\{a\})D(P_a)^2.
 \label{c:limit}
\end{align}
Equivalently the residual repair has the LOT representation
\begin{equation}\label{c:lotassign}
 V_\tau^2=\min_\gamma\inf_{j:A\to\mathbb N}
 \left\{\tau^2\mathbb E_\gamma|Z-Z'|^2+
 \sum_{a\in A}\nu_a L_{\sigma_{j(a)}}(R_a^\gamma)^2\right\}.
\end{equation}
The original infimum is attained exactly when some minimizing assignment
has a product conditional law of $U$ given $Z'=z'$ for $\nu$-almost every
$z'\notin A$. The ordinary $W_2$ closure of the feasible laws consists
precisely of those with allowed label marginal and product conditionals at
all positive-mass points in $A$.
\end{theorem}

The density phenomenon is known in CI testing \citep[Lemma~3.2]{c:nbw}.
We adapt distinct relabeling on perfect spaces
\citep[Lemma~4]{lit:boeken} and the approximation of plans by maps
on compact domains \citep[Theorem~1.32]{lit:plans}.
The distinction between input and assigned conditionals matters here.
$P_a$ enters the limit, whereas $R_a^\gamma$ in \eqref{c:assignment}
can include records arriving from other labels.

\begin{proof}
\emph{Closure.}
Suppose $H_n\Rightarrow H$ on $(U,Z')$, all with allowed label marginals.
At $a\in A$ of positive limiting mass, the restrictions to $Z'=a$
converge weakly as finite measures. Indeed for isolated $a$ one can test
with $f(u)\mathbf 1_{\{a\}}(z')$ for bounded continuous $f$. With fixed
marginal, replace the indicator by a continuous cutoff between zero and
one, equal to one at $a$ and supported in a ball of radius $r$. The error
is at most $\|f\|_\infty\lambda(\{0<|z-a|\le r\})$, uniformly in $n$.
Letting $r\downarrow0$ and normalizing by the converging masses gives
weak convergence of the conditionals. Products are weakly closed, proving
necessity for the closure claim.

Conversely suppose $H$ has product conditionals at these points. For fixed
$\nu=\lambda$, partition $S\setminus A$ into countably many Borel cells
of diameter at most $\varepsilon$. Within each positive-mass cell $C$, the
normalized restriction of $\lambda$ is atomless. There is a Borel function
$g_C$ taking this restriction to $H(U\in\cdot\mid Z'\in C)$, by the
isomorphism of standard atomless probability spaces with the unit interval
modulo null sets and the Borel representation of a probability by a
uniform random variable. Use
$U=g_C(Z')$ on $C$ and retain the original atomic fibers. The resulting
law is CI. Couple it with $H$ by matching the cell and $U$ exactly, then
drawing the two labels from their respective conditional laws. The ground
distance is at most $\tau\varepsilon$.

Under the free policy, retain finitely many isolated positive-mass fibers
and the entire restriction to nonisolated labels, normalizing the retained
law. As the finite sets increase, this converges in $W_2$ by convergence
of the measures and second moments. Approximate the nonisolated part,
if nonempty, by a finite atomic measure of the same mass supported on
pairs with nonisolated labels. Such approximations follow by truncation
and partition into small cells using representatives in the retained set.
Perturb each label in this finite approximation by at most $\varepsilon$ within
$S$ so that the new labels are distinct and avoid the retained isolated
labels. Each neighborhood contains infinitely many choices. All the new
fibers are point masses. This proves sufficiency for the closure claim,
since every fixed $\tau>0$ yields the ordinary $W_2$ topology.

\emph{Value and attainment.}
Given a coupling to a feasible $Q$, forget $U'$ to obtain $\gamma$.
Write $J_\tau(\gamma)$ for the objective in \eqref{c:assignment}.
Conditioning on $Z'=a$ bounds the feature cost there from below by
$D(R_a^\gamma)^2$. Thus the total cost is at least
$J_\tau(\gamma)+\mathbb E[|U-U'|^2\mathbf 1_{\{Z'\notin A\}}]$.
Conversely, given $\gamma$,
keep $U'=U$ off $A$ and at each positive-mass $a\in A$ draw $U'$ from
an optimal coupling of $R_a^\gamma$ with a nearest product, conditionally
on $U$. The cost is the displayed objective and the target has finite
second moment since $D(R)^2\le\int |u|^2\,dR(u)$. It lies in the
closure just identified. Taking a distance to a set or to its closure
gives the same result, so $V_\tau^2=\inf_\gamma J_\tau(\gamma)$.

For existence, bounded objective gives tightness since $(U,Z)\sim P$ and
$\mathbb E|Z'|^2\le 2\mathbb E|Z|^2+2J_\tau(\gamma)/\tau^2$.
Weak limits satisfy the marginal conditions by closedness of $S$ and
lower semicontinuity of second moments. At
each $a\in A$ of positive limiting mass, the preceding cutoff argument
gives weak convergence of $R_a^\gamma$ along a convergent sequence of
assignments. Their squared norms are uniformly integrable, since
$\int_{|u|>M}|u|^2\,dR_a^{\gamma_n}\le
2\mathbb E_P[|U|^2\mathbf 1_{\{|U|>M\}}]/\nu_a$ for all large $n$.
Thus convergence holds in $W_2$. Continuity of $D$, Fatou's lemma and
lower semicontinuity of the label cost give a minimizer. The construction
attains the original value when its unchanged fibers off $A$ are products.
Conversely, for any attaining $Q$ take an optimal coupling. The lower
bound forces its assignment to minimize $J_\tau$ and $U'=U$ off $A$,
giving necessity.

Finally the identity assignment gives the right side of \eqref{c:limit}
as an upper bound for every $\tau$. Along minimizing assignments with
$\tau\to\infty$, $Z'-Z\to0$ in mean square. The weak limit is therefore
the identity assignment, and lower semicontinuity of the atomic sum proves
the reverse bound. In fact $\tau^2\mathbb E|Z-Z'|^2\to0$ for minimizers,
since the sum alone has limit inferior at least the limiting total cost.
\emph{LOT representation.}
By Theorem~\ref{thm:lot},
$D(R)\le L_{\sigma_j}(R)\le W_2(R,\sigma_j)$, so the infimum
over $j$ equals $D(R)$ by density.
For each assignment, the finite-dictionary minima can be taken
separately on the countable set $A$. Their weighted sum converges by
domination by the first reference, since $\sum_a\nu_a\int|u|^2\,dR_a^\gamma\le
\mathbb E_P|U|^2$. This proves \eqref{c:lotassign} by
\eqref{c:assignment}. Equivalently one takes a supremum of the projected
squared norm in each fiber, since for the block projection $b$ in
Theorem~\ref{thm:lot} with input $R$,
$L_\sigma(R)^2=\int|u|^2\,dR-\|b\|_{L^2(\sigma)}^2$.
No dictionary entry is required to attain this supremum. The formula
keeps the outer assignment problem and the original attainment condition.
\end{proof}

In particular, for free labels in $\mathbb R^s$, $s\ge1$, or for a fixed
atomless marginal, $V_\tau=0$ for every finite penalty. Unless $P$ itself
satisfies CI there is no closest feasible law. The fixed-marginal
construction even preserves the unconditional joint feature law. It
encodes dependence in arbitrarily fine variations of the label.

\subsection{Keeping the same condition in both blocks}

When each record retains its label, the relevant distance for laws with
common marginal $\lambda$ is the fibered Wasserstein distance
\citep{c:peszek,c:chems}
\begin{equation}\label{c:wfib}
 W_{\rm fib}(P,Q)^2=\int W_2(P_z,Q_z)^2\,d\lambda(z).
\end{equation}
The fixed-endpoint identity below is standard
\citep[Proposition~1]{c:chems}. We give the selection argument also
for the variable endpoint constrained to be a product in each fiber.

\begin{theorem}[Measurable projection and fusion]\label{c:fib}
For $Q_Z=\lambda$ the minimum cost under $Z'=Z$ between $P$ and $Q$ is
$W_{\rm fib}(P,Q)^2$. For the corresponding CI repair problem,
\begin{equation}\label{c:fibvalue}
 D_{\rm fib}(P)^2
 :=\min_{Q:\ Q_Z=\lambda,\ Q\text{ satisfies CI}}W_{\rm fib}(P,Q)^2
 =\int D(P_z)^2\,d\lambda(z).
\end{equation}
Optimal products can be selected measurably. More generally, suppose
a product kernel $Q_z$ satisfies $W_2(P_z,Q_z)\le D(P_z)+e(z)$ almost
everywhere for some $0\le e\in L^2(\lambda)$. Its fusion
$Q(du,dz)=Q_z(du)\lambda(dz)$ then satisfies
\[
 W_{\rm fib}(P,Q)\le D_{\rm fib}(P)+\|e\|_{L^2(\lambda)}.
\]
\end{theorem}

\begin{proof}
Disintegrating a coupling supported on $Z=Z'$ gives the lower bound in
\eqref{c:wfib}. To select optimizers, equip all spaces of laws below
with their Polish $W_2$ topologies. A Borel probability kernel with finite
second moments is Borel into this topology, since the moment functional
is Borel for weak convergence. Modify exceptional fibers to $\delta_0$.
The graph of optimal couplings for varying pairs of marginals is closed
by continuity of the squared cost integral in $W_2$. Its sections are
compact by tightness and uniform integrability from the fixed marginals.
The Arsenin--Kunugui selection theorem \citep[Theorem~18.18]{c:kechris}
provides a Borel choice. Integrating these couplings gives equality.

The graph of nearest products is closed by continuity of $D$ and
closedness of the product class. At a fixed $R$, every nearest product
has second moment $\int |u|^2\,dR-D(R)^2$ by \eqref{eq:bary}.
Hence any sequence of them has a weakly convergent subsequence. Its
limit is a product and still optimal by lower semicontinuity of transport
cost, so it has the very same second moment. This gives $W_2$ compactness.
The same selection theorem gives a Borel optimal product with integrable
second moment, proving \eqref{c:fibvalue}. For an approximate kernel,
Minkowski's inequality gives the error bound, and the triangle inequality
through $P_z$ to $\delta_0$ gives an integrable second moment.
\end{proof}

\paragraph{Relation to weak transport.}
With fixed label marginal, condition an assignment on $Z'=z'$ and write
$\rho=\mathcal L_\gamma(U,Z\mid Z'=z')$. Before relaxation the infimum
is that of the integrated cost
$C(z',\rho)=\tau^2\int |z-z'|^2\,d\rho+D(\rho_U)^2$
by the preceding measurable selections. This continuous cost has at most
quadratic growth. Its lower semicontinuous convex envelope in $\rho$ is
the first term alone, by equality on point masses and density of finite
mixtures. Thus the fixed-marginal infimum in \eqref{c:assignment} also
follows from \citet[Theorem~3.9]{c:abp} applied to the atomless part
when nonzero, after normalization with its assigned $(U,Z)$ marginal
held fixed. The costs at atoms remain unchanged. The closure proof
additionally treats free marginals and characterizes attainment.

\begin{corollary}[Two-stage bicausal transport]\label{c:bicausal}
Order the variables as label first and features second. Even with free
output labels, the minimum squared bicausal transport cost to CI is
$D_{\rm fib}(P)^2$ for every $\tau>0$. A bicausal coupling to a CI law
within $\eta$ of this squared optimum has $\mathbb E|Z-Z'|^2\le\eta/\tau^2$.
\end{corollary}
\begin{proof}
In two stages, bicausality \citep{lit:adapt} requires that given
$(Z,Z')=(z,z')$ the feature marginals are $P_z$ and $Q_{z'}$.
Since $Q_{z'}$ is a product, the conditional feature cost is at least
$D(P_z)^2$. Integrating gives the bound
$D_{\rm fib}(P)^2+\tau^2\mathbb E|Z-Z'|^2$. The diagonal construction in
Theorem~\ref{c:fib} attains the first term with the second equal to zero.
\end{proof}

\paragraph{Fusing two pairwise transports.}
Suppose the fitted $(X,Z)$ and $(Y,Z)$ laws are
$\alpha_z(dx)\lambda(dz)$ and $\beta_z(dy)\lambda(dz)$, with finite
second moments. Take independent inputs $(V_X,V_Y,W)$ with absolutely
continuous laws $\sigma_X,\sigma_Y,\sigma_Z$ of finite second moment.
Use a single transported label in both conditional maps,
\begin{equation}\label{c:triangular}
 Z'=T_{\sigma_Z}^{\lambda}(W),\qquad
 X'=T_{\sigma_X}^{\alpha_{Z'}}(V_X),\qquad
 Y'=T_{\sigma_Y}^{\beta_{Z'}}(V_Y).
\end{equation}
Jointly measurable versions follow by selecting the optimal plans as
in Theorem~\ref{c:fib}, integrating over $z$, and taking the conditional
mean of the target given the label and reference input. Each selected
plan is concentrated on a map, so this recovers the map almost surely.
Given $Z'$, the two inputs remain independent with their original laws,
even when the label map is many-to-one. This yields the unique CI law
with both fitted pairs. For the original pairs the result is the
conditional marginal product. For a record at $Z=z$, keep $Z'=z$ and
use its optimal fiber coupling to achieve minimum cost. The triangular maps
in \eqref{c:triangular} generate the law and need not be jointly Brenier.

Averaging the label coordinates of two ordinary pairwise Brenier maps
can fail even with a shared input $W$. Take independent uniform inputs
on $[0,1]$ and map $(V_i,W)$ to $(H_i,H_i)$ for $i=X,Y$, where
$H_i=\mathbf 1_{\{V_i+W>1\}}$. Each map is the gradient of
$(v+w-1)_+$ and both output label laws are fair bits. Given
$(H_X+H_Y)/2=1/2$, an event of positive probability, the features are
opposite with either ordering equally likely.

\paragraph{The conditional LOT projection.}
To optimize both pairs, put $\sigma=\sigma_X\otimes\sigma_Y$ and
$F(z,v)=T_\sigma^{P_z}(v)$ in the direct integral
$\mathcal H_\sigma=L^2(\lambda;L^2(\sigma;\mathbb R^d))$.
Write $V=(V_X,V_Y)$. The orthogonal projection $B$ of $F$ onto the
closed subspace of maps $(g_X(z,v_X),g_Y(z,v_Y))$ satisfies
$B_i(z,V_i)=\mathbb E[F_i(z,V)\mid V_i]$ at fixed $z$.
By Theorem~\ref{thm:lot}, $B(z,\cdot)$ is the optimal map to the product
$\widehat Q_z=B(z,\cdot)_\#\sigma$. Its two factors can therefore
be fused by \eqref{c:triangular}. For any CI law $Q$ with marginal
$\lambda$, put $G_Q(z,v)=T_\sigma^{Q_z}(v)$. Blockwise optimality
and Pythagoras give
\begin{equation}\label{c:lotpyth}
 W_{\rm fib}(P,Q)^2\le\|F-G_Q\|_{\mathcal H_\sigma}^2
 =\int L_\sigma(P_z)^2\,d\lambda(z)+\|B-G_Q\|_{\mathcal H_\sigma}^2 .
\end{equation}
The inequality couples the two maps at the same $(z,v)$. Thus
$\widehat Q$ uniquely minimizes this LOT objective.

Use the dictionary of Theorem~\ref{c:relax}.
At each $z$ select the projection of least residual among the first $m$
references, breaking ties by the first index. The maps above ensure
measurability. The fused output satisfies
\[
 D_{\rm fib}(P)^2\le W_{\rm fib}(P,Q^{(m)})^2
 \le\int\min_{j\le m}L_{\sigma_j}(P_z)^2\,d\lambda(z)
 \longrightarrow D_{\rm fib}(P)^2 .
\]
Indeed $D(R)\le L_{\sigma_j}(R)\le W_2(R,\sigma_j)$, so density gives
pointwise convergence and the first squared upper bound is integrable.

\subsection{A sharp separation threshold for discrete labels}

For a purely atomic fixed marginal, \eqref{c:limit} equals
\eqref{c:fibvalue}. Uniformly separated labels yield a finite penalty
that already achieves this limit.

\begin{theorem}[Sharp threshold over bounded product domains]\label{c:sharp}
Suppose $U$ is supported in a compact convex product $K=K_X\times K_Y$
of diameter $B>0$, and distinct labels in $\operatorname{supp}\lambda$
have distance at least $\Delta>0$. For the fixed-marginal policy,
$\tau\Delta\ge B$ implies $V_\tau=D_{\rm fib}(P)$. If
$\tau\Delta>B$, every attaining coupling keeps the label fixed.
No smaller universal multiplier of $B$ suffices, even for two labels
and two-dimensional blocks.
\end{theorem}

\begin{proof}
Blockwise metric projection of the target into $K$ preserves CI
and can only lower cost. Consider any coupling to this projected target.
Keep its same-label part. At each label, the unused source and target
masses agree since both label marginals equal $\lambda$. Couple the
unused parts inside the label arbitrarily. Per unit of reassigned mass
this costs at most $B^2$, compared to at least $\tau^2\Delta^2$ before.
Indeed if $p_\ne=\mathbb P(Z\ne Z')$, the original cost is at least
$D_{\rm fib}(P)^2+(\tau^2\Delta^2-B^2)p_\ne$. The diagonal coupling
of Theorem~\ref{c:fib} attains $D_{\rm fib}(P)^2$.

For sharpness, let $K_X=K_Y$ be the convex hull of three vertices
$v_0,v_1,v_2$ of a unit equilateral triangle. Then $B=\sqrt{2}$.
Use $ij$ to denote $(v_i,v_j)$, take the law $q=(p,p,1-2p)$ on
these vertices, and put $T=q\otimes q$. At two equally likely labels
a distance $\Delta$ apart use the respective source laws
\[
 R_\pm=T\pm p^2(\delta_{11}-\delta_{00}),\qquad 0<p<1/2.
\]
Exchanging the excess atoms across labels attains $T$ at both and costs
$\tau^2\Delta^2p^2$ in total. We show that
$D(R_\pm)^2=(2+o(1))p^2$ as $p\downarrow0$. The upper bound follows by
moving the excess within the label. It suffices to consider $R_+$.

Take an optimal coupling from $R_+$ to a nearest product and set
$r=p^{1/4}<1/2$ for small $p$. Call a target coordinate bad if it lies outside all three
radius-$r$ vertex balls. For each coordinate the probability of being
bad, or of missing the ball of its source vertex, is at most
$2p^2/r^2=2p^{3/2}$. The corresponding source probabilities at
$v_0,v_1$ are $p-p^2,p+p^2$. Thus the target probability of each of
these two balls is $p+o(p)$ in either block. By target independence the
probability of arriving near $00$ (both corresponding balls) is
$p^2+o(p^2)$ and likewise for $11$. Since the source has no $00$,
arrival near $00$ requires at least one coordinate to move by $1-r$ or
more. The source has mass $2p^2$ at $11$. The target probability that
both coordinates are either bad or near $v_1$ is $p^2+o(p^2)$, again by
independence. Thus at least $p^2-o(p^2)$ of the mass from $11$ must
send one coordinate to a different vertex ball. These two lower bounds
can be added, since on their overlap both coordinates move at least
$1-r$. This gives the claimed asymptotic even for products with arbitrary
continuous support. For any $\tau\Delta<\sqrt{2}$ the exchange is strictly
cheaper for sufficiently small $p$.
\end{proof}

\paragraph{Mixed marginals can converge arbitrarily slowly.}
Keep the bounded product domain and fixed marginal, dropping separation.
Let $F=\sum_{a\in A}\lambda_a D(P_a)^2$ and $\lambda_a=\lambda(\{a\})$.
Then
\begin{equation}\label{c:mixedrate}
 0\le F-V_\tau^2\le B^2\sum_{a\in A}
 \min\big\{\lambda_a,\lambda(\{z:0<|z-a|<B/\tau\})\big\}.
\end{equation}
Indeed in any coupling of cost $C$ to a CI target projected into $K$,
refill just the atomic fibers as above. Their total feature cost is at
least $F$ and at most the old same-atom feature cost plus
$B^2\sum_{a\in A}\mathbb P(Z'=a,Z\ne a)$. Subtracting $C$ gives
\[
 F-C\le\sum_{a\in A}\mathbb E[(B^2-\tau^2|Z-a|^2)
 \mathbf 1_{\{Z'=a,\,Z\ne a\}}].
\]
Keeping the positive terms and bounding their mass by either marginal
gives \eqref{c:mixedrate}. The sum vanishes by dominated convergence.

Take $\lambda=(\delta_0+\mu)/2$ on $[0,1]$, with $\mu$ atomless.
At zero take $(X,Y)=(S_0,S_0)$ for a fair sign, elsewhere $(0,0)$.
Here $F=1/2$ by Theorem~\ref{thm:resample}. Exchange the labels of all
records in $(0,r]$, of mass $m=\mu((0,r])/2$, with equal mass from
zero, taking both signs equally and assigning each sign to a disjoint
half of this interval by $\mu$-mass. Set $Y'=0$ for records remaining
at zero and leave all other features unchanged. This gives CI at cost
at most $1/2-m+2\tau^2r^2m$. With $r=1/(2\tau)\le1$ the saving is
at least $m/2$. Thus for $\mu([0,r])=r^\alpha$, any $\alpha>0$,
\eqref{c:mixedrate} gives $F-V_\tau^2\asymp_\alpha\tau^{-\alpha}$ as
$\tau\to\infty$. Choosing $\mu([0,r])=1/\log(e/r)$ for $0<r\le1$
gives only logarithmic decay.

\subsection{How regularity limits the use of labels to encode features}\label{sec:lip}

The zero value in Theorem~\ref{c:relax} permits arbitrarily rapid
variation of the output law with the label. We now quantify the cost of
excluding that behavior in one model. This also distinguishes imposing
regularity on a repair from assuming regularity of the input in a
statistical estimation problem.

Let $Z$ be uniform on $[0,1]^s$, $s\ge1$, and let $S_0$ be an independent
fair sign. Take $(X,Y)=(S_0,S_0)$. Keep the uniform label marginal but
allow a change from $Z$ to $Z'$. Require the product kernel $Q_z$ of the
output features to satisfy $W_2(Q_z,Q_w)\le K|z-w|$ everywhere. Write
$A(K,\tau)$ for the infimum of the ordinary squared cost, with label
penalty $\tau^2|Z-Z'|^2$. The fixed-record answer is one by
Theorem~\ref{thm:resample}.

\begin{theorem}[Cost of a regular conditional repair]\label{thm:lip}
For $K,\tau>0$, with comparison constants depending only on $s$,
\begin{equation}\label{eq:lip}
 A(K,\tau)\asymp_s
 \min\{1,\ K^{-1}+(\tau/K)^{2/3}\}.
\end{equation}
A minimizing kernel exists. In particular, along $K\to\infty$ the
squared cost tends to zero exactly when $\tau/K\to0$.
\end{theorem}
\begin{proof}
Clipping the features to $[-1,1]$ preserves products, does not increase
the Lipschitz constant, and cannot increase cost. Compactness of the
space of probability laws on the clipped square, the Arzel\`a--Ascoli
theorem and closedness of products give compactness of the candidate
kernels for the uniform $W_2$ metric. Uniform convergence gives convergence
of the integrated laws by the common-label coupling. This gives existence.

\emph{Construction.} The constant kernel $\mathcal L(S_0,0)$ gives cost one.
Partition the first label coordinate into $N$ equal intervals. Within
each interval rescale the coordinate affinely to its left half for the
negative sign and to its right half for the positive sign. The output
label is still uniform. The mean squared change is $1/(12N^2)$.
The sign is now a deterministic alternating function of $Z'_1$. Around
each of its $2N-1$ jumps replace the step by a centered linear ramp of
width $w=2\sqrt 2/K$, keeping both output coordinates equal to the
result. The product of the two point masses has Lipschitz constant $K$.
If $w\le1/(2N)$, the integrated squared feature cost of each ramp is
$2w/3$, so the total cost is
\begin{equation}\label{eq:ramps}
 \frac{\tau^2}{12N^2}+(2N-1)\frac{4\sqrt 2}{3K}.
\end{equation}
Take $N=\lceil(\tau^2 K)^{1/3}\rceil$. If it violates the width
restriction, then $K^{-1}+(\tau/K)^{2/3}\ge N/K>1/(4\sqrt2)$, so the
constant kernel suffices up to a numerical factor. Otherwise substitution
gives the upper bound, including the case $N=1$.

\emph{Lower bound.} Consider a clipped feasible coupling with cost
$\epsilon$ and outputs $(X',Y',Z')$. Let $f(z)=\int x\,dQ_z(x,y)$.
It is $K$-Lipschitz by the coupling inequality. Conditional independence gives
\[
 \int\operatorname{Var}(X'\mid Z'=z)\,dz
 \le \mathbb E|X'-Y'|^2\le 2\epsilon,\qquad
 \mathbb E|f(Z')-S_0|^2\le6\epsilon .
\]
The last bound follows by inserting $X'$ and using the first bound.
Put $h(z)=\psi(f(z))$, where $\psi(t)=\max(-1,\min(1,2t))$ is
$2$-Lipschitz and fixes both signs. The set where $|f|\le1/2$ has
volume at most $24\epsilon$. Thus $|h|\le1$,
$\mathbb E|h(Z')-S_0|^2\le24\epsilon$, and
$\int|\nabla h|\le48 K\epsilon$. The gradient exists almost everywhere
and vanishes where $|f|>1/2$.

We balance variation against transport by smoothing, as in interpolation arguments for pattern formation \citep{c:co}. Here conditional independence supplies the variation bound. Reflect $h$ evenly in each
face and continue it periodically. Convolve with a smooth probability
density supported in a ball of radius $r\le1$ obtained by scaling a
fixed density. Call the result $h_r$. The gradient of the density has
$L^1$ norm $O_s(1/r)$, so $\operatorname{Lip}(h_r)\le C_s/r$.
Integrating translated differences along segments, the reflection
extends the gradient integral to the enlarged cube with a factor at
most $3^s$. Hence $\int |h_r-h|\le C_s r K\epsilon$.
The independence of $Z$ and $S_0$ gives $\mathbb E[S_0h_r(Z)]=0$.
The uniform marginal of $Z'$ and Cauchy--Schwarz now imply
\[
 1-\sqrt{24\epsilon}
 \le\mathbb E[S_0 h(Z')]
 \le C_s\left(rK\epsilon+\frac{\sqrt\epsilon}{\tau r}\right).
\]
For sufficiently small $\epsilon$ we also have $K\epsilon\ge c_s$.
Indeed $\mathbb E S_0=0$ gives
$\mathbb E[S_0 h(Z')]\le\int|h-\int h|\le C_s\int|\nabla h|$.
The last inequality follows by comparing two independent uniform
points one coordinate at a time and integrating each partial derivative.
Choose $r=C'_s\sqrt\epsilon/\tau$ with $C'_s$ large enough. When
$r\le1$, the smoothing inequality forces
$\epsilon^{3/2}\ge c_s\tau/K$. When $r>1$, $\sqrt\epsilon\ge c_s\tau$
and $K\epsilon\ge c_s$ give the same conclusion. Costs above the fixed
small threshold already dominate a constant times the truncated right
side of \eqref{eq:lip}.
\end{proof}

In the regime $K\to\infty$, $\tau/K\to0$, the construction satisfies
CI while the unconditional feature law converges in $W_2$ to the
original dependent law. When label changes have no substantive
interpretation, the bicausal or record-preserving formulation avoids
this behavior.

\section{Learning a conditional repair from samples}\label{c:estimation}

For continuously distributed labels the empirical law almost surely has
one point in every observed fiber. Its fiber repair cost is therefore zero,
regardless of the underlying dependence. We study a population guarantee
for a kernel learned by pooling nearby labels. The loss for an estimated
product kernel $\widehat Q_z$ is
\begin{equation}\label{c:loss}
 \mathcal E_P(\widehat Q)=
 \left(\int W_2(P_z,\widehat Q_z)^2\,d\lambda(z)\right)^{1/2}
 -D_{\rm fib}(P).
\end{equation}
This measures excess edit distance. It avoids imposing uniqueness of an
optimal target. Evaluation uses a fresh label from $\lambda$, so learning
the kernel does not require estimating the label marginal.

Assume $Z\in[0,1]^s$, $U\in[0,1]^d$ and, for some $H>0$ and
$0<\beta\le1$, a version of the conditionals satisfies
\begin{equation}\label{c:holder}
 W_2(P_z,P_w)\le H|z-w|^\beta,\qquad z,w\in\operatorname{supp}\lambda .
\end{equation}
Here $s\ge1$, and the design law $\lambda$ is arbitrary, possibly
singular. Binning under Wasserstein regularity also appears in testing
\citep{c:warren}. For distributional regression \citet{c:dmp} prove
consistency in general Wasserstein orders and minimax results for $W_1$.
For conditional generation \citet{c:park} allow unrestricted responses
for $W_1$, while their higher-order rates require response density bounds
and integrability conditions. Here atoms are allowed for $W_2$ and
the action is a product even when the conditional law is dependent.
Faster rates under separation are known for estimating a scalar
transport distance \citep{c:mnw,c:kw}. In our problem a learner must
choose the product itself. This distinction matters when two optimal
products respond differently to a small change of the input.

\paragraph{Learning in LOT coordinates.}
Within a label cell we can project the empirical joint embedding and
return the product generated by the fitted block maps. A fixed source
can leave a nonvanishing bias even with infinitely many observations.
We therefore separate statistical error from the cost of choosing a
reference and fitting its maps.

\subsection{A bound with separate computational error}

Partition the label cube into $m^s$ equal cubes of side $h=1/m$ with
a fixed boundary convention. For cell $C$ let $p_C=\lambda(C)$, and
form the empirical law $\widehat R_C$ of the features in that cell
from $n$ independent draws from $P$. Set it to $\delta_0$
if the cell is empty. On $C$ use a measurable product fit $\widehat Q_C$
satisfying
\[
 W_2(\widehat R_C,\widehat Q_C)\le D(\widehat R_C)+e_C,\qquad e_C\ge0 .
\]
The tolerance may be random. An upper bound on the achieved distance
minus a lower bound on the optimum provides a valid choice. For
$e_C=0$, use the measurable selector of Theorem~\ref{c:fib}.

\begin{theorem}[Histogram repair]\label{c:stat}
Let $a_d=\min\{1/2,2/d\}$ and $\ell_d(n)=\log(2+n)$ for $d=4$,
$\ell_d(n)=1$ otherwise. There is a constant $C_{d,s}$ such that
\begin{equation}\label{c:rate}
 \big(\mathbb E\mathcal E_P(\widehat Q)^2\big)^{1/2}
 \le C_{d,s}\left[
 Hh^\beta+\ell_d(n)^{1/2}(nh^s)^{-a_d/2}\right]
 +\left(\mathbb E\sum_C p_C e_C^2\right)^{1/2}.
\end{equation}
In particular, with exact cell projections the right side is of order
$n^{-\beta/(\max\{4,d\}\beta+s)}$ for $d\ne4$ and
$((\log(2+n))^2/n)^{\beta/(4\beta+s)}$ for $d=4$ with the corresponding
choice of bandwidth.
\end{theorem}

\begin{proof}
The distance to a fixed set is 1-Lipschitz. Thus, for $z\in C\cap
\operatorname{supp}\lambda$,
\[
 0\le W_2(P_z,\widehat Q_C)-D(P_z)
 \le 2W_2(P_z,\widehat R_C)+e_C .
\]
The reverse triangle inequality in \eqref{c:loss} and Minkowski give
\[
 \|\mathcal E_P(\widehat Q)\|_{L^2}
 \le 2\left(\mathbb E\sum_C\int_C
 W_2^2(P_z,\widehat R_C)\,d\lambda(z)\right)^{1/2}
 +\left(\mathbb E\sum_C p_Ce_C^2\right)^{1/2}.
\]
For $p_C>0$ let
$R_C$ be the population law of $U$ given $Z\in C$. Mixing optimal
couplings from $P_z$ to $P_w$ over $w$ in that cell yields
$W_2(P_z,R_C)\le Hs^{\beta/2}h^\beta$.

Given the count $N_C=k\ge1$, the cell observations have the law of $k$
independent draws from $R_C$ when listed in sample order. The compact
support case of \citep[Theorem~1]{c:fg} gives
\[
 \mathbb E[W_2(R_C,\widehat R_C)^2\mid N_C=k]
 \le C_d\ell_d(n)(k+1)^{-a_d}.
\]
Enlarging $C_d$ covers $k=0$. For the binomial count,
$\mathbb E[(N_C+1)^{-1}]=[1-(1-p_C)^{n+1}]/[(n+1)p_C]$.
Concavity first for the exponent $a_d$ and then for $1-a_d$ gives
\[
 \sum_{C:p_C>0}p_C\,\mathbb E[(N_C+1)^{-a_d}]
 \le n^{-a_d}\sum_C p_C^{1-a_d}
 \le (nh^s)^{-a_d}.
\]
Applying Minkowski to the bias and the cell sampling error now proves
\eqref{c:rate}. Take $h$ of order
$(\ell_d(n)n^{-a_d})^{1/(2\beta+sa_d)}$ to balance the terms, rounding
the reciprocal to an integer and truncating $h$ at one.
\end{proof}

\subsection{Minimax rates near and away from independence}

\begin{theorem}[Minimax excess distance and LOT reference selection]\label{c:lower}
Let $\mathcal H$ be the class in \eqref{c:holder} with fixed $H,\beta,s$
and fixed nonempty feature blocks. Set $r_n=n^{-\beta/(4\beta+s)}$.

\emph{(a) Full class.} For $d=2,3$,
\[
 \inf_{\widehat Q}\sup_{P\in\mathcal H}
 \big(\mathbb E_P\mathcal E_P(\widehat Q)^2\big)^{1/2}
 \asymp r_n ,
\]
where the infimum is over measurable product-kernel estimators. The
lower bound holds in every $d\ge2$ for uniform labels, both on CI laws
and, separately, on dependent laws with
$c_1 r_n\le D(P_z)\le c_2 r_n$ everywhere for suitable fixed
$0<c_1<c_2$. In this last lower bound, the two conditional marginals
can be supplied to the learner. For each $n$ they are common to all
alternatives and constant in $z$. Constants may depend on $H,\beta,s,d$.

\emph{(b) Fixed positive separation.} For $d=2,3$ and any fixed
$0<b_0\le1/8$, let
$\mathcal H(b_0)=\{P\in\mathcal H:D_{\rm fib}(P)\ge b_0\}$. Then
\[
 \inf_{\widehat Q}\sup_{P\in\mathcal H(b_0)}
 \big(\mathbb E_P\mathcal E_P(\widehat Q)^2\big)^{1/2}
 \asymp_{H,\beta,s,d,b_0} n^{-\beta/(2\beta+s)} .
\]
The lower bound holds with uniform labels even if every fiber is at
distance at least $1/8$ from independence. For varying $b_0$ in the
same interval the proof gives the upper bound
$O(\min\{r_n,(n b_0^2)^{-\beta/(2\beta+s)}\})$.
In both (a) and (b), the upper rates can be attained by selecting,
within each nonempty cell, the least LOT residual over a finite
dictionary of absolutely continuous product references and returning
its block projection. A finite transport-plan implementation also
attains these rates.
We do not claim a matching transition for all vanishing separations.
\end{theorem}

\begin{proof}
Theorem~\ref{c:stat} gives the upper bound in (a). For the lower
bounds it is enough to use one coordinate from each block and set the
rest to zero.

\paragraph{CI alternatives.}
We need a family of scalar distributions in which small changes in
probability can produce substantial transport cost while the path is
Lipschitz in $W_2$. For $0<\delta\le1/8$ and $|t|\le1$, let
\[
 M_t=\left(\frac{1-\delta}{2}+\delta t\right)\delta_0
     +\delta\,\operatorname{Unif}[0,1]
     +\left(\frac{1-\delta}{2}-\delta t\right)\delta_1 .
\]
Writing $b_t=(1-\delta)/2+\delta t$, its quantile is
$(v-b_t)/\delta$ clipped to $[0,1]$. Two such quantiles differ by at
most $|t-t'|$ on a set of length at most $3\delta$, and agree elsewhere.
For opposite extremes a full unit of displacement is required over a
quantile interval of length $\delta$. Hence
\begin{align}
 W_2(M_t,M_{t'})&\le\sqrt{3\delta}\,|t-t'|,\qquad
 W_2(M_1,M_{-1})^2\ge\delta,\label{c:bridge}\\
 \operatorname{KL}(M_t\Vert M_{t'})&\le C\delta^2|t-t'|^2 .\nonumber
\end{align}
The last inequality follows by bounding relative entropy by chi-square
divergence on the two endpoint masses, each at least $1/4$. The common
uniform component makes the first bound linear in $|t-t'|$ even as its
mass tends to zero.

Partition the uniform design into cubes $C_j$ of side
$h=1/\lceil n^{1/(4\beta+s)}\rceil$. On each cube let
$\psi_j(z)=\min\{1,4\,\operatorname{dist}(z,\partial C_j)/h\}$,
extended by zero outside. Assign independent signs $\theta_j$ with
equal probabilities, and write $t_\theta=\sum_j\theta_j\psi_j$.
This function is globally $4/h$-Lipschitz by restriction to line
segments and bounded by one. Take $\delta=c h^{2\beta}$ and let
$X\mid Z=z\sim M_{t_\theta(z)}$ and $Y=0$.
The map $x\mapsto(x,0)$ is isometric, so \eqref{c:bridge}
and $\min\{2,4|z-w|/h\}\le 4(|z-w|/h)^\beta$ give
\eqref{c:holder} for $c>0$ small enough.

For two sign vectors differing in one coordinate, the KL divergence
between their $n$-sample experiments is at most $Cnh^s\delta^2\le Cc^2$.
Indeed the two kernels differ on one cell of volume $h^s$, and appending
$Y$ by the same deterministic map preserves the divergence.
Choose $c$ so that the corresponding total variation distance is at most
$1/2$ by Pinsker's inequality. At any $z$ in the central subcube of side
$h/2$ decode $\theta_j$ by the closer of $M_{-1},M_1$ to the estimated
first marginal, with a fixed rule for ties. Pairing the two signs
with all other signs fixed, any
such decision has average error at least $1/4$. An error costs at least
$\delta/4$ in squared marginal $W_2$ by \eqref{c:bridge}. Projection to
a coordinate can only decrease transport cost. Integrating over the
central subcubes, of total volume $2^{-s}$, gives
\[
 \mathbb E_{\theta,\mathrm{data}} W_{\rm fib}(P,\widehat Q)^2
 \ \ge\ k_s\delta,\qquad k_s=2^{-s}/16 ,
\]
where the estimated kernel is joined to the uniform label law.

All fibers are products, hence $D_{\rm fib}(P)=0$.
The supremum over the signs is at least the prior average, and
$\sqrt\delta\asymp r_n$ proves the CI lower bound.

\paragraph{Local alternatives with the same marginals.}
For $p=1/2$, $B_p=\operatorname{Bernoulli}(p)$, $1\le t\le3$ and
$0<\delta\le 1/24$, put
\[
 A_t=B_p^{\otimes 2}+t\delta(\delta_0-\delta_1)^{\otimes2}.
\]
The binary formula gives $D(A_t)^2=t\delta$. We first show that
a common product $Q$ incurs a strictly positive sum of regrets for
$t_-=1$ and $t_+=3$. Choose either endpoint with equal probability,
then draw an optimal pair $(X,Y)\sim A_t$, $(U,V)\sim Q$ for that
endpoint. Under this mixture let $u=\mathbb E[X\mid U]$ and
$v=\mathbb E[Y\mid V]$. They are independent with means $1/2$,
and their joint law is the same under both endpoint choices, since $(U,V)$
has the same product law. By orthogonality and the binary inequality,
\[
 \epsilon:=\tfrac12\sum_{\pm}W_2^2(A_{t_\pm},Q)-2\delta
 \ \ge\ \mathbb E S,\qquad
 S=X(1-u)+Y(1-v)-XY+uv\ge0 .
\]
Indeed $\mathbb E[XY-uv]=2\delta$, and using $u,v$ as predictions
can only reduce the average loss.

Let $E=\{u\ge3/4,v\le1/4\}$ and $J=\{X=1,Y=0\}$. On $J$,
$S=1-u+uv\ge\max\{1-u,v\}$, so $\Pr(J\setminus E)\le4\epsilon$.
Checking the four bit pairs gives
$S\ge (1-u)X(1-v)$ and $S\ge v(1-Y)u$.
Conditioning respectively on $u$ and $v$ and using their independence
gives
\[
 \mathbb E[S\mid u]\ge (1-u)(u-1/2),\qquad
 \mathbb E[S\mid v]\ge v(1/2-v).
\]
Consequently $\Pr(E\setminus J)$ is at most
$\mathbb E[(1-u)\mathbf1_{u\ge3/4}+v\mathbf1_{v\le1/4}]
\le8\epsilon$. The two conditional probabilities of $J$ given the endpoint choice differ by $2\delta$
while those of $E$ agree. Averaging the mismatch over both signs gives
$\delta\le\Pr(E\triangle J)\le12\epsilon$. Hence
$\sum_{\pm} W_2^2(A_{t_\pm},Q)\ge (4+1/6)\delta$.

To obtain H\"older dependence on labels, let $\tau=10^{-6}$ and set
\[
 P_t^\circ=(1-\tau\delta)A_t+
       \tau\delta\,(\operatorname{Unif}[0,1]\otimes B_p).
\]
Both marginals are independent of $t$. Since
$W_2(P_t^\circ,A_t)\le\sqrt{2\tau\delta}$, we retain
$\sqrt{\delta}/2\le D(P_t^\circ)\le 2\sqrt{\delta}$. Define
$G_t(Q)=W_2^2(P_t^\circ,Q)-D(P_t^\circ)^2$. The triangle inequality
in the two-dimensional vector of distances gives, for any product,
\[
 \sum_{\pm}G_{t_\pm}(Q)
 \ge\delta\left[
 \left(\sqrt{4+1/6}-2\sqrt{\tau}\right)^2
 -\left(2+2\sqrt{\tau}\right)^2\right]
 \ge\delta/8 .
\]
On the four atoms the masses are bounded below in terms of $p$.
The continuous parts coincide, so the KL divergence between two such
laws is at most $C_p\delta^2|t-t'|^2$. Conditional on either value of
the second bit, the quantile of the first coordinate has a linear ramp
of width $\tau\delta$. Its starting probability changes by at most
$\delta |t-t'|/p$. As in \eqref{c:bridge}, the two quantiles differ
by at most $|t-t'|/(p\tau)$ on a set of length at most
$(\tau+2/p)\delta$. Matching the second bits therefore gives
$W_2(P_t^\circ,P_{t'}^\circ)\le C_{p,\tau}\sqrt{\delta}|t-t'|$.

Now take $P_z=P_{2+t_\theta(z)}^\circ$ with the same cells as
above, reducing $c$ in $\delta=ch^{2\beta}$ if needed. The H\"older
and total variation bounds follow as before. On each central subcube
decode by choosing the smaller of $G_{t_-}(\widehat Q_z)$ and
$G_{t_+}(\widehat Q_z)$. Break ties deterministically. An error incurs at least $\delta/16$ in the
true squared-cost regret. Thus
\[
 2^{-s}\delta/64
 \le\mathbb E_{\theta,\mathrm{data}}\!
 \left[W_{\rm fib}^2(P,\widehat Q)-D_{\rm fib}(P)^2\right]
 \le L^2+4\sqrt{\delta}L,
\]
where $L$ is the root mean squared excess distance under this prior.
The second inequality expands the square and uses Cauchy--Schwarz.
Consequently $L\gtrsim\sqrt{\delta}\asymp r_n$, even with both
conditional marginals known. This argument also applies with extra
coordinates fixed at zero, by projecting the estimated product onto
the two active coordinates.

\paragraph{Upper bound under separation.}
A bound uniform over all candidate products is needed because each
cell optimizer uses the same data for selection and fitting. Write
$K=[0,1]^d$ and let $R_m$ be the empirical law of $m\ge1$ draws from
a law $R$ on $K$. For $d<4$ we claim
\begin{equation}\label{c:fixedupper}
 \left\|\sup_{Q\in\mathcal P(K)}
 \left| W_2^2(R_m,Q)-W_2^2(R,Q)\right|\right\|_{L^2}
 \le C_d m^{-1/2}.
\end{equation}
Indeed, in the Kantorovich dual on $K$ one may take first potentials
$f(x)=|x|^2-g(x)$ with $g$ convex, $g(0)=0$, $|g|\le 2d$ and Lipschitz constant
$2\sqrt d$. This follows by taking a cost transform, a supremum of
affine functions with slopes $2y$, $y\in K$, for $g$, and shifting
constants. Thus the supremum in \eqref{c:fixedupper} is at most
$\sup_f |(R_m-R)f|$ over this fixed class. Both suprema are measurable
by separability and continuity. By \citet[Theorem~6]{c:bron}, the
logarithmic covering numbers in the uniform norm are
$O_d(\epsilon^{-d/2})$. For completeness, take successive nets of radii
$2^{-j}$, $j\ge0$. Each increment between consecutive approximants
has norm at most $3\cdot2^{-j}$ for $j\ge1$. Hoeffding's inequality,
a union bound over pairs within this distance and integration of the tail bound give an
$L^2$ norm of at most $C_d m^{-1/2}2^{-j}2^{jd/4}$ for the maximum
absolute empirical fluctuation of these increments. The finite initial
net contributes $O_d(m^{-1/2})$. Telescoping and summing by Minkowski
proves \eqref{c:fixedupper}.

Clip targets to $K$ coordinatewise, which preserves products and can
only improve the cost. Let $L_C$ be the supremum in
\eqref{c:fixedupper} for $(\widehat R_C,R_C)$, bounded by $d$ for an
empty cell. With $L=\sum_{C:p_C>0} p_C L_C$, conditioning on the counts and
using the binomial identity in Theorem~\ref{c:stat} gives
\[
 \|L\|_{L^2}^2\le\sum_{C:p_C>0}p_C\,\mathbb E L_C^2
 \le C_d \sum_{C:p_C>0}p_C\,\mathbb E[(N_C+1)^{-1}]
 \le C_d/(nh^s).
\]
Exact empirical projections satisfy
$W_2^2(R_C,\widehat Q_C)\le D(R_C)^2+2L_C$. Write
$B=Hs^{\beta/2}h^\beta$ and $D_0=D_{\rm fib}(P)$. Since
$W_2(P_z,R_C)\le B$ and $D(R_C)\le D(P_z)+B$ on the design support,
Minkowski gives
\[
 W_{\rm fib}(P,\widehat Q)\le B+\sqrt{(D_0+B)^2+2L},
 \qquad
 \mathcal E_P(\widehat Q)\le 2B+\min\{\sqrt{2L},L/b_0\}
\]
when $D_0\ge b_0>0$. Taking $h\asymp (n b_0^2)^{-1/(2\beta+s)}$
for $b_0\ge r_n$, and the bandwidth of Theorem~\ref{c:stat} otherwise (rounding the reciprocal to a positive integer),
gives a root mean squared bound of order
$\min\{r_n,(n b_0^2)^{-\beta/(2\beta+s)}\}$. In particular this yields
the asserted rate for fixed $b_0$.

\paragraph{Lower bound away from independence.}
Here the difficult decision is which of two different optimal products
to follow. We first construct a smooth path $P_t$ in the open unit
square. Write $C_t(Q)=W_2^2(P_t,Q)$ and $d_t=D(P_t)$. For some $c>0$
and all sufficiently small $t>0$, we will have $d_{\pm t}>1/8$ and
\begin{equation}\label{c:split}
 [C_t(Q)-d_t^2]+[C_{-t}(Q)-d_{-t}^2]\ge ct
 \qquad\text{for every product }Q .
\end{equation}
Both the linear order and the fact that $Q$ is common to the two
experiments are important.

Start from the compactly supported version of
Proposition~\ref{prop:sym}, with independent copies of a bounded, symmetric, unit-variance noise with smooth density and
scale $\epsilon$ sufficiently small. Apply $x\mapsto (1/2,1/2)+x/4$.
The resulting smooth density $p$ has support inside the open square and
$d_0\ge(1-\sqrt2\epsilon)/4>1/8$, by the fair-sign example and
the triangle inequality. It has two distinct nearest products $Q_1,Q_2$
since a unique one would preserve both symmetries. Their optimal maps
$T_1,T_2$ from $P_0$ therefore differ in $L^2(P_0)$. Choose a smooth
vector field $v$ compactly supported in $\{p>0\}$ such that
$A=\int\langle T_1-T_2,v\rangle p>0$, by density of smooth test
fields. Define $g=-\operatorname{div}(pv)$ and $p_t=p+tg$.
Since $\int g=0$ and $|g|\le C p$, these are densities for small
$|t|$, and comparison with chi-square divergence gives
$\mathrm{KL}(P_t\Vert P_u)\le C'|t-u|^2$.

For clarity, a coupling along this path is given by the flow $F_t$
from time zero of $v_t=pv/p_t$, extended by zero outside $\{p>0\}$.
These fields have common compact support and bounded derivatives.
Indeed $p$ is bounded below on the support of $v$.
Differentiating $p_t(F_t(x))\det DF_t(x)$ gives zero because
$\partial_t p_t+\operatorname{div}(p_t v_t)=0$. Thus
$(F_t)_\# P_0=P_t$, $W_2(P_t,P_u)\le C|t-u|$, and
$F_t(x)=x+tv(x)+O(t^2)$ uniformly. In particular $d_t>1/8$ locally.
For $X\sim P_0$, coupling $F_t(X)$ with $T_1(X)$ and $F_{-t}(X)$
with $T_2(X)$ gives
\[
 d_t^2+d_{-t}^2\le 2d_0^2-2tA+O(t^2).
\]
On the other hand, mixing plans to the same $Q$ yields
$C_t(Q)+C_{-t}(Q)\ge 2 C_0(Q)\ge 2d_0^2$, since
$(P_t+P_{-t})/2=P_0$. This proves \eqref{c:split}.

Use the same cubes and signs as above with
$h=1/\lceil n^{1/(2\beta+s)}\rceil$ and conditional laws
$P_{\eta t_\theta(z)}$, $\eta=c_0 h^\beta$.
The path bounds give \eqref{c:holder} for small $c_0$, and neighboring
experiments have divergence at most $Cnh^s\eta^2$, so their total
variation distance is at most $1/2$. Extra coordinates can be set to
zero and projected out of any estimate. Clip estimates to the cube,
which preserves products and only reduces cost. At any central point
of a cell decode its sign by the smaller of the two regrets
$C_{\pm\eta}(Q)-d_{\pm\eta}^2$ for the reported product at that point, breaking ties deterministically. The regrets are Borel by continuity in the product.
An error costs at least $c\eta/2$ in squared-cost regret by
\eqref{c:split}. The paired testing argument gives mean integrated
squared-cost regret at least $2^{-s}c\eta/8$. Dividing by the sum of
the two root costs, at most $2\sqrt d$, yields a lower bound of order
$\eta$ on mean excess distance and hence on root mean squared excess
distance. This proves the lower bound even when every fiber has
distance greater than $1/8$ from the products.

\paragraph{LOT reference selection at statistical accuracy.}
Fix a nonempty cell, write $\mu=\widehat R_C$ and let $0<\rho\le1$.
Take rectangular grids $G_i$ of mesh at most $u$ including the endpoints
in each block cube. Enumerate the product references $R$ with marginal
weights on $G_i$ in multiples of $1/M$. For each $R$ compute an optimal
plan $(U,X)$ from $R$ to $\mu$, regress $B_i=\mathbb E[X_i\mid U_i]$,
and score the fit $S_R=\mathcal L(B)$ by $J_R=\mathbb E|X-B|^2$.
Keep $S=S_R$ with least score. These are ordinary finite transport
solves followed by block averages. For fixed counts and references,
select the first optimal vertex in a fixed ordering of each transport
polytope and break score ties by index. This gives a measurable rule.

For a nearest product $Q_*$ to $\mu$, \eqref{eq:allproducts} gives
\[
 W_2^2(\mu,S)\le\min_R J_R\le\min_R W_2^2(\mu,R)
 \le D(\mu)^2+\min_R W_2^2(Q_*,R).
\]
By \eqref{eq:bary}, $Q_*$ is supported on the cube. Round each block to
the nearest grid site, then round its weights to denominator $M$ by
rounding up the largest fractional parts and down the rest.
If $k$ weights round up, those fractions sum to at least $k^2/|G_i|$,
so the total variation change is at most
$(k-k^2/|G_i|)/M\le |G_i|/(4M)$. Couple the two grid laws maximally,
independently across blocks. Relative to the original block, a match
costs at most $d_i u^2/4$ and a mismatch at most $d_i$. Thus the last
minimum is at most $du^2/4+\sum_i d_i|G_i|/(4M)$, at most $\rho/2$
for $u^2\le\rho/d$ and $M\ge\sum_i d_i|G_i|/\rho$.

For the map version, smooth each candidate $R$ by independent
uniform noise on $[-\epsilon,\epsilon]^d$, forming an absolutely
continuous product $\sigma_R$. The identity competitor and a coupling
that adds this centered noise give
\[
 \min_R L_{\sigma_R}(\mu)^2\le\min_R W_2^2(\mu,\sigma_R)
 \le \min_R W_2^2(\mu,R)+d\epsilon^2/3\le D(\mu)^2+\rho
\]
when $d\epsilon^2/3\le\rho/2$. Choose the first minimizing LOT
reference and project by Theorem~\ref{thm:lot}. For a fixed source,
$\mu\mapsto T_{\sigma_R}^\mu$ is Borel into $L^2$. In fact along
$W_2$ convergence the optimal plans converge weakly by uniqueness.
Testing against bounded continuous functions of the source times
the target coordinates gives weak $L^2$ convergence of maps by
truncation and density. Convergence of second moments gives strong
convergence. Orthogonal projection and finite selection with first-index
ties are thus measurable. Its output is supported on the cube by
conditional averaging. The finite discrete rule above avoids
continuous map solves. Its score includes the within-site variance.
The number of product references grows rapidly with resolution.

Use $\delta_0$ on empty cells. Taking $\rho=r_n^2$ gives $e_C\le r_n$
in Theorem~\ref{c:stat}. For fixed $D_{\rm fib}\ge b_0>0$ take
$\rho=n^{-\beta/(2\beta+s)}$. This adds at most $\rho$ under the square
root in the separated upper bound, hence at most $\rho/(2b_0)$ in
distance. Both rates in Theorem~\ref{c:lower} follow, although the
guarantee need not hold for a fixed number of cubic updates.
\end{proof}

These lower bounds concern learning an edited law. On the CI subfamily
the optimal value itself is known to be zero, so the argument cannot
establish a corresponding lower bound for estimating that scalar.

\paragraph{Why use excess distance?}
Even restricting to inputs with a unique nearest product cannot ensure
uniform consistency for that product in $W_{\rm fib}$. This phenomenon
is related to instability near nonunique Fr\'echet means
\citep{c:frechet}. Use the smooth planar $P_0$ and two optimal maps
$T_i$ from the proof of part (b), with constant conditional laws and
uniform labels. For $0<t<1/2$ let
$F_{i,t}=(1-t)\mathrm{id}+tT_i$ and $R_{i,t}=(F_{i,t})_\#P_0$.
The triangle inequality through $R_{i,t}$ shows that
$D(R_{i,t})=(1-t)D(P_0)$ and $Q_i$ is optimal. Glue the plan
$(X,F_{i,t}(X))$ to an optimal plan from $R_{i,t}$ to any minimizer.
Equality in the $L^2$ triangle inequality forces the last variable
to equal $X+(F_{i,t}(X)-X)/t=T_i(X)$ almost surely, proving uniqueness.

Moreover $\|R_{i,t}-P_0\|_{\rm TV}=O(t)$. On a full-measure Borel
set the transport map is monotone and bounded, so $F_{i,t}$ moves
points by at most $Ct$ and its inverse on the image is
$(1-t)^{-1}$-Lipschitz. Thus the preimage of any ball of radius $r$
within that set has area at most $(1-t)^{-2}\pi r^2$, by the Lipschitz
bound for two-dimensional Hausdorff measure applied to the inverse.
Here $T_i$ is bounded by \eqref{eq:bary}, and monotonicity gives
$\langle F_{i,t}(x)-F_{i,t}(y),x-y\rangle\ge (1-t)|x-y|^2$. This gives absolute continuity and, by
differentiation of measures, a density bounded above at almost every
$y$ by $(1-t)^{-2}(p(y)+C t)$, since $p$ is Lipschitz.
Integrate the positive excess over the unit square. Tensorization
bounds the sample total variation by $n$ times the one-observation
total variation, by independent maximal couplings.
Taking $t=c/n$ for small $c$ therefore keeps the total variation
between the two sample laws below $1/2$. Yet the optimal kernels are
separated by $W_2(Q_1,Q_2)>0$. Testing by the closer kernel forces
expected estimation distance bounded away from zero. In contrast,
both excess distances can be small.

\subsection{Dependence on the larger block}

In higher dimensions even a single varying marginal can make the
estimation problem harder. The following obstruction uses separated
locations instead of small changes in the masses of fixed atoms.

\begin{proposition}[A dimensional lower bound]\label{c:dimension}
Let $k$ be the larger of the two block dimensions. For the same
class $\mathcal H$,
\[
 \inf_{\widehat Q}\sup_{P\in\mathcal H}
 \big(\mathbb E_P\mathcal E_P(\widehat Q)^2\big)^{1/2}
 \ \ge\ c_{H,\beta,s,k}\,n^{-\beta/(k\beta+s)}
\]
with a positive constant, even for uniform labels and CI laws.
\end{proposition}

\begin{proof}
Take $h=1/\lceil n^{1/(k\beta+s)}\rceil$ and the label cubes $C_j$
and functions $\psi_j$ above. Set $m=\lceil 2h^{-\beta}\rceil$,
$M=m^k$, and let $v_i$ be the centers of the $M$ congruent cubes
of side $1/m$ in $[0,1]^k$. Write $\rho=a/m$ with
$0<a\le\min\{1/8,H/4\}$. Use independent uniform signs $\theta_{ji}$.
Conditionally on $Z=z\in C_j$, set one block to zero and choose the
other block, of dimension $k$, as
\[
 v_I+\rho\theta_{jI}\psi_j(z)e_1,\qquad
 I\ \text{uniform on }\{1,\ldots,M\}.
\]
Here $e_1$ is the first unit vector. Coupling at a common index shows
that the conditional distance is at most
$\rho\min\{2,4|z-w|/h\}\le H|z-w|^\beta$.

At a point in the central subcube of $C_j$, the squared distance
between two candidate larger-block laws is $4\rho^2/M$ times the number
of sign disagreements in row $j$. Indeed matching equal indices attains
this cost and is pointwise nearest, since distinct indices stay at
least $1/m-2\rho>2\rho$ apart. Decode the row by the nearest of the
$2^M$ candidate laws to the estimated larger-block marginal there.
The triangle inequality implies that the squared error of this marginal
is at least $\rho^2/M$ times the number of wrongly decoded signs.

Even revealing all training indices cannot help with a pair $(j,i)$ that
is never sampled. This event has probability at least
$1-nh^s/M\ge1/2$ by a union bound, since
$M\ge2^k h^{-k\beta}$ and $nh^{k\beta+s}\le1$. The corresponding sign remains fair
on that event, so the expected number of errors per row is at least $M/4$.
Integrating over all central subcubes gives mean squared loss at least
$2^{-s}\rho^2/4$, since $D_{\rm fib}(P)=0$. Finally $m\le 3h^{-\beta}$,
giving the claimed bound.
\end{proof}

On the CI subclass the dependence on $k$ can be matched, up to
the critical logarithm. Take the product of the two empirical block
marginals within each label cell. For two products the squared
$W_2$ distance is the sum of the squared marginal distances, by
projecting couplings for the lower bound and tensorizing for the upper
bound. Each conditional marginal obeys \eqref{c:holder}. Apply the
estimation argument of Theorem~\ref{c:stat} to each block, padding the
smaller one with zeros in $\mathbb R^k$. Thus the same upper bound
holds on CI laws with $d$ replaced by $k$ and no optimization error.
Combining the CI lower bounds of Theorem~\ref{c:lower} and
Proposition~\ref{c:dimension} gives the exact rate
$n^{-\beta/(\max\{4,k\}\beta+s)}$ there for $k\ne4$. On the full
class our upper bound still depends on $d$, and the critical logarithm
at $d=4$ remains unresolved.


\section{Finite-sample checks of the replica bounds}\label{rp:exp}

How much of the optimal cost can a finite relaxation certify?
Small examples with analytic optima separate the error from truncating the
hierarchy from the error of a candidate repair. We use squared costs throughout.
The target grid restricts the repaired law only. Its marginal probabilities
are free, including irrational probabilities.

\subsection{Five benchmarks with known optima}\label{rp:bench}

On binary pairs the squared Euclidean cost equals Hamming distance.
The BAL, SKEW and MIX optima are therefore special cases of
\citet[Theorem~2]{lit:celik}. We give direct checks for the instances
used here.

\paragraph{Diagonal inputs.}
Take $(X,Y)=(S,S)$ with $S\sim\operatorname{Bernoulli}(a)$, $0<a\le 1/2$.
Balanced (BAL) has $a=1/2$ and Skew (SKEW) has $a=1/4$. The grid is
$\{0,1\}^2$. A product with success probabilities $u,v$ has total mass
$b=u+v-2uv$ off the diagonal. Moving to either off-diagonal corner costs
one from either source atom. The two diagonal corners can first receive
as much mass as possible from their identical source atoms. Any remaining
diagonal deficit must cross the square at cost two. Thus the transport cost
with $s=u+v$ is
\[
 b+2\big[(uv-a)_++((1-u)(1-v)-(1-a))_+\big]
 =\max\{b,|s-2a|\}.
\]
At fixed $s$, taking $u=v=s/2$ minimizes $b$. Reflecting $s>1$ to $2-s$
cannot increase the cost. On $[0,1]$ the increasing function
$s-s^2/2$ meets $2a-s$ at $s=2-2\sqrt{1-a}\le 2a$. To the left,
$2a-s$ bounds the cost below, and to the right $s-s^2/2$ does.
Thus the minimum and one minimizing pair are
\begin{equation}\label{rp:binary}
 2\big(\sqrt{1-a}-(1-a)\big),
 \qquad u=v=1-\sqrt{1-a}.
\end{equation}

For $a=1/2$ reflecting both coordinates gives another minimizer.

Refined (FINE) uses the balanced input and grid $\{0,1/2,1\}^2$.
Here the grid attains the unrestricted value $D(P)^2=a(1-a)$.
Indeed, under any coupling with independent $U,V$, the centered conditional
expectations of $S$ given $U$ and given $V$ are orthogonal projections of
$S-a$ onto orthogonal subspaces. Their squared norms sum to at most
$\operatorname{Var}(S)$. Replacing $U,V$ by the respective conditional
means can only decrease the squared loss, leaving a sum of residual
variances at least $\operatorname{Var}(S)$. Taking $(U,V)=(S,a)$ attains
it. For BAL the grid restriction therefore increases the optimum from
$1/4$ to $\sqrt{2}-1$.

\paragraph{Dependence with zero covariance.}
Fold (FOLD) puts respective masses $1/4,1/4,1/2$ on
$(-1,0),(1,0),(0,1)$ and uses the grid
$\{-1,0,1\}\times\{0,1\}$. Here $Y=1-|X|$ and $\operatorname{Cov}(X,Y)=0$.
The contraction $(x,y)\mapsto (|x|,1-y)$ takes this input to BAL and
preserves products. Conversely, lift any BAL coupling by multiplying
both first coordinates by the same independent fair sign and reflecting
both second coordinates. The output remains independent and the cost is
unchanged. The same argument with independent signs across replicas
preserves separate permutation invariance of the output. Thus FOLD and
BAL have identical two-list optima at every order. For the one-list
problem with the second block repeated, reflect every list entry and
multiply the input and output first coordinates by one independent fair
sign. The transformed input is independent of the reflected tail, and
the output list remains exchangeable given the new first coordinate.
The contraction works in reverse, so the one-list optima also agree.

\paragraph{Three binary corners.}
L-shape (MIX) places masses $1/2,1/4,1/4$ on $(0,0),(0,1),(1,1)$
with binary output grid. Moving $1/6$ from $(1,1)$ to $(1,0)$ yields a
product with $u=1/4,v=1/3$. For the converse let $t$ be the cost of any
coupling to a binary product and put $\delta=|u-1/4|$. Hamming cost
bounds marginal changes, so $\delta+|v-1/2|\le t$. If $t<1/6$, the
output probability of unequal bits satisfies
\[
 u+v-2uv=\tfrac12+(1-2u)(v-\tfrac12)
 \ \ge\ \tfrac12-(\tfrac12+2\delta)(t-\delta)
 \ \ge\ \tfrac12-t/2 .
\]
The last inequality uses $\delta(1/2-2t+2\delta)\ge0$.
Changing this event from its input probability $1/4$ costs at least
the change in probability, giving $t\ge 1/4-t/2$, a contradiction.

\subsection{Checking the two-sided linear programs}

We solve the type programs of Theorem~\ref{thm:replicas} with the HiGHS
backend of SciPy. We use assignment costs on repeated atoms, sorting
incremental costs for the two-atom inputs. To avoid treating a numerical
optimum as a lower bound, we recover a rational dual witness. Denote the
source type probabilities by $p_i$ and the average assignment costs by
$c_{ij}$. Round the solver's source prices $u_i$ to multiples of
$1/(10^8 m b_0^2)$, where $b_0=2$ for FINE and $1$ otherwise. Set
\[
 v_j=\min_i(c_{ij}-u_i),\qquad
 e=\min_{r,s}\sum_{j:\,\mathrm{marg}(j)=(r,s)}
                 h(j\mid r,s)\,v_j .
\]
The pair $(u+e,v-e)$ satisfies all pairwise dual inequalities and every
conditional average of its second price is nonnegative. Consequently
$\max\{0,\sum_i p_i u_i+e\}$ is a valid lower bound even if the original
prices were inaccurate. The archived prices permit exact verification.
An independent integer recursion checks costs by removing one source atom,
trying each available target atom, and minimizing the sum of their cost
and the cost on the reduced histograms.
Across all runs the largest absolute primal equality residual was
$5.24\times10^{-10}$ and the largest absolute difference between
the numerical primal value and the rational lower bound was
$6.32\times10^{-10}$. These diagnostics describe numerical agreement.
Validity follows from the dual construction.

\begin{table}[tbp]
\centering
\caption{Two-sided replica bounds for squared grid costs. Lower bounds
are truncated down to six decimals. The exact optimum is displayed to
six decimals. Variables count transport entries and margin weights.}
\label{rp:table}
\small
\begin{tabular}{lrrrrr}
\toprule
Input and grid & $m_{\max}$ & Variables & Bound at $2$ & Bound at $m_{\max}$ & Optimum\\
\midrule
Balanced & 32 & 217\,074 & 0.250000 & 0.370239 & 0.414214\\
Skew     & 32 & 217\,074 & 0.187500 & 0.230050 & 0.232051\\
Refined  &  9 & 246\,125 & 0.125000 & 0.238281 & 0.250000\\
Fold     & 10 & 198\,924 & 0.250000 & 0.331510 & 0.414214\\
L-shape  & 18 & 253\,061 & 0.125000 & 0.161805 & 0.166667\\
\bottomrule
\end{tabular}
\end{table}

\begin{figure}[tbp]
\centering
\includegraphics[width=.98\linewidth]{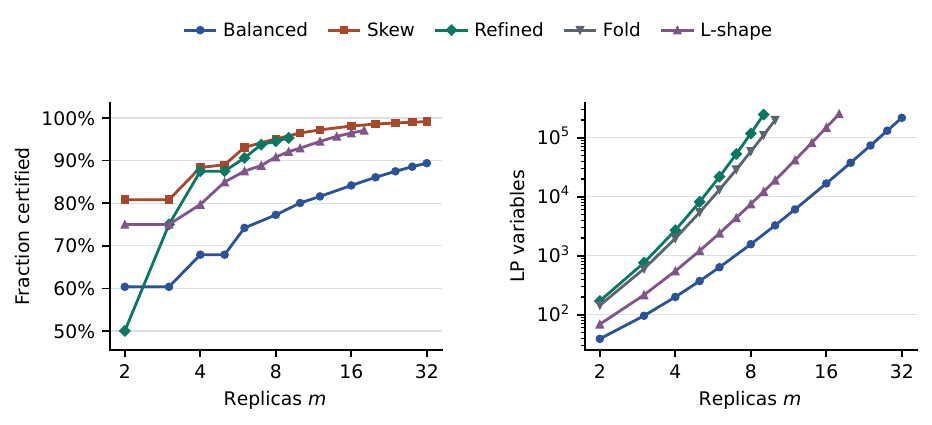}
\caption{Certified fraction of the exact grid cost and size of the
two-sided programs. The bounds at $m=1$ are zero and omitted for scale.
Fold is omitted on the left by the equivalence with Balanced. Skew has the same program size as
Balanced on the right. Lines connect computed orders.}
\label{rp:fig}
\end{figure}

The 61 programs in Table~\ref{rp:table} and Figure~\ref{rp:fig} show
that changing only the input weights can substantially alter tightness.
At $m=32$, the same number of variables certifies $89.4\%$ for BAL and
$99.1\%$ for SKEW. FINE certifies $95.3\%$ of its grid optimum already
at $m=9$, with a larger program than BAL at $m=32$.
The distinction between grid and continuous guarantees matters here.
Projecting a continuous product into $[0,1]^2$ cannot increase the loss.
Independently rounding each coordinate to adjacent FINE sites with its
mean preserved keeps the product property and adds at most $1/16$ per
coordinate. The rational witness at $m=9$ therefore certifies the
unrestricted lower bound $61/256-1/8=29/256$. This is positive but
substantially weaker than the exact $1/4$. In this example the generic
rounding allowance costs more than ten times the gap remaining in the
grid relaxation.

\subsection{How much does the one-list reduction buy?}\label{sec:oneexp}

We also solve \eqref{eq:onelp} for $m=1,2,4,\ldots,512$, repeating the
binary second coordinate. We replace FINE by FIVE, which uses $A=\{-2,-1,0,1,2\}$
and respective masses $(2,3,1,5,4)/15$ on
$(-2,1),(-1,0),(0,1),(1,1),(2,0)$. It has no analytic answer supplied to
the algorithm. In each run we round the source prices to multiples of
$10^{-9}$ and calculate \eqref{eq:dual} with integers. For an upper
bound, take the most probable full list count under the numerical $w$,
normalize it to obtain a binary marginal and solve the linear transport
problem in the remaining free marginal. We rationalize that marginal,
truncate flows to the remaining supplies and demands, and send residual
mass greedily. The table keeps the best feasible upper bound seen so far.
This inexpensive choice of marginal is a heuristic. The conditional
rounding proof in Theorem~\ref{thm:one} allows a larger search.

\begin{table}[tbp]
\centering
\caption{One-list grid certificates. Lower endpoints are rounded down and
upper endpoints up. Variable counts are for the final program.}
\label{tab:one}
\small
\begin{tabular}{lrrrrr}
\toprule
Input & $J_{8}$ bound & $J_{32}$ bound & $J_{512}$ bound & Upper & Variables\\
\midrule
BAL  &0.363281&0.406279&0.413647&0.414220&5\,122\\
SKEW &0.221311&0.228746&0.231794&0.232060&5\,122\\
FOLD &0.363281&0.406279&0.413647&0.414220&10\,755\\
MIX  &0.161616&0.166059&0.166666&0.166749&7\,170\\
FIVE &0.364099&0.386668&0.393408&0.393947&28\,165\\
\bottomrule
\end{tabular}
\end{table}

At order 32 the BAL program uses 322 variables, compared with
217\,074 for the two-list version. Its lower bound improves from
$0.370239$ to $0.406279$ at the displayed precision. The ordering is
reversed for SKEW at the same order, where the two-list bound is
$0.230050$ and the one-list bound $0.228746$. The constraints retain
different information. Taking the better lower bound is always valid.
At order 512 every displayed gap is below $0.0006$. These conclusions
apply to the stated finite alphabets. For BAL even a perfect grid
certificate has a large discretization bias.

\paragraph{Direct enumeration at the same denominator.}
For all five rows of Table~\ref{tab:one}, $C_B=1$.
We also solve the 513 fixed-margin programs at $t=j/512$,
$0\le j\le512$, where $t$ is the probability of a second-coordinate
one. Each has $2I|A|$ transport variables. For flows $f_{iab}$, the
constraint $\sum_{ib}(t-b)f_{iab}=0$ for each $a$ imposes the chosen
margin and independence. For any prices $z_a$, therefore,
$\sum_i p_i\min_{ab}\{c_{iab}-z_a(t-b)\}$ bounds the fixed-margin
optimum from below. We round the corresponding dual prices to multiples
of $10^{-10}$ and evaluate this expression exactly. Taking its minimum
over the grid and subtracting $1/1024$ gives lower bounds
$0.413237$, $0.231074$, $0.413237$, $0.165772$ and $0.392950$ in
table order, truncated downwards. Each falls below the one-list bound.
For FIVE the feasible cost at the selected grid point $187/256$ is
$282871/718080<0.393927$, slightly improving the heuristic upper bound.
The comparison concerns these certificates at a common denominator.
It establishes no ordering of runtimes or of bounds at other resolutions.


\section{Numerical tests with known input laws}\label{s:sec}

The experiments separate three questions. How much does optimizing the
marginals buy at a fixed grid size? How sensitive is the update to the
reference and to the function class? Does a low empirical assignment
cost also indicate a good approximation to the population repair?
For the last question we derive bounds that apply to the fitted discrete
output itself. This lets us evaluate continuous conditioning without
replacing the ground truth by a second sample.

\subsection{Design and scores}

Let $U,V$ be independent standard normals, $S$ an independent random sign
with equal probabilities, and $\Theta$ independent and uniform on
$[0,2\pi]$. We compare five laws for $(X,Y)$ in the units specified below.
\begin{align*}
 \text{Gaussian}\quad & (2U,\,0.8U+0.6V),\\
 \text{Parabola}\quad & (U,\,0.9(U^2-1)+0.2V),\\
 \text{Ring}\quad & (\cos\Theta+0.08U,\,\sin\Theta+0.08V),\\
 \text{Mixture}\quad & (1.2S+0.22U,\,S+0.22V),\\
 \text{Independent}\quad & (U,V).
\end{align*}
The parabola and the ring have zero covariance, so a method that tests
only the cross moment would have no reason to change their population
laws. The two modes of the mixture instead give a large covariance.
The last law measures the effect of fitting an independent grid to
sampling noise when no population repair is needed.

For each law we draw 32 independent samples of $n=k^2=144$ observations.
All methods in a replicate see the same observations and return a
product of two uniform lists of length $k$, retaining multiplicities.
In particular, we use all $k^2$ combinations when evaluating a fit.
Pairing the two lists by rank would generally destroy independence.
For lists $a,b$ the reported empirical score is
\begin{equation}\label{s:emp}
 C(a,b)=\min_{\pi}\frac{1}{k^2}\sum_{i,j=1}^k
 \big[(X_{\pi(i,j)}-a_i)^2+(Y_{\pi(i,j)}-b_j)^2\big],
\end{equation}
where $\pi$ is a bijection from cells to observations. This is $W_2^2$,
since both empirical laws have uniform weights and the linear cost
attains an optimum at a permutation. We evaluate each grid by its optimal assignment, including grids
fitted to a single reference. Here and below, LOT for a discrete
reference denotes the labeled update of Section~\ref{sec:cart}. No
absolute continuity or uniqueness of the discrete assignment is assumed.

The marginal benchmark sorts each coordinate separately and averages
consecutive groups of $k$ values. It is the one-dimensional least-squares
quantizer with $k$ equal masses, by quantile matching and minimization
over the value in each quantile interval. Thus the comparison controls
for grid resolution. The exact empirical marginal product can have
$n^2$ cells.

Write $p_j=(j-1/2)/k$, $g_j=\Phi^{-1}(p_j)$ for the standard normal
quantile, and $u_j=2p_j-1$. Fixed LOT assigns the input to the reference
$(g,g)$ and forms the row means of $X$ and column means of $Y$ once.
Adaptive starts with this same step, assigns to the updated grid, and
repeats. We stop when the largest coordinate change is at most $10^{-11}$,
with a cap of 80 updates. Restarted takes the lowest terminal score over
five starts, namely $(g,g)$, $(g/4,g)$, $(4g,g)$, $(u,u)$ and the marginal
benchmark. This last inclusion ensures that even a poor reference need
not raise the final empirical score above the benchmark. It provides
no such guarantee for the population score.

\begin{figure}[htbp]
 \centering
 \includegraphics[width=.98\linewidth]{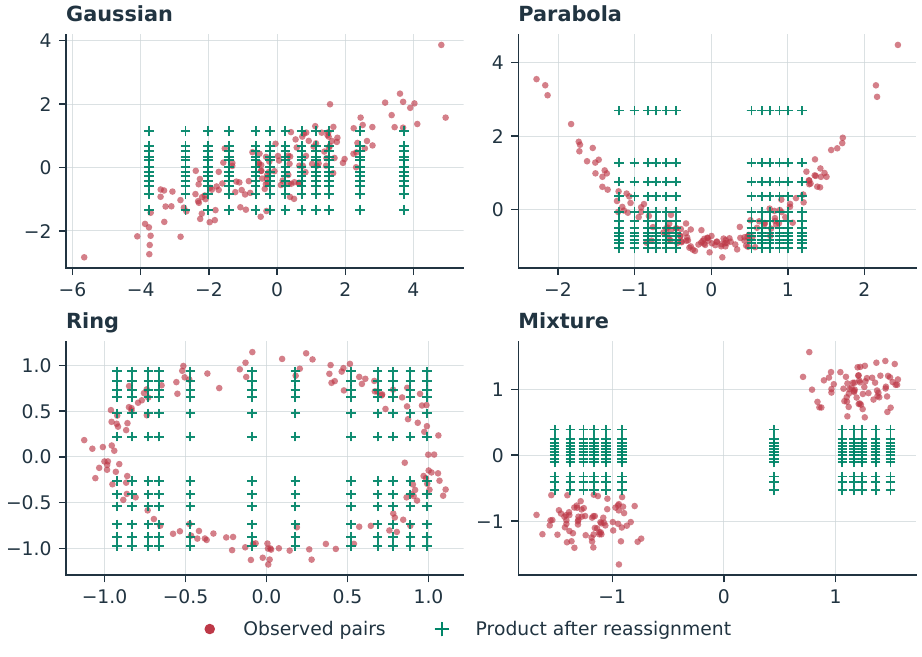}
 \caption{First replicate of each dependent law, with no selection by
 fit quality. The red circles show the observations and green crosses
 show every cell of the adaptive product from the standard normal start.
 Axes display $X$ horizontally and $Y$ vertically, with scales chosen
 separately for each panel. Several rows nearly overlap.}
 \label{s:cloud}
\end{figure}

\subsection{How much changes after the first fit?}

\begin{table}[tbp]
 \centering
 \caption{Mean empirical squared transport cost at $k=12$.
 Gain is the marginal cost minus the adaptive cost. Parentheses give the
 Monte Carlo standard error of the paired mean gain over 32 samples.
 Spread is the mean within-sample range of the five terminal costs.}
 \label{s:starts}
 \small
 \begin{tabular}{@{}lrrrrrr@{}}
 \toprule
 Law & Marginal & Fixed & Adaptive & Restarted & Gain (SE) & Spread \\
 \midrule
 Gaussian & .82082 & .75012 & .72747 & .72733 & .09335 (.00451) & .00056 \\
 Parabola & .66010 & .56854 & .56201 & .56126 & .09809 (.00445) & .00158 \\
 Ring & .07756 & .07145 & .07020 & .07000 & .00736 (.00026) & .00064 \\
 Mixture & 1.53488 & 1.18871 & 1.03557 & 1.02111 & .49931 (.00834) & .15433 \\
 Independent & .10020 & .09918 & .09901 & .09895 & .00119 (.00009) & .00009 \\
 \bottomrule
 \end{tabular}
\end{table}

Table~\ref{s:starts} shows a large difference between the mixture and
the independent control. In the mixture, adjustment of the marginal
scales avoids paying for large changes along both axes. The resulting
product can nevertheless create pairs in the gap between the original
modes, as Figure~\ref{s:cloud} illustrates. For the independent control
even the best of the five starts yields nonzero empirical cost. Its small advantage
over marginal quantization concerns the particular sample, since the
population minimum is zero.

All 800 runs in this comparison reached the stopping criterion within 22 assignment calls.
The median call counts across samples and starts were $4,5,5,7,3$ respectively in
table order. Each run checks the fixed-assignment decrease identity
and the subsequent upper bound on the optimal reassignment cost to
absolute tolerance $10^{-11}$. The largest difference between terminal
costs on a single mixture sample was $0.28817$. This difference on the
same input also supplies evidence against treating a numerical fixed
point as a certificate of global optimality.

Reference scaling matters even without changing the reference family.
For the Gaussian law the mean costs after one step from $(g/4,g)$
and $(4g,g)$ were $0.93537$ and $0.72918$. The former exceeds the
marginal benchmark. Reassignment brought the two means to $0.72750$
and $0.72772$. For the mixture the corresponding one-step costs
$1.34915$ and $1.06089$ became $1.17544$ and $1.02157$. Thus the
mixture retained a large sensitivity even after termination. Switching both lists from $(g,g)$ to $(u,u)$ gave a mean one-step ring cost of
$0.07094$, slightly lower than the Gaussian reference in
Table~\ref{s:starts}.

\paragraph{Updating the marginal maps.}
Starting from quantile centroids on a $12\times12$ grid, we apply
\eqref{lot:features}--\eqref{lot:recode} with powers $1,2,3$ and
no intercept. We orthonormalize the three columns in each block by
singular value decomposition and take unit steps. Sorting recovers
the marginal transport after each pushforward. We hold the joint
normal-grid assignment fixed for five steps, using fresh assignments
only for evaluation. We then take five more steps with a fresh
reference at each step. The budgets are fixed in advance.

\begin{figure}[tbp]
\centering
\includegraphics[width=.98\linewidth]{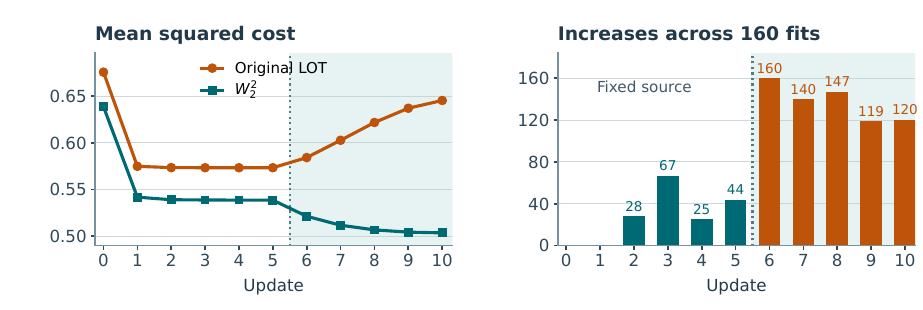}
\caption{Cubic corrections on 160 data sets. The original LOT score
uses the initial normal-grid assignment throughout. The squared
Wasserstein cost rematches optimally. Left, averages over fits.
Right, counts of increases larger than $10^{-10}$ since the preceding
step, in the same colors. Shading marks refreshed steps.}
\label{fig:lotsteps}
\end{figure}

The LOT score at the initial source never rises in steps 1--5, yet the true
empirical cost increases 164 times in 800 updates across 86 of the
160 fits (Figure~\ref{fig:lotsteps}). The example in the introduction
is step two of mixture replicate 15, numbered from one. Both lists
remained ordered. In steps 6--10 the true cost never increases, while
the score at the original source rises 686 times. Adding an intercept
gives 174 and zero true increases in the two phases. These are repeated
measurements on the same fits.

\paragraph{Additional scores.}
Table~\ref{s:cubiclot} gives the corresponding results with the
constant feature included.

\begin{table}[htbp]
\centering
\caption{Mean squared costs. $F_1,L_1$ use the fixed joint assignment
before and after sorting the first proposal. $C_t$ optimally reassigns
at step $t$. The last column counts increases in $C$ above $10^{-10}$
over the 160 fixed-reference steps per law.}
\label{s:cubiclot}
\small
\setlength{\tabcolsep}{4pt}
\begin{tabular}{@{}lrrrrrrr@{}}
\toprule
Law & $C_0$ & $F_1$ & $L_1$ & $C_1$ & $C_5$ & $C_{10}$ & Rises\\
\midrule
Gaussian & .82082 & .85273 & .85273 & .74906 & .74904 & .73026 & 72\\
Parabola & .66010 & .61535 & .61515 & .58801 & .57674 & .57198 & 0\\
Ring & .07756 & .07899 & .07899 & .07291 & .07254 & .07200 & 0\\
Mixture & 1.53488 & 1.22407 & 1.22407 & 1.19690 & 1.19139 & 1.03539 & 62\\
Independent & .10020 & .10023 & .10023 & .09986 & .09986 & .09982 & 40\\
\bottomrule
\end{tabular}
\end{table}

With the normal reference held fixed, LOT loss never increased but
$C$ rose in 174 of 800 steps. On the third step of mixture replicate
18, LOT fell from $1.156532$ to $1.156416$ while $C$ rose from
$1.110774$ to $1.112980$. After switching to the current reference,
none of 800 steps increased $C$, yet 692 increased the loss measured
at the original normal reference. Each refreshed decrease in $C$
covered the squared norm of the projected increment within $10^{-10}$.

\subsection{Polynomial restriction and monotonicity}

We reuse the first assignment from $(g,g)$. For each coordinate we
regress its fitted means on $1,g,\ldots,g^d$ using a QR factorization.
We also apply an equal-weight isotonic projection to the evaluations of
the cubic and quintic fits. This last operation gives a monotone list on
the grid, with no requirement that it remain polynomial. The unrestricted
fit is already monotone. For example, if two rows were out of order in
their $X$ means, swapping them in their entirety would strictly decrease
the cost of the reference assignment while leaving the $Y$ cost unchanged.

\begin{table}[tbp]
 \centering
 \caption{Mean squared cost after reassignment for polynomial fits.
 The suffix I indicates isotonic postprocessing. The final column counts
 cubic and quintic fits with at least one adjacent decrease greater than
 $10^{-10}$ before postprocessing, each out of 32.}
 \label{s:basis}
 \small
 \begin{tabular}{@{}lrrrrrrr@{}}
 \toprule
 Law & $d=1$ & $d=3$ & $3$ I & $d=5$ & $5$ I & Full & Decreases \\
 \midrule
 Gaussian & .76547 & .75368 & .75368 & .75046 & .75046 & .75012 & 0, 0 \\
 Parabola & .96334 & .59031 & .59037 & .57713 & .57716 & .56854 & 8, 10 \\
 Ring & .14466 & .08420 & .08454 & .07421 & .07426 & .07145 & 32, 22 \\
 Mixture & 1.22049 & 1.19034 & 1.19034 & 1.18811 & 1.18811 & 1.18871 & 0, 0 \\
 Independent & .11029 & .10307 & .10307 & .10075 & .10075 & .09918 & 0, 0 \\
 \bottomrule
 \end{tabular}
\end{table}

Table~\ref{s:basis} distinguishes a monotone fit from a low-cost output
law. On the ring, isotonic projection decreased the mean cost under the
original cubic assignment from $0.09021$ to $0.08913$, while the optimal
reassignment cost rose from $0.08420$ to $0.08454$. The cost for the fixed assignment cannot increase when projecting
onto the cone containing the unrestricted means. The second quantity rematches the observations, and
so it need not have that ordering. Similarly, on the mixture a quintic
restriction slightly improved the mean reassigned cost over the full
one-step fit while increasing the cost of the original coupling. These
small reversals concern distinct objectives. No population ordering is
inferred from them.

\subsection{Bounding the population cost of a discrete output}\label{s:bounds}

Consider a Gaussian input $\mathcal N(m,A)$ with $A\succ0$ and $K$ as in
\eqref{g:scalar}. Let $Q$ be a product on $\mathbb R^2$ with finite
second moment, mean $\widehat m$,
standard deviations $s=(s_1,s_2)^\top$ and centered marginal quantile
functions $q_i$. Put
\[
 \alpha_i=\int_0^1 q_i(v)\Phi^{-1}(v)\,dv,
 \qquad B_0=|m-\widehat m|^2+\operatorname{tr}A+|s|^2 .
\]
If $q_i$ takes the ordered values $a_j$ on successive intervals of
length $1/k$, we compute
\[
 \alpha_i=\sum_{j=1}^k a_j(\psi_{j-1}-\psi_j),
 \qquad \psi_j=\varphi(\Phi^{-1}(j/k)),
\]
where $\varphi$ is the normal density, extended by zero at both infinities.
The identity follows by the substitution $v=\Phi(z)$ and
$\varphi'(z)=-z\varphi(z)$. Centering the list is optional in this sum
since $\psi_0=\psi_k=0$.

\begin{proposition}[Population costs]\label{s:bracket}
Write $C=W_2^2(\mathcal N(m,A),Q)$. Then
\begin{equation}\label{s:std}
 B_0-2\sqrt{s^\top Ks}\ \le C\le\ B_0-2\sqrt{\alpha^\top K\alpha}.
\end{equation}
For any $0\le h<1$, put
$H=\left(\begin{smallmatrix}1&h\\ h&1\end{smallmatrix}\right)$,
$M=H^{-1}$ and $r_i=\sqrt{(MAM)_{ii}}$. Let $b\ge a$ be the two
numbers $\sqrt{r_i^2+s_i^2-2r_i\alpha_i}$ in decreasing order. Then
\begin{equation}\label{s:res}
 C\ge |m-\widehat m|^2+\operatorname{tr}((I-M)A)
       +(1-h^2)b^2+(a-hb)_+^2 .
\end{equation}
\end{proposition}

\begin{proof}
Work first with centered variables. For any coupling of the Gaussian
with the product, standardize each nonconstant output coordinate to
unit variance, replacing a constant coordinate with independent
standard normal noise for this calculation. The resulting vector has
identity covariance. Its cross moment with the whitened Gaussian is a
contraction by Cauchy--Schwarz. Hence the original expected inner product
is at most the sum of singular values of $A^{1/2}\operatorname{diag}(s)$.
For $v\ge0$ coordinatewise, the sum of singular values of
$A^{1/2}\operatorname{diag}(v)$ equals $\sqrt{v^\top Kv}$
by \eqref{g:scalar} and continuity at zero entries. Apply this with $v=s$.

For a feasible coupling take $Z_0\sim\mathcal N(0,I_2)$, set the centered
output to $(q_i(\Phi(Z_{0,i})))_{i=1,2}$ and the centered input to
$A^{1/2}OZ_0$, with $O$ orthogonal. The cross moment of $Z_0$ and
the output is $\operatorname{diag}(\alpha)$. Each $\alpha_i$ lies
in $[0,s_i]$ by monotonicity and Cauchy--Schwarz. Indeed, twice
$\alpha_i$ is the expected product of the differences of $q_i$ and
$\Phi^{-1}$ evaluated at two independent uniform draws. Maximizing the
expected inner product over $O$ by singular value decomposition gives
$\sqrt{\alpha^\top K\alpha}$. Restoring the means gives \eqref{s:std}.

For \eqref{s:res} apply \eqref{g:identity} to the centered laws. Each
residual component has root mean square at least its scalar transport
distance by quantile matching. These lower bounds are $b,a$ in some
order. Calling the actual root mean squares $x\ge b$ and $y\ge a$
in that order, the residual quadratic cost is at least
$x^2+y^2-2hxy$ by Cauchy--Schwarz. For fixed $x$, minimization in $y$
gives $(1-h^2)x^2+(a-hx)_+^2$. For $x\ge b\ge a$ the derivative
is $2(x-ha)\ge0$ when $hx\le a$ and $2(1-h^2)x\ge0$ otherwise.
Substitution of $x=b$ completes the proof.
\end{proof}

For the lower endpoint we maximize over the first bound in
\eqref{s:std} and the values of \eqref{s:res} for
$h\in\{0,0.001,\ldots,0.990\}$. Each value is
valid separately, so resolving the optimizing $h$ is unnecessary.
The upper bound uses the full fitted quantile lists through $\alpha$.
The following tables round numerical averages of the endpoints
outward for display. These calculations use floating-point arithmetic
and do not certify its rounding error.

\begin{figure}[htbp]
 \centering
 \includegraphics[width=\linewidth]{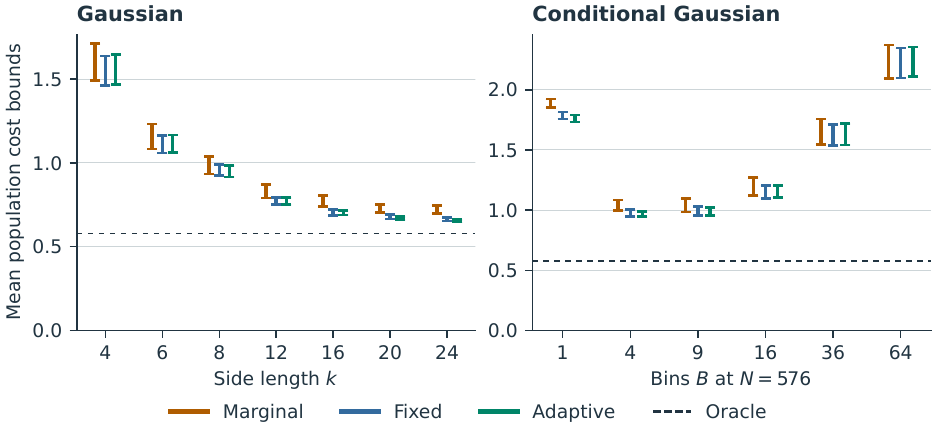}
 \caption{Bounds on the mean population squared cost of the fitted
 products. Each vertical segment joins average lower and upper bounds
 over the same fitted laws. Its length measures uncertainty in transport
 evaluation. It does not describe sampling variability. The dashed line
 is the unrestricted population optimum with the label held fixed in
 the conditional case. Horizontal positions mark discrete designs.}
 \label{s:brackets}
\end{figure}

\subsection{Resolution, bias and computational cost}

We generate 20 new independent samples per grid size from the Gaussian
law, with $n=k^2$ as before. These runs use a separate seed sequence
from Table~\ref{s:starts}. Section~\ref{g:sec} gives the population optimum and scales. To five decimals, they are
$0.57906$ and $(1.98408,0.69598)$, respectively.
At $k=24$ the adaptive lists have mean standard deviations
$(1.96669,0.69189)$, compared with $(1.89385,0.80315)$ after one step.
The corresponding one-step population scales from a standard normal
reference are $(1.91156,0.80874)$ by \eqref{g:scalar}. The empirical
updates use finite grids, so the Gaussian contraction theorem does
not directly apply.

\begin{table}[tbp]
\centering
\caption{Adaptive Gaussian fits over 20 samples per size. The first two
 cost columns give the empirical mean and its standard error. The interval
 bounds the average population cost of the fitted laws, with endpoints
rounded outward. Calls and
 elapsed milliseconds are medians for the full adaptive solve.}
\label{s:scale}
\small
\begin{tabular}{@{}rrrrcrr@{}}
\toprule
$k$ & $n$ & Mean & SE & Population bounds & Calls & ms \\
\midrule
4 & 16 & 1.1119 & .0938 & $[1.4680,1.6469]$ & 2 & .16 \\
6 & 36 & .9162 & .0359 & $[1.0638,1.1677]$ & 3.5 & .45 \\
8 & 64 & .7396 & .0459 & $[.9170,.9851]$ & 4 & 1.18 \\
12 & 144 & .7191 & .0214 & $[.7527,.7922]$ & 4 & 10.42 \\
16 & 256 & .7384 & .0192 & $[.6898,.7159]$ & 5 & 49.37 \\
20 & 400 & .6312 & .0141 & $[.6608,.6809]$ & 5 & 154.95 \\
24 & 576 & .6425 & .0095 & $[.6468,.6624]$ & 5 & 488.74 \\
\bottomrule
\end{tabular}
\end{table}

At $k=24$ the mean adaptive upper bound is $0.66236$ and the mean
marginal lower bound is $0.70006$. Indeed, the adaptive upper bound is
below the marginal lower bound in all 20 pairs, with the smallest
separation exceeding $0.0147$. This comparison is valid for these
particular fitted laws. The intervals for fixed and adaptive LOT overlap
on average, so the analogous population ordering cannot be read off
their empirical scores. Coarser grids also show large gaps between
empirical and population scores (Table~\ref{s:scale}).

We timed the assignment, averaging, and stopping checks with a wall
clock on a shared virtual CPU reporting AMD EPYC 9V74, using SciPy
1.17.0 and a single OpenBLAS thread. Data generation, evaluation bounds
and plotting are excluded. Each assignment materializes an $n$-by-$n$
matrix, so memory grows as $k^4$. A small number of calls still leaves a
rapidly increasing cost per call. These timings describe moderate grids
and are sensitive to machine load.

\subsection{A continuous label and a known conditional optimum}

Draw $Z$ uniformly on $[0,1]$ and use the conditional law
\[
 P_z=\mathcal N(m(z),A),\qquad
 m(z)=(\sin(2\pi z),\cos(2\pi z))^\top,\quad
 A=\begin{pmatrix}4&1.6\\1.6&1\end{pmatrix}.
\]
Translation preserves independence and the centered problem is constant,
so $D_{\rm fib}(P)^2=0.57906$ to five decimal places. Almost surely the
observed labels are distinct. Retaining a Dirac conditional at each
observed label would therefore give a vacuous empirical CI repair.

We use 24 independent stratified samples. For each sample we draw one
independent label uniformly in each of $N=576$ equal intervals and
generate its observation with independent Gaussian noise. We reuse that
sample across choices of the number $B$ of equal-width bins. In every bin
we fit a product on a $k$-by-$k$ grid with $k^2=N/B$. At evaluation the
label is uniform on the entire unit interval, and both coordinates are
drawn independently from the lists associated with that same label.
This defines a CI probability kernel for every $z$. The design uses
balanced label counts to study resolution. The stratified design,
unbounded Gaussian responses and approximate cell fits put this
experiment outside the exact-projection rate guarantee in
Section~\ref{c:estimation}.

For bin $j$ with midpoint $z_j$, write
$\eta_B=\sin(\pi/B)/(\pi/B)$. Its average conditional mean equals
$\eta_Bm(z_j)$. All three methods preserve the sample mean
$\widehat m_j$ in that bin. The exact bin average of the mean discrepancy
in Proposition~\ref{s:bracket} is therefore
\[
 1-\eta_B^2+|\widehat m_j-\eta_Bm(z_j)|^2.
\]
The remaining terms are constant within the bin. Averaging these bounds
over bins integrates over continuous labels without numerical quadrature.

\begin{table}[tbp]
\centering
\caption{Conditional adaptive fits. The empirical score averages the
within-bin assignment costs. The last three columns give the integrated
mean discrepancy, the population squared fibered cost bounds and the
Monte Carlo standard error of the upper endpoint over 24 fits. Bounds are rounded outward.}
\label{s:cond}
\small
\begin{tabular}{@{}rrrrcr@{}}
\toprule
$B$ & $k$ & Empirical & Mean discrepancy & Population bounds & Upper SE \\
\midrule
1  &24 & .5423 & 1.0068 & $[1.7335,1.7904]$ & .0063 \\
4  &12 & .7132 & .2242 & $[.9449,.9902]$ & .0049 \\
9  &8 & .8214 & .1245 & $[.9539,1.0234]$ & .0099 \\
16 &6 & .9206 & .1472 & $[1.1027,1.2066]$ & .0113 \\
36 &4 & 1.1079 & .3059 & $[1.5417,1.7184]$ & .0133 \\
64 &3 & 1.2632 & .5414 & $[2.1102,2.3549]$ & .0150 \\
\bottomrule
\end{tabular}
\end{table}

Pooling all labels gives the lowest empirical score in
Table~\ref{s:cond}, even below the conditional population optimum.
Pooling changes the source used in the assignment. The cost then omits
the error in tracking $m(z)$, which alone exceeds one on average for
the single-bin fit. The population upper bound at four bins lies below
the lower bounds at one bin and at all tested resolutions of at least
16 bins. Four and nine bins remain unresolved by these bounds.
Figure~\ref{s:brackets} shows that this tradeoff persists across all
three fitting rules. The comparison illustrates why transport within
coarse bins needs a separate assessment of the dependence on $z$.

\section{Repair on observed data and the price of a support constraint}
\label{r:real}

Three data sets illustrate different failure modes. Boston illustrates the cost of changing a historical association. Wine separates
within-class dependence from class mixing. In Abalone,
the requested factorization can place mass on pairs that violate a physical
ordering. We treat independence as an externally specified constraint throughout.
None of these data sets supplies a ground-truth repaired distribution.

\subsection{Design and evaluation}

We use the fields in Table~\ref{r:design} at their recorded precision. In the
pooled experiments we drop $Z$. The stratified experiments retain the original
class frequencies and enforce independence in each class. This distinction
is consequential because the pooled law of a stratified repair can be dependent.
The Boston table has been deprecated in scikit-learn because of a problematic
racial transformation and the assumptions underlying it \citep{r:ethical}.
Our analysis of distortion reads only the three fields in the table.
Excluding the engineered variable cannot remove historical bias from the
remaining measurements. We draw no inference about housing policy, fair
valuation, or the desirability of removing the association. In Abalone we
keep the file's common scaling of both weights when evaluating their order.

\begin{table}[tbp]
\centering
\caption{Input fields and training counts. Each test set has the same counts
as its training set. Stratified counts follow the label order shown.}
\label{r:design}
\small
\begin{tabular}{@{}lrrl@{}}
\toprule
Data set & Records & Pooled & Stratified \\
\midrule
Boston \citep{r:housing} &506&225&225, 16 \\
Wine \citep{r:wine} &178&81&25, 25, 16 \\
Abalone \citep{r:abalone} &4177&225&225, 225, 225\\
\midrule
& \multicolumn{3}{l@{}}{Fields $(X,Y)$ and label $Z$}\\
Boston & \multicolumn{3}{l@{}}{Rooms, median home value. River indicator (0, 1)}\\
Wine & \multicolumn{3}{l@{}}{Total phenols, flavanoids. Cultivar (1, 2, 3)}\\
Abalone & \multicolumn{3}{l@{}}{Whole weight, shell weight. Category (F, I, M)}\\
\bottomrule
\end{tabular}
\end{table}

For each data set and each design, we generate 40 random splits. In a
stratum with $N_z$ records take $k_z=\min(15,\lfloor\sqrt{N_z/2}\rfloor)$.
A random permutation gives the first $k_z^2$ records to training and
the next $k_z^2$ to testing. Remaining records are unused in that split.
The pooled design applies this rule with a single stratum.
The square sizes permit exact equal-mass assignment. The cap limits the
cost of the multiple starts and, for Abalone, leaves substantial data unused.
Let $w_z=N_z/\sum_j N_j$. Each coordinate is centered and scaled
using the mean and standard deviation of the weighted training mixture
$\sum_z w_z P_z^{\rm tr}$. The same scaling is used for training and testing
in every stratum of that split. File counts determine only the stratum weights
and sample sizes. No test feature enters the fit.

The marginal, fixed and adaptive fits are those of Section~\ref{s:sec}.
For each stratum, Restarted selects the smallest training cost across
four starts, using the normal grid, the marginal grid and two normal
grids scaled along the first axis by $1/2$ and $2$. We retain all grid
points with multiplicities. The solver requires a maximum coordinate
change below $10^{-11}$ within 100 updates.

For a fitted collection $Q_z$, the scores are
\[
 C_{\rm tr}=\sum_z w_z W_2^2(P_z^{\rm tr},Q_z),
 \qquad
 C_{\rm te}=\sum_z w_z W_2^2(P_z^{\rm te},Q_z).
\]
Each cost uses a fresh optimal permutation. The training lower bound $B$
averages \eqref{g:scalarbound} with weights $w_z$, using the standardized
training covariances with divisors $k_z^2$. It applies to unrestricted
product supports. To quantify the price in marginal
distortion we also evaluate
\[
 M=\sum_z w_z\left\{W_2^2(P_{z,X}^{\rm tr},Q_{z,X})+
                     W_2^2(P_{z,Y}^{\rm tr},Q_{z,Y})\right\}.
\]
Both terms reduce to sorted one-dimensional comparisons. A decrease in
$C_{\rm tr}$ can accompany an increase in $M$.

\subsection{Effects of reassignment and grid resolution}

\begin{table}[tbp]
\centering
\caption{Mean squared costs across 40 splits. The top panel includes a
lower bound on the training optimum. The last column in the test panel
gives the distance to the unchanged training law, generally infeasible.
All comparisons within a row are paired.}
\label{r:main}
\small
\setlength{\tabcolsep}{4.5pt}
\begin{tabular}{@{}llrrrrr@{}}
\toprule
Training & Design & Marginal & Fixed & Adaptive & Restarted & $B$\\
\midrule
Boston & Pooled & 0.5261 & 0.4904 & 0.4803 & 0.4801 &0.2922\\
       & Stratified & 0.5320 & 0.4954 & 0.4876 & 0.4857 &0.2805\\
Wine & Pooled & 0.6749 & 0.6071 & 0.6029 & 0.6018 &0.4958\\
     & Stratified & 0.2297 & 0.2159 & 0.2121 & 0.2110 &0.1157\\
Abalone & Pooled & 0.8704 & 0.7766 & 0.7690 & 0.7687 &0.7118\\
        & Stratified & 0.5625 & 0.5087 & 0.5046 & 0.5044 &0.4577\\
\midrule
Test & Design & Marginal & Fixed & Adaptive & Restarted & Raw\\
\midrule
Boston & Pooled & 0.5852 & 0.5633 & 0.5562 & 0.5561 & 0.1667\\
       & Stratified & 0.6390 & 0.6160 & 0.6134 & 0.6131 & 0.2498\\
Wine & Pooled & 0.7739 & 0.7196 & 0.7236 & 0.7247 & 0.1747\\
     & Stratified & 0.3590 & 0.3499 & 0.3527 & 0.3528 & 0.2410\\
Abalone & Pooled & 0.9240 & 0.8316 & 0.8279 & 0.8279 & 0.0845\\
        & Stratified & 0.5696 & 0.5103 & 0.5105 & 0.5109 & 0.0634\\
\bottomrule
\end{tabular}
\end{table}

\begin{table}[tbp]
\centering
\caption{Paired test differences, restarted minus the indicated baseline.
Entries are means and split standard deviations. Wins count differences
below $-10^{-10}$ out of 40. The final two columns give mean training
marginal distortions $M$ for the marginal grid and restarted fit.}
\label{r:paired}
\small
\setlength{\tabcolsep}{3pt}
\begin{tabular}{@{}llcrcrrr@{}}
\toprule
& & vs.\ marginal & Wins & vs.\ fixed & Wins & $M_{\rm marg}$ & $M_{\rm rest}$\\
\midrule
Boston & Pooled & $-.0291\pm.0405$ &30& $-.0073\pm.0132$ &26& .0753 & .1262\\
 & Stratified & $-.0259\pm.0396$ &30& $-.0029\pm.0125$ &24& .0996 & .1516\\
Wine & Pooled & $-.0492\pm.0432$ &35& $+.0051\pm.0122$ &16& .0552 & .1378\\
 & Stratified & $-.0062\pm.0199$ &22& $+.0029\pm.0090$ &11& .0892 & .1099\\
Abalone & Pooled & $-.0961\pm.0342$ &40& $-.0037\pm.0065$ &31& .0446 & .1573\\
 & Stratified & $-.0587\pm.0179$ &40& $+.0006\pm.0034$ &18& .0441 & .1077\\
\bottomrule
\end{tabular}
\end{table}

Table~\ref{r:main} shows that most of the reduction from the marginal
baseline is already present after the first LOT step. The mean training
cost decreases further under adaptive reassignment in all six settings.
The additional mean decrease from restarting is at most $0.0019$.
Every run, including the order-constrained variant below, met the stopping
criterion in at most 15 updates. This computational observation gives no
global optimality certificate. In Boston, for example, the difference
between the pooled mean restarted cost and the mean lower bound is
$0.188$.

On held-out data the comparison changes. The restarted fit has a lower
test cost than the marginal grid in 197 of 240 paired splits and a
lower mean in all six settings. Against fixed LOT it wins 126 times
and has a lower mean in three settings. In stratified Wine, restarting
improves on fixed LOT in only 11 splits. Across splits, training samples
can overlap and the same is true of test samples. The standard deviations
in Table~\ref{r:paired} describe split variability for these files.
They do not measure uncertainty across independently sampled populations.
Differences between pooled and stratified results also reflect sample sizes,
grid resolutions and scaling. In particular, the much smaller stratified
Wine costs are consistent with a contribution from class mixing, but cannot
be attributed to class mixing alone.

Pooled Abalone illustrates the tradeoff. Mean joint training cost falls
from $0.8704$ to $0.7687$, while marginal distortion $M$ rises from
$0.0446$ to $0.1573$.

\paragraph{Conditional polynomial LOT on Boston.}
On the same 40 stratified splits we start at the marginal grids
($15\times15$ and $4\times4$) and fit each stratum separately.
We use unit steps in the span of powers one through three, with no
intercept, keeping the Gaussian reference for five steps and refreshing
the reference for the next five. With the same training standardization,
weights and optimal reassignment, mean $(C_{\rm tr},C_{\rm te})$ at
steps $0,1,5,10$ are respectively $(0.53195,0.63895)$,
$(0.50195,0.62060)$, $(0.50185,0.62044)$ and $(0.49508,0.61705)$.
Step ten improves on initialization in all 40 training splits and
28 held-out splits. Compared with step five, the corresponding counts
are 40 and 22. These are paired comparisons on overlapping splits.

\paragraph{Full Boston table.}
For all 506 records standardized together, take $hk=506$. The marginal
grid averages groups of $k$ sorted room counts and $h$ sorted home
values. LOT uses $h$ and $k$ normal quantiles. In Table~\ref{r:whole}
interchanging 11 and 46 changes the restarted cost by $0.0179$,
whereas interchanging 22 and 23 changes it by less than $0.001$.
The covariance lower bound is $0.2813$ in all four cases.

\begin{table}[tbp]
\centering
\caption{All 506 Boston records. Each grid has one equally weighted label
per observation. The final column gives the marginal distortion of the
restarted fit.}
\label{r:whole}
\small
\begin{tabular}{@{}lrrrrr@{}}
\toprule
Grid & Marginal & Fixed & Adaptive & Restarted & $M_{\rm rest}$\\
\midrule
$11\times46$ & .5098 & .4763 & .4679 & .4678 & .1296\\
$22\times23$ & .4806 & .4441 & .4376 & .4375 & .0875\\
$23\times22$ & .4798 & .4438 & .4370 & .4365 & .0851\\
$46\times11$ & .4927 & .4620 & .4499 & .4499 & .1044\\
\bottomrule
\end{tabular}
\end{table}

\paragraph{Comparison to the exact product of the empirical marginals.}
A grid comparison leaves open whether the improvement results from
quantization of the baseline. For Boston we can rule this out.
Write $P_n$ for the full standardized empirical law, $n=506$, and
$Q_{\rm grid}$ for the product of row and column means of the saved
$23\times22$ assignment. The following inequalities were verified using
integer arithmetic.
\begin{equation}\label{r:gap}
 W_2^2(P_n,Q_{\rm grid})<0.436536<0.446019
 < W_2^2(P_n,P_{n,X}\otimes P_{n,Y}).
\end{equation}
Here the right-hand target retains every observed marginal value and
uses all $256{,}036$ labeled pairs, including multiplicities. These
represent $446\cdot229=102{,}134$ distinct locations. Any coupling
of the observed locations lifts to one on indices with the same cost
by choosing indices uniformly within each tied location.

Write $p_i=(x_i,y_i)$ for standardized observations and $q_{jl}=(x_j,y_l)$.
Given integer prices $a_i$ and $L=10^9$, put
\[
 b_{jl}=\min_i\left\{\lfloor L(x_i-x_j)^2\rfloor+
                        \lfloor L(y_i-y_l)^2\rfloor-a_i\right\}.
\]
Since $a_i+b_{jl}\le L\|p_i-q_{jl}\|^2$, integrating against any
coupling gives the lower bound
\[
 W_2^2(P_n,P_{n,X}\otimes P_{n,Y})\ \ge\
 \frac{n\sum_i a_i+\sum_{j,l} b_{jl}}{Ln^2}
 =\frac{114197092858033}{256036000000000}.
\]
The last equality uses the supplied prices. To find them, we searched
the unrounded, piecewise linear dual heuristically with L-BFGS-B,
choosing an active minimizer at ties, and rounded the resulting prices. Each weighted minimum in the search can be
evaluated by a nearest-neighbor query at $(q_{jl},0)$ against points
$(p_i,\sqrt{\max_s u_s-u_i})$ for real prices $u_i$, followed by
subtracting $\max_s u_s$ from the squared distance. The search stopped
at its 100-iteration cap. The bound uses a fresh exact minimum and holds
regardless of search convergence.

For the upper bound it suffices to send each record to its assigned
cell of the grid of means. Both witnesses use exact standardized squared
differences. In one coordinate, write $r_i$ for the recorded decimals
multiplied by a common power of ten to obtain integers. The standardized
squared difference between records $i,j$ is
\[
 \frac{n^2(r_i-r_j)^2}{n\sum_s r_s^2-(\sum_s r_s)^2}.
\]
Replacing $r_j$ by the appropriate rational cell mean and averaging
over the supplied permutation gives
\[
 W_2^2(P_n,Q_{\rm grid})\le
 \frac{29756611727508563945}{68165321279177469909}.
\]
The two rational bounds guarantee a squared-cost improvement greater
than $0.0094837$ independently of floating-point assignment optimality.
The verifier \texttt{code/real\_certificate.py} takes the prices and
permutation from \texttt{results/real\_witness.csv}. This comparison
with a specific baseline leaves the unrestricted minimum undetermined.

\subsection{Exact enforcement of an ordering}

In the Abalone data, let $X$ denote whole weight and $Y$ dried shell
weight. An analyst may require $Y\leq X$ under the output law. This
requirement is strong in conjunction with independence. Two observed
pairs can both satisfy the order and still violate it after cross-pairing.
For a fixed assignment the problem is weighted isotonic regression
on a bipartite partial order \citep{r:shape}. The following result
gives its exact update.

\begin{proposition}[Ordered products]\label{r:order}
A product law on $\mathbb R^2$ assigns mass one to $\{y\leq x\}$ if
and only if there is a real $t$ with $X\geq t$ and $Y\leq t$ almost
surely. Let $a_i$ and $b_j$ be the unconstrained row and column means,
in original units, for an assignment to a $k\times k$ grid. Let $s_x,s_y$
be the positive standard deviations used to scale the two coordinates.
Then the constrained update in original units is
\[
 x_i'=\max(a_i,t),\qquad y_j'=\min(b_j,t),
\]
where $t$ minimizes the convex function
\[
 H(t)=\frac{1}{ks_x^2}\sum_i(t-a_i)_+^2+
       \frac{1}{ks_y^2}\sum_j(b_j-t)_+^2.
\]
For a uniform empirical input of $k^2$ records and a feasible uniform
starting grid, the drop in squared Wasserstein cost after an optimal
assignment and this update is at least the mean squared displacement
of its labeled grid points in standardized units.
\end{proposition}

\begin{proof}
If $\operatorname{ess\,sup}Y>\operatorname{ess\,inf}X$, choose a
real number strictly between these extended endpoints. The events
that $Y$ exceeds this number and $X$ falls below it both have positive
probability. Under a product law their intersection has positive
probability, contradicting the order. Otherwise the endpoints admit a
finite separating threshold, since both random variables are real
almost surely. The reverse implication follows by transitivity.

With an assignment fixed, the least-squares decomposition around the
means leaves a constant plus
\[
 \frac{1}{ks_x^2}\sum_i(x_i'-a_i)^2+
 \frac{1}{ks_y^2}\sum_j(y_j'-b_j)^2 .
\]
For a specified threshold the independent minimizations give the
displayed clipping operation, with residual $H(t)$. Each squared hinge
is convex. If $\max_j b_j\leq\min_i a_i$, every separating threshold
has zero residual. Otherwise $H'$ is continuous, is negative at
$\min_i a_i$ and positive at $\max_j b_j$, so bisection suffices.
The feasible label set $\{(x',y'):\ y_j'\leq x_i'\text{ for all }i,j\}$
is closed and convex. Write $w=(a,b)$, $p$ for its projection and
$u$ for the old feasible labels, using the weighted norm in the last
display. Then $\langle w-p,u-p\rangle_{\rm wt}\le0$, hence
$\|u-w\|_{\rm wt}^2-\|p-w\|_{\rm wt}^2\ge\|p-u\|_{\rm wt}^2$.
The right side is the mean squared change of the standardized grid points. The old assignment remains
available at the new grid, proving the claim after optimizing the
permutation again.
\end{proof}

The same projection argument works for any prescribed closed convex
support region $K$ with at least one point. On a product grid the
constraints $(x_i',y_j')\in K$ are simultaneous convex constraints on
the labels. The scalar threshold in Proposition~\ref{r:order} makes
the ordered case particularly inexpensive. In the stratified problem
we use one threshold per stratum, computed with 64 bisection steps
when clipping is needed. The first update from an arbitrary
reference yields a feasible grid, and the descent guarantee applies
from then on.

\begin{figure}[htbp]
\centering
\includegraphics[width=.92\linewidth]{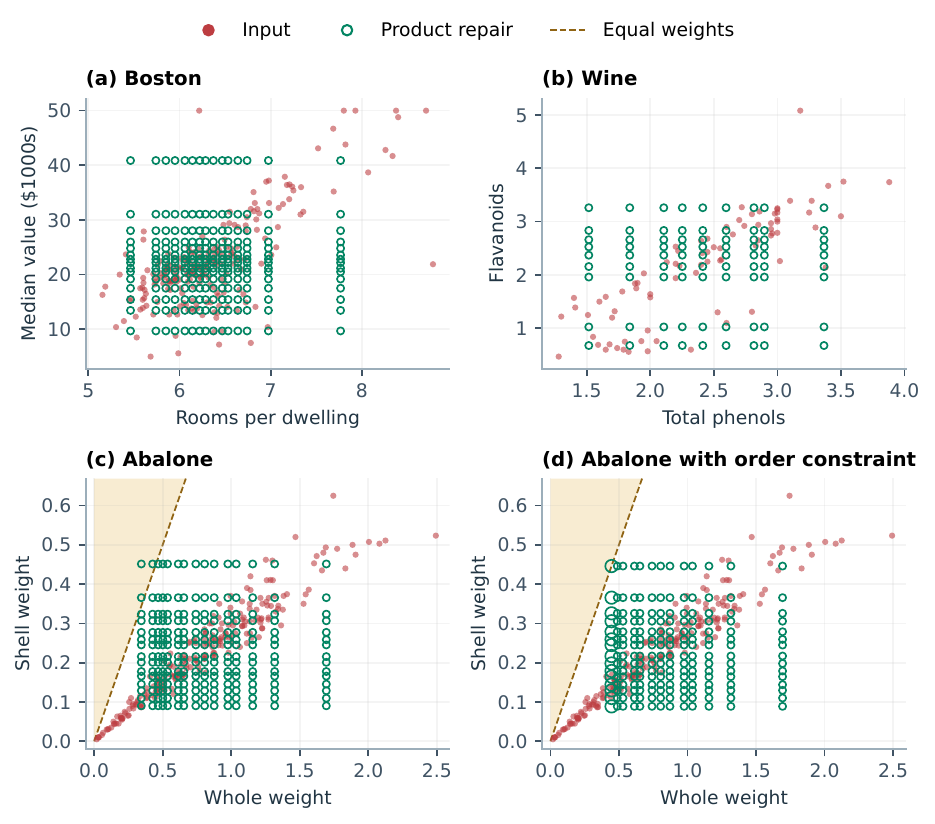}
\caption{First pooled training splits in file units. Red points are the
input observations and hollow green circles represent repaired mass.
Circle area scales with the number of coincident grid points.
Panels (a)--(c) use the restarted fit. The shaded region in (c)--(d)
has shell weight greater than whole weight. The constrained update in
(d) excludes this region and accumulates mass at the separating threshold.}
\label{r:scatter}
\end{figure}

\begin{table}[tbp]
\centering
\caption{Abalone order violations and transport cost. Violations are mean
percentages of mass with $Y>X+10^{-12}$ in original file units.
Ordered uses the same four starts with the constrained update.
Raw is the observed training law.}
\label{r:ordercost}
\small
\setlength{\tabcolsep}{5pt}
\begin{tabular}{@{}lrrrrrr@{}}
\toprule
&\multicolumn{3}{c}{Pooled}&\multicolumn{3}{c}{Stratified}\\
\cmidrule(lr){2-4}\cmidrule(lr){5-7}
Method & Viol.\ (\%) & $C_{\rm tr}$ & $C_{\rm te}$ & Viol.\ (\%) & $C_{\rm tr}$ & $C_{\rm te}$\\
\midrule
Raw       & 0.02&0& .0845& 0.02&0&.0634\\
Marginal  &12.17&.8704&.9240&8.46&.5625&.5696\\
Fixed     & 3.96&.7766&.8316&2.67&.5087&.5103\\
Adaptive  & 2.50&.7690&.8279&1.93&.5046&.5105\\
Restarted & 2.47&.7687&.8279&1.93&.5044&.5109\\
Ordered   & 0&.7745&.8333&0&.5072&.5124\\
\bottomrule
\end{tabular}
\end{table}

Figure~\ref{r:scatter} and Table~\ref{r:ordercost} show why testing only
the independence constraint is insufficient. One of the 4,177 source
records already has shell weight above whole weight. Its presence is
retained in the sampling frame. Pooled marginal recombination raises
the mean violating mass to $12.17\%$. Even the restarted fit places
$2.47\%$ there. At the stated tolerance the ordered fit has zero violations and costs an additional
$0.0058$ in mean training loss relative to the restarted fit. Its marginal
distortion increases from $0.1573$ to $0.1948$. These differences compare
the two algorithms, without identifying the exact difference between
the two global optima.

\subsection{A downstream check}

For each standardized test pair $u$, choose the class maximizing
$\int\exp(-\|u-v\|^2/(2\cdot0.4^2))\,dQ_z(v)$, breaking ties in
Table~\ref{r:design} order. This gives equal class priors. Raw uses the
empirical training laws. Balanced accuracy averages the class recalls.

\begin{table}[tbp]
\centering
\caption{Mean held-out balanced accuracy. The last column gives the
paired difference of restarted and raw scores with its split standard
deviation.}
\label{r:utility}
\small
\setlength{\tabcolsep}{4.3pt}
\begin{tabular}{@{}lrrrrrr@{}}
\toprule
& Raw & Marginal & Fixed & Adaptive & Restarted & Difference\\
\midrule
Boston & .4979 & .5058 & .5264 & .5147 & .5133 & $+.0154\pm.0678$\\
Wine & .7988 & .7960 & .7939 & .7959 & .7959 & $-.0029\pm.0289$\\
Abalone & .5330 & .5321 & .5320 & .5342 & .5355 & $+.0025\pm.0156$\\
\bottomrule
\end{tabular}
\end{table}

The differences in Table~\ref{r:utility} are small relative to split
variability. The ordered Abalone fit scores $0.5332$. The raw Boston
classifier is close to chance, whereas Wine accuracy stays near $0.80$.
These scores concern one classifier and one bandwidth.


\section{Discussion}\label{sec:disc}
A scalar polynomial update uses the current marginal maps as features.
Recomputing these maps restores their transport interpretation.
Changing the reference makes the local regression objective touch the
actual editing cost. This distinction explains why the two curves in
Figure~\ref{fig:lotsteps} can move in opposite directions.

A label policy can change the answer even with an arbitrarily large
penalty. Once the policy is fixed, one must still distinguish a cheap
training assignment from a good population repair. In particular,
refitting reduces empirical cost but can increase marginal distortion
and held-out cost. The two rates in Theorem~\ref{c:lower} concern
a learned product kernel. They do not establish corresponding rates
for estimating only the optimal value, or for a fit stopped at a small
regression residual.

Two limitations concern computation. The Gaussian bound is sharp for
a single step over arbitrary starts. The iteration count from the
marginal product may have a better dependence on conditioning.
Outside the Gaussian model, finite enumeration achieves the statistical
accuracy in principle, but its cost can grow quickly with resolution.
A practical method that certifies that accuracy on large data remains
open. So does the gap between the full dimension in the upper bound
and the larger block dimension in the general high-dimensional lower bound.

\paragraph{Reproducibility and provenance.}
A separate reproducibility archive contains seeds, scripts, numerical tables and
verifiable witnesses. It identifies the three public data files by digest
and retrieves them separately.\footnote{We used ChatGPT (OpenAI) for proof development
and verification, literature review, writing, programming, numerical experiments and figure preparation.}
The marginal initialization, polynomial perturbations of the marginal
maps, their recomputation and the fusion question originate in
Section~5.2 of the unpublished project proposal that motivated this study
(Tasks 1a, 1b and 2).
The distinction between recomputing maps and changing the reference
is central to our analysis.

\end{document}